\documentclass[11pt,a4paper]{article}

\newif\iffastcompile

\fastcompilefalse

\usepackage[T1]{fontenc}
\usepackage[utf8]{inputenc}
\usepackage{lmodern}
\usepackage{microtype}

\usepackage[
    a4paper,
    top=21mm,
    bottom=23mm,
    left=22mm,
    right=22mm
]{geometry}

\usepackage{amsmath}
\usepackage{amssymb}
\usepackage{amsthm}

\allowdisplaybreaks[2]

\newtheorem{proposition}{Proposition}

\theoremstyle{definition}

\DeclareMathOperator{\Replay}{Replay}
\DeclareMathOperator{\MacroBPT}{MacroBPT}
\DeclareMathOperator{\MicroBPT}{MicroBPT}
\DeclareMathOperator{\MacroBPB}{MacroBPB}
\DeclareMathOperator{\BPT}{BPT}
\DeclareMathOperator{\TPB}{TPB}
\DeclareMathOperator{\BPB}{BPB}
\DeclareMathOperator{\CPT}{CPT}
\DeclareMathOperator{\Regret}{Regret}

\usepackage{booktabs}
\usepackage{array}
\usepackage{adjustbox}
\usepackage{graphicx}
\usepackage[section]{placeins}

\graphicspath{{figures/}}

\usepackage{fancyvrb}

\fvset{
    fontsize=\small
}

\usepackage[numbers,sort&compress]{natbib}

\usepackage{xcolor}
\usepackage{xurl}

\definecolor{BVVBlue}{HTML}{174A83}
\definecolor{BVVLink}{HTML}{155E75}

\usepackage[
    unicode=true,
    colorlinks=true,
    linkcolor=BVVBlue,
    citecolor=BVVBlue,
    urlcolor=BVVLink,
    bookmarksnumbered=true
]{hyperref}

\hypersetup{
    pdftitle={
        BVV-TKN: Corpus-Free Synthesis of Specialized
        Multilingual BPE Tokenizers
    },
    pdfauthor={Andrey Bochkov},
    pdfsubject={
        Multilingual tokenizer synthesis and controlled
        neural language modeling
    },
    pdfkeywords={
        tokenization,
        byte pair encoding,
        multilingual language modeling,
        vocabulary synthesis,
        optimal segmentation,
        compression,
        neural predictability,
        bits per byte
    }
}

\newcommand{\TotalRuns}{162}
\newcommand{\TotalTokensB}{23.009}
\newcommand{\TotalRawGiB}{87.189}
\newcommand{\TotalGPUHours}{33.52}
\newcommand{\TotalEstimatedEFLOP}{11.279}
\newcommand{\BootstrapComparisons}{108}

\newcommand{\BVVFigure}[4][0.94]{%
    \begin{figure}[!htbp]
        \centering
        \iffastcompile
            \fbox{%
                \parbox[c][45mm][c]{0.88\linewidth}{%
                    \centering
                    \small
                    Figure preview disabled.\\[6pt]
                    \texttt{\detokenize{#2}}
                }%
            }%
        \else
            \includegraphics[
                width=#1\linewidth,
                height=0.75\textheight,
                keepaspectratio
            ]{#2}%
        \fi
        \caption{#3}
        \label{fig:#4}
    \end{figure}%
}

\newcommand{\ResearchFigure}[3]{%
    \BVVFigure[0.98]{#1.png}{#2}{#3}%
}

\newenvironment{BVVTable}[2]
{%
    \begin{table}[!htbp]
    \centering
    \footnotesize
    \caption{#1}
    \label{tab:#2}
    \begin{adjustbox}{max width=\linewidth}
}
{%
    \end{adjustbox}
    \end{table}
}

\title{%
    \textbf{BVV-TKN: Corpus-Free Synthesis of
    Specialized Multilingual BPE Tokenizers}
    \\[0.7em]
    {\large
    Cross-Tokenizer Rank Fusion,
    Dependency-Aware Construction,
    and Controlled Neural Language Modeling}
}

\author{%
    Andrey Bochkov\\[0.3em]
    {\small
    \href{mailto:andrey.bochkov@gmail.com}
    {andrey.bochkov@gmail.com}}
}

\date{January 2027}

\begin{document}

\maketitle

% ============================================================
% Abstract
% ============================================================

\begin{abstract}

Published language model tokenizers encode structural
information acquired during previous large-scale
vocabulary construction.
We investigate whether this information can support
the synthesis of executable multilingual byte-level
Byte Pair Encoding (BPE) tokenizers without additional
corpus-frequency estimation, and whether intrinsic
representation efficiency predicts neural language
modeling performance.

We analyze nineteen published tokenizer artifacts
representing thirteen distinct canonical byte
vocabularies.
Their union contains 591,902 unique byte sequences,
whereas only 37,405 occur in every examined vocabulary.
We identify structural reachability failures introduced
by heterogeneous vocabulary aggregation and evaluate
deterministic recovery of missing UTF-8 prerequisites.

We introduce BVV-ASM, a budget-constrained construction
procedure combining cross-tokenizer rank fusion,
event-driven dependency scheduling, and optional
script-conditioned vocabulary allocation.
A specialized tokenizer containing 130,816 ordinary
entries achieves 4.678 macro bytes per token on
Russian, English, and Chinese Wikipedia documents,
compared with 4.505 for the strongest source tokenizer
in the original comparison panel.
This corresponds to a 3.68\% normalized token-cost
reduction (95\% paired document-bootstrap interval:
3.42--3.94\%).
Relative to unbalanced synthesis, specialization
reduces target-language token cost by 7.95\% while
increasing cost by 2.08\% across forty additional
languages.

An unrestricted-budget construction realizes 581,816
of 585,741 structurally admissible byte sequences.
Its ordered BPE segmentation exceeds the exact
same-vocabulary minimum token count by 1.20\%
on the primary test.

We subsequently conduct \TotalRuns{} decoder-only
Transformer training runs covering 26 tokenizer
and segmentation configurations, three Transformer
backbones, three raw-text training budgets, and
three paired training seeds.

At 32,768 total identifiers, unrestricted
frequency-trained BPE achieves substantially higher
in-domain compression than synthesized BPE.
Nevertheless, BVV Tri achieves 13.99\% lower test
bits per byte (BPB) with a 23.2-million-parameter
Transformer trained on approximately 96 MiB of text.
At 768 MiB, the relative advantage over unrestricted
frequency BPE decreases to 1.28\%, and frequency-trained
BPE with GPT2-style pre-tokenization achieves the
lowest mean test BPB among the evaluated 32K
configurations for the same architecture.

The training-budget-dependent reversal between
synthesized and GPT2-style frequency BPE persists
under matched runtime boundary policies.
Increasing vocabulary capacity at fixed Transformer
backbone size improves intrinsic compression but can
degrade neural prediction.
Exact minimum-token segmentation likewise does not
consistently minimize neural BPB.

These results distinguish vocabulary coverage,
representation efficiency, canonical-sequence
predictability, and computational cost as related
but non-equivalent objectives of tokenizer design.

\end{abstract}


% ============================================================
% 1. Introduction
% ============================================================

\section{Introduction}
\label{sec:introduction}

Tokenization defines the discrete interface between
text and neural language models.

A tokenizer determines which sequences are assigned
individual identifiers, how input is segmented,
how many prediction targets are produced, and how
much source text can be represented within a fixed
number of positions.

Vocabulary capacity additionally determines the
size of input embeddings and output projections.
These components can account for a substantial
fraction of the parameters and computational work
of smaller language models.

Contemporary language model releases frequently
include tokenizer artifacts even when their original
training corpora are unavailable.

Such artifacts may contain hundreds of thousands
of vocabulary entries, ordered merge tables,
byte-level ranks, normalization specifications,
pre-tokenization rules, and control-token assignments.

These resources encode the outcome of previous
tokenizer construction.
Nevertheless, a researcher developing a new language
model typically trains another tokenizer on an
available corpus or adapts one existing tokenizer.

This motivates our first research question:

\begin{quote}
\itshape
Can a new executable multilingual byte-level BPE
tokenizer be synthesized from the structural
information of multiple published tokenizers
without estimating new token frequencies from
an additional training corpus?
\end{quote}

The problem is not equivalent to taking the union
or intersection of existing vocabulary entries.

BPE behavior depends on intermediate merge
dependencies and their ordering.
Two tokenizers can contain identical token surfaces
while producing different segmentations.

The problem becomes more challenging when combining
heterogeneous representations.
A Unicode character represented as one primitive
symbol in a character-oriented tokenizer may
require several intermediate byte-level merges
in another implementation.

A numerical vocabulary identifier is also not
necessarily equivalent to a merge priority.

A second question concerns the relationship
between representation efficiency and learning.

Reducing the number of tokens required to represent
a document does not necessarily improve prediction
by a finite trained neural model.

Tokenization changes the factorization of the
training sequence, the distribution of vocabulary
targets, the amount of reusable subword structure,
and the number of prediction operations performed
for a fixed quantity of raw text.

We therefore additionally investigate:

\begin{quote}
\itshape
How do vocabulary construction, segmentation policy,
pre-tokenization, and vocabulary capacity influence
neural language modeling under matched raw-text
training budgets?
\end{quote}

We introduce BVV-TKN, a family of experimental
multilingual tokenizers, and BVV-ASM, an
Aggregate--Schedule--Merge construction procedure.

We use \emph{corpus-free synthesis} in a restricted
operational sense.
The synthesis algorithm does not read an additional
tokenizer-training corpus or estimate new pair
frequencies.

The source tokenizers are themselves products
of previous training.
Validation measurements additionally informed
the development of the construction configurations.

The term therefore describes the inputs to the
construction algorithm, not the absence of prior
corpus-derived information or experimental
development data.

\subsection{Research questions}
\label{sec:research-questions}

The investigation addresses the following questions.

\begin{enumerate}

\item[\textbf{RQ1.}]
How much vocabulary content is shared across
independently published tokenizer artifacts?

\item[\textbf{RQ2.}]
Do aggregated vocabularies preserve binary
byte-level structural reachability?

\item[\textbf{RQ3.}]
Can published rank evidence support executable
BPE construction under a fixed vocabulary budget?

\item[\textbf{RQ4.}]
How does explicit writing-system allocation affect
target-language representation and transfer
to additional languages?

\item[\textbf{RQ5.}]
How much representation efficiency is lost through
vocabulary selection and ordered BPE segmentation
relative to exact fixed-vocabulary segmentation?

\item[\textbf{RQ6.}]
Can a common control-token interface be introduced
across vocabulary capacities while preserving
ordinary token identifiers?

\item[\textbf{RQ7.}]
How do runtime boundary policies, boundary-aware
construction, and corpus-trained frequency
baselines affect the comparison?

\item[\textbf{RQ8.}]
Does intrinsic compression predict neural
language-modeling performance under matched
raw-text exposure?

\item[\textbf{RQ9.}]
Do segmentation policy and vocabulary capacity
affect neural predictability when vocabulary
content or Transformer blocks are held fixed?

\item[\textbf{RQ10.}]
How do the observed rankings depend on training
budget, evaluation domain, and estimated
computational work?

\end{enumerate}

\subsection{Contributions}
\label{sec:contributions}

Our principal contributions are:

\begin{enumerate}

\item A canonical byte-level study of nineteen
published tokenizer artifacts representing
thirteen distinct source vocabularies.

\item A structural analysis of vocabulary
aggregation, including deterministic recovery
of missing UTF-8 construction prerequisites.

\item A budget-constrained BPE synthesis procedure
combining cross-tokenizer rank fusion, event-driven
dependency scheduling, and optional script
allocation.

\item An intrinsic multilingual evaluation covering
43 Wikipedia language editions.

\item A materialized large-vocabulary dictionary
segmenter and matched-vocabulary comparisons
of ordered BPE, forward greedy, reverse greedy,
and exact minimum-token segmentation.

\item A fixed-offset 256-position control protocol,
a family of protocol-enabled tokenizer artifacts,
and an independent engineering validation procedure.

\item Frequency-trained baselines, rank-evidence
controls, and controlled pre-tokenization
interventions.

\item A neural campaign comprising \TotalRuns{}
training runs across multiple Transformer
architectures, vocabulary capacities, and
raw-text training budgets.

\item An empirical analysis of the relationship
between compression, vocabulary utilization,
neural prediction, and estimated computational
cost.

\end{enumerate}

\subsection{Organization of the study}

The study consists of two connected experimental
stages.

The first investigates tokenizer structure,
construction, intrinsic representation, and
artifact correctness.

The second introduces corpus-trained baselines
and evaluates the resulting representations through
controlled causal language-model training.

The second stage reuses several evaluation
collections and tokenizer designs from the first.
It is therefore an extension of the original
experimental program rather than an independent
preregistered replication.

% ============================================================
% 2. Related Work
% ============================================================

\section{Related Work}
\label{sec:related}

\subsection{Byte Pair Encoding}

Byte Pair Encoding was introduced for data
compression \citep{gage1994} and subsequently
adapted to neural subword segmentation
\citep{sennrich2016}.

A conventional BPE tokenizer learns an ordered
sequence of pair replacements.
The final vocabulary and the order of merge
operations jointly determine segmentation behavior.

Alternative approaches include probabilistic
Unigram segmentation \citep{kudo2018} and
language-independent tokenization frameworks
such as SentencePiece
\citep{kudoRichardson2018}.

Byte-level representations provide complete
coverage through an initial alphabet of 256
byte values \citep{radford2019}.

Complete coverage, however, does not imply
efficient representation for every language.

Formal treatments characterize valid BPE merge
sequences and operational segmentation semantics
\citep{zouhar2023,berglund2023}.

We build on these distinctions by separating
canonical vocabulary membership, the existence
of a binary construction tree, and operational
reachability under an executable merge ordering.

\subsection{Multilingual vocabulary allocation}

Multilingual tokenizers distribute finite
vocabulary capacity among languages with
different orthographic, morphological, and
statistical properties.

Previous studies have investigated language
clustering, cross-lingual overlap, and vocabulary
allocation
\citep{chung2020,rust2021,zheng2021,patil2022}.

TOKMIX combines monolingual Unigram tokenizers
using vocabulary-unit probabilities
\citep{limisiewicz2023}.

Our work considers a related aggregation problem
involving heterogeneous published BPE artifacts,
for which directly comparable probabilities
are generally unavailable.

Parity-Aware BPE modifies merge selection during
tokenizer training to improve representation
of poorly compressed languages
\citep{foroutan2026}.

In contrast, our script-allocation mechanism
operates on previously published vocabulary
candidates without estimating language-specific
compression gains from a new training corpus.

\subsection{Tokenizer adaptation and composition}

Tokenizer adaptation methods include vocabulary
expansion, replacement, continued training,
and refinement of existing merge inventories
\citep{balde2024,purason2026,liyanage2026}.

Writing-system-level tokenizer adaptation
\citep{didenko2026} is particularly relevant
to the executable insertion criterion used here.

The difference concerns the construction objective.

Whereas adaptation can seek to preserve an existing
identifier space, BVV-TKN constructs a new
identifier space from multiple source vocabularies.

Compatibility with an existing pretrained neural
embedding matrix is not an objective of the
synthesis algorithm.

Modular multilingual tokenizer construction
and merge-order reconciliation have also been
investigated through language-specific components
and shared representations
\citep{signe2026,altintas2026}.

In particular, prior work on tokenizer composition
considers dependency graphs, rank agreement,
and normalized merge priorities.

BVV-ASM investigates a complementary combination
of canonical multi-source byte inventories,
token-level ordinal evidence, budget-constrained
selection, and event-driven dependency
reactivation.

\subsection{Optimal segmentation and neural prediction}

Minimum-token segmentation of a fixed vocabulary
can be formulated as a shortest-path problem.

PathPiece explicitly investigates this objective
and its relationship to neural language-model
performance \citep{schmidt2024}.

Previous empirical evidence indicates that
tokenizer compression and downstream performance
are not interchangeable quantities
\citep{ali2024,schmidt2024}.

We therefore use exact minimum-token segmentation
as an analytical reference and as a controlled
neural intervention rather than assuming that it
is necessarily the best representation for
learning.

The neural experiments further examine the
dependence of these relationships on raw-text
training budget, vocabulary capacity, and
evaluation domain.

% ============================================================
% 3. Published tokenizer collection
% ============================================================

\section{Published Tokenizer Collection}
\label{sec:collection}

\subsection{Source selection}

We collected tokenizer artifacts associated
with nineteen publicly accessible language
model checkpoints.

The collection spans thirteen organizational
families and includes models of substantially
different nominal parameter counts.

Model parameter counts provide contextual
metadata and do not influence synthesis.

Repositories were selected for anonymous
accessibility at collection time.

Neural network weights, optimizer states,
and multimedia encoder parameters were excluded.

Repository revisions, downloaded file sizes,
and SHA-256 checksums were recorded.

The complete tokenizer artifact collection
occupied approximately 253.48 MiB.

All vocabulary-construction experiments were
conducted without loading the neural parameters
of the corresponding source models.

The collection is a purposive sample rather than
an exhaustive inventory of contemporary tokenizer
designs.

Source repositories and representative revisions
are documented in Appendix~\ref{app:sources}.

\subsection{Heterogeneous representations}

The collection includes four principal
representations:

\begin{itemize}

\item Hugging Face ByteLevel BPE;

\item Hugging Face BPE with byte fallback;

\item tiktoken-compatible byte-ranked vocabularies;

\item Tekken vocabularies with an initial
special-token block.

\end{itemize}

These formats differ in their treatment of
raw bytes, Unicode characters, token identifiers,
merge priorities, and reserved vocabulary positions.

Direct comparison of serialized token strings
would therefore produce misleading results.

\subsection{Canonical byte representation}

Let the individual-byte alphabet be

\begin{equation}
\Sigma_B=\{0,1,\ldots,255\}.
\end{equation}

Let $U_i$ denote retained ordinary base entries
of source tokenizer $i$.

We define a representation-specific mapping

\begin{equation}
\phi_i:U_i\rightarrow\Sigma_B^+.
\end{equation}

The corresponding canonical vocabulary is

\begin{equation}
V_i=\{\phi_i(u):u\in U_i\}.
\end{equation}

For ByteLevel vocabularies, the mapping reverses
the reversible byte-to-Unicode serialization.

For tiktoken and Tekken representations, stored
byte payloads are recovered directly.

For byte-fallback vocabularies, designated
hexadecimal fallback symbols are mapped to
individual bytes, and identified whitespace
markers are converted to ordinary spaces.

Canonicalization does not imply that the complete
source normalization, segmentation, and decoding
pipelines are interchangeable.

In particular, the mapping need not be injective.

An ordinary ASCII entry and a hexadecimal fallback
entry may share a canonical byte representation
while retaining different source identifiers
and operational roles.

We maintain both ID-level mappings and deduplicated
byte sets.

\subsection{Vocabulary deduplication}

Two fingerprints were computed for each source:

\begin{enumerate}

\item a fingerprint of the ordered mapping
from identifiers to byte strings;

\item a fingerprint of the canonical byte set,
independently of identifier assignments.

\end{enumerate}

The nineteen checkpoints yielded thirteen distinct
canonical base vocabularies.

Several generations of Kimi, LongCat, Ring/Ling,
and Qwen shared examined base-vocabulary
representations.

However, identical base vocabularies did not
necessarily produce equivalent tokenization.

For example, the examined Qwen3.5 and Qwen4
artifacts exhibited different behavior on
selected canonically equivalent Unicode inputs
and isolated vocabulary entries.

Additional representation-specific diagnostics
are provided in Appendix~\ref{app:diagnostics}.

For consensus calculations, we retain one
representative per distinct examined canonical
vocabulary.

These representatives are not assumed to be
statistically independent.

\subsection{Vocabulary statistics}

\begin{BVVTable}
{Canonical source vocabularies. Writing-system
indicators are descriptive and may overlap.}
{sources}

\begin{tabular}{@{}lrrr@{}}
\toprule
Source & Unique bytes & Cyrillic & Han \\
\midrule
DeepSeek & 127,997 & 5,251 & 35,337 \\
Nemotron & 130,078 & 7,685 & 3,742 \\
MiMo & 151,643 & 4,143 & 26,079 \\
GLM & 154,820 & 9,919 & 28,606 \\
Ring & 156,891 & 6,360 & 50,910 \\
Kimi & 163,584 & 2,155 & 69,451 \\
LongCat & 163,638 & 3,417 & 58,578 \\
GPT-OSS & 199,998 & 14,211 & 7,534 \\
MiniMax & 200,000 & 4,038 & 43,733 \\
Mistral & 203,800 & 20,218 & 6,994 \\
Qwen & 248,044 & 18,580 & 55,335 \\
Amazon & 261,935 & 19,060 & 21,798 \\
Gemma & 262,010 & 13,398 & 20,610 \\
\bottomrule
\end{tabular}

\end{BVVTable}

All examined artifacts contained the complete
individual-byte alphabet under the extracted
representation.

Writing-system coverage varied substantially
even among vocabularies of approximately equal size.

For example, GPT-OSS and MiniMax contain
approximately 200,000 ordinary entries each,
but allocate markedly different capacity to
Cyrillic- and Han-containing sequences.

\BVVFigure[0.90]
{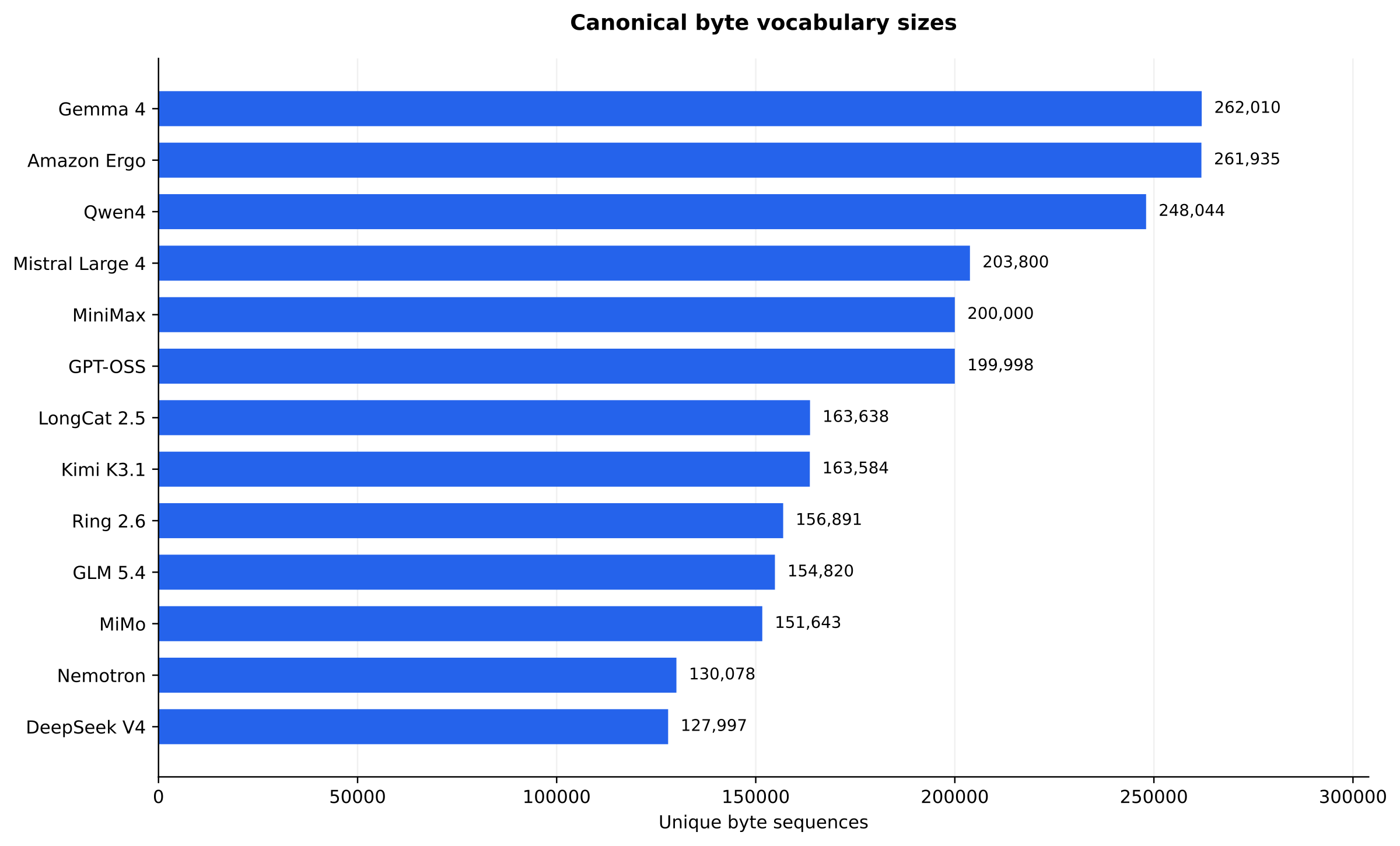}
{Canonical byte-vocabulary sizes across the
thirteen source representatives.}
{vocabulary-sizes}

\subsection{Pairwise similarity}

For two canonical vocabularies, Jaccard
similarity is

\begin{equation}
J(V_i,V_j)=
\frac{|V_i\cap V_j|}{|V_i\cup V_j|}.
\end{equation}

Directional containment is

\begin{equation}
C(V_i\rightarrow V_j)=
\frac{|V_i\cap V_j|}{|V_i|}.
\end{equation}

Across the 78 distinct source pairs,
Jaccard similarity ranged from approximately
0.218 to 0.690.

MiMo and GLM exhibited the largest Jaccard
similarity, sharing 125,095 canonical byte
sequences.

Amazon Ergo and Gemma exhibited the largest
absolute intersection, containing 189,267
shared sequences.

Approximately 92.39\% of the examined GLM
vocabulary was contained in the Qwen vocabulary.

\BVVFigure[0.92]
{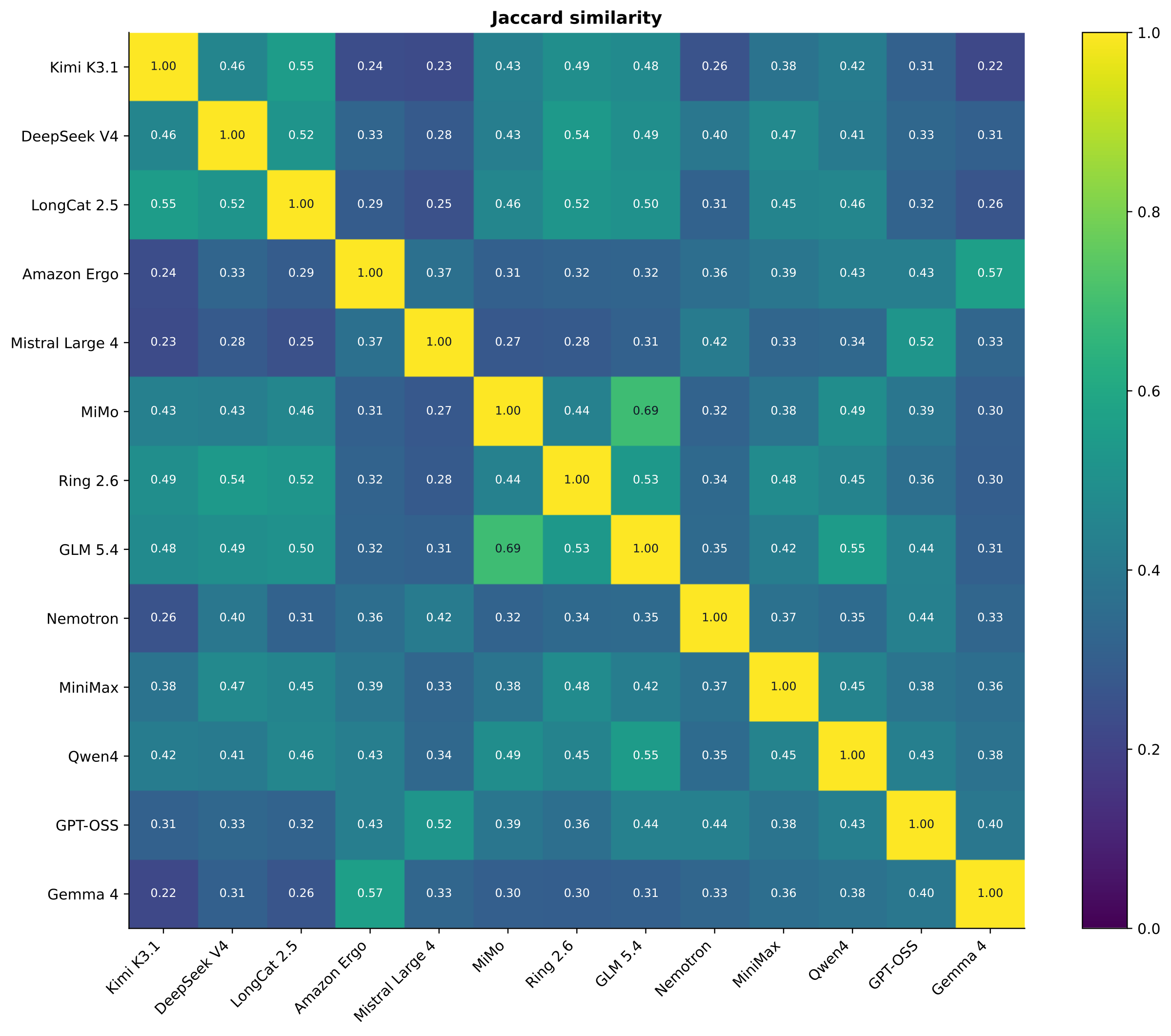}
{Pairwise Jaccard similarity of the thirteen
canonical source vocabularies.}
{jaccard}

Shared vocabulary content and shared token
identifiers exhibited different patterns.

For instance, MiMo and GLM shared 7,952 entries
at identical identifiers, whereas other
substantially overlapping vocabulary pairs
shared comparatively few identical identifiers.

These results characterize shared structural
content.
They do not establish direct copying or
independent statistical origin.

% ============================================================
% 4. Vocabulary aggregation and reachability
% ============================================================

\section{Vocabulary Aggregation and Structural Reachability}
\label{sec:reachability}

\subsection{Consensus inventories}

For $n$ source vocabularies, define the support
of byte sequence $t$ as

\begin{equation}
s(t)=\sum_{i=1}^{n}\mathbf{1}[t\in V_i].
\end{equation}

The minimum-support inventory is

\begin{equation}
C_k=\{t:s(t)\geq k\}.
\end{equation}

For the thirteen examined canonical vocabularies,
the sum of individual cardinalities was 2,424,438.

Their union contained 591,902 distinct byte
sequences.

Their strict intersection contained 37,405.

A total of 224,518 sequences appeared in only
one source representative.

\begin{BVVTable}
{Candidate inventories at selected minimum
source-support thresholds. Writing-system
indicators are non-exclusive.}
{support-thresholds}

\begin{tabular}{@{}rrrrr@{}}
\toprule
Support & Candidates & Latin & Cyrillic & Han \\
\midrule
13 & 37,405 & 32,697 & 477 & 1,750 \\
12 & 50,118 & 42,238 & 905 & 3,496 \\
11 & 64,904 & 52,903 & 1,604 & 5,158 \\
9 & 96,914 & 70,627 & 3,106 & 14,065 \\
7 & 139,665 & 92,150 & 5,452 & 26,224 \\
5 & 194,063 & 121,190 & 9,009 & 35,737 \\
3 & 284,936 & 164,338 & 16,299 & 52,045 \\
2 & 367,384 & 199,242 & 23,047 & 69,463 \\
1 & 591,902 & 291,712 & 43,326 & 116,349 \\
\bottomrule
\end{tabular}

\end{BVVTable}

Approximately 87.4\% of strict-intersection
entries contain Latin characters.

Only approximately 1.10\% of Cyrillic-bearing
entries in the complete union survive the
unanimous-support requirement.

The corresponding retention rates are
approximately 11.21\% for Latin and 1.50\%
for Han.

Maximizing vocabulary agreement is therefore
not equivalent to maximizing multilingual
coverage.

\BVVFigure[0.85]
{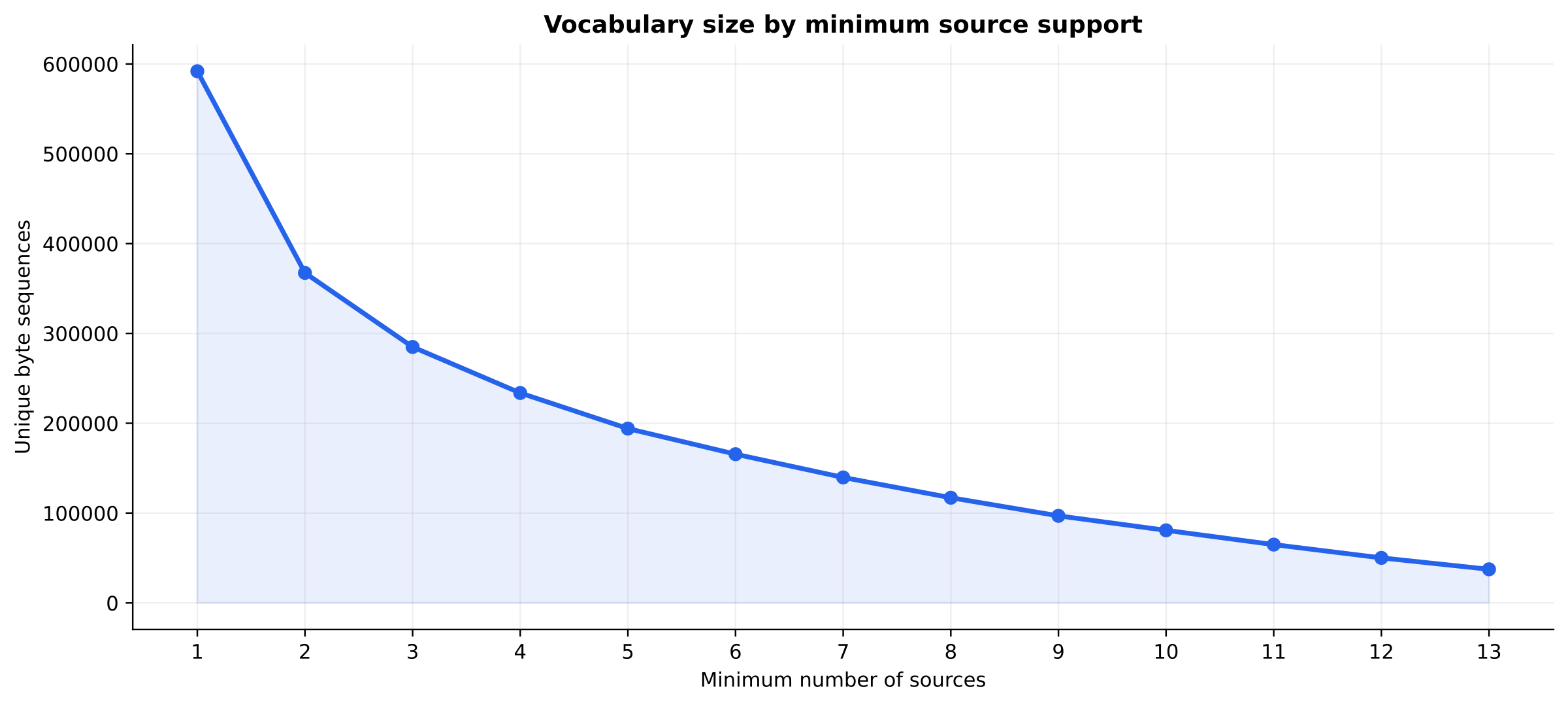}
{Canonical vocabulary size as a function of
minimum source support.}
{consensus}

\BVVFigure[0.90]
{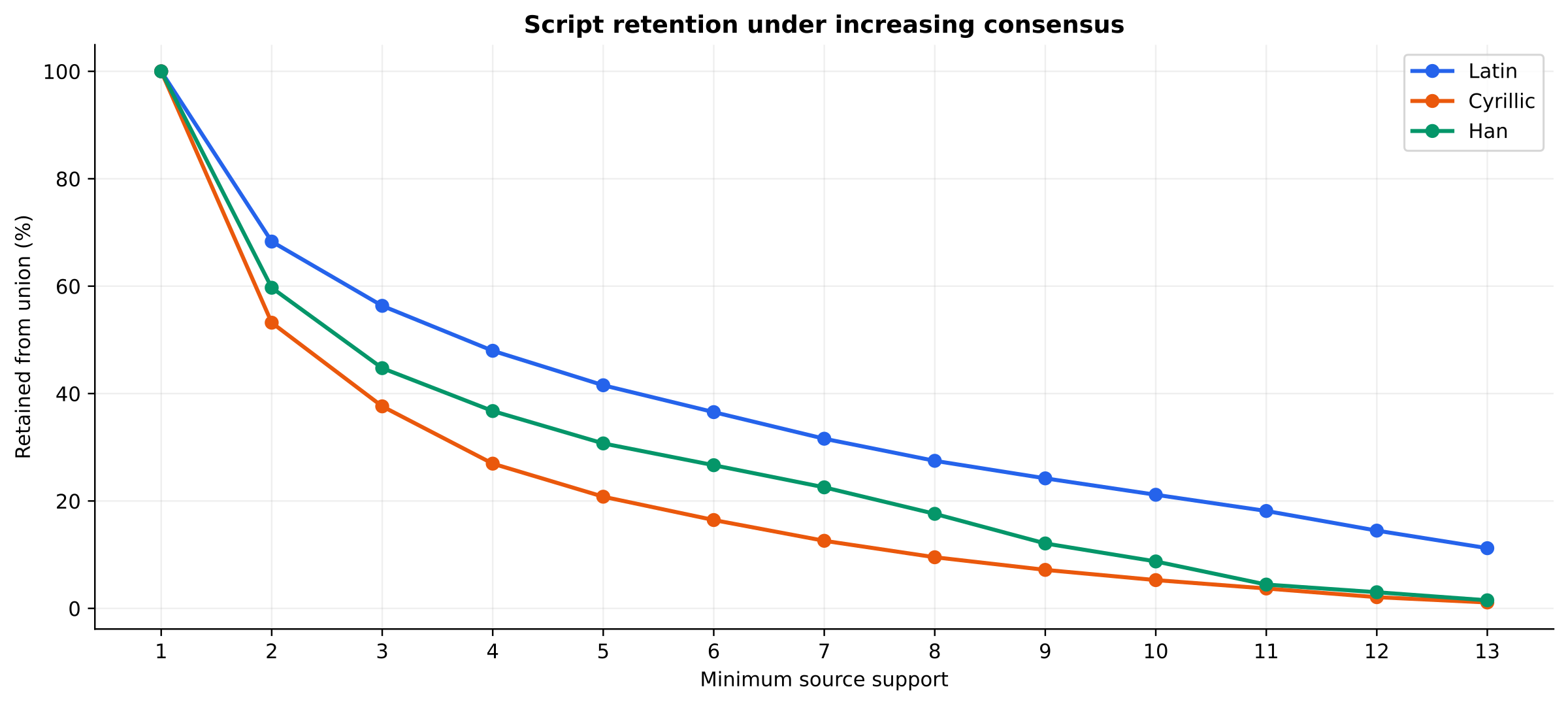}
{Retention of Latin-, Cyrillic-, and Han-containing
canonical sequences under increasing source-support
thresholds.}
{script-retention}

\subsection{Vocabulary alliances}

For a specified source-group size $m$, we consider

\begin{equation}
G_m^*\in
\arg\max_{|G|=m}
\left|\bigcap_{i\in G}V_i\right|.
\end{equation}

We additionally evaluate the balanced intersection
objective

\begin{equation}
F(G)=
\left(
N_{\mathrm{Latin}}(G)
N_{\mathrm{Cyrillic}}(G)
N_{\mathrm{Han}}(G)
\right)^{1/3},
\end{equation}

where the counts describe writing-system indicators
in the intersection associated with $G$.

The objective measures vocabulary composition,
not observed tokenization efficiency.

The combination of Amazon Ergo, Qwen4, and Gemma
maximized both examined objectives among
three-source groups.

Its strict intersection contained 131,319
sequences.
Its majority-supported inventory contained
219,147.

These inventories form the Alliance Strict
and Alliance candidate pools, respectively.

Their exact set decomposition is reported in
Appendix~\ref{app:sets}.

\subsection{Binary structural reachability}

Let $B$ denote all 256 single-byte sequences.

For candidate inventory $C$, define

\begin{align}
R_0 &= B,\\
R_{j+1} &=
R_j\cup\{uv\in C:u,v\in R_j\}.
\end{align}

The resulting fixed point $R(C)$ characterizes
the existence of binary construction trees
using permitted vocabulary entries.

A length-ordered implementation evaluates each
candidate after all of its potential shorter
parents.

\begin{proposition}
\label{prop:structural}
A candidate belongs to $R(C)$ if and only if
it possesses a finite binary construction tree
whose leaves are individual bytes and whose
internal nodes belong to the permitted inventory.
\end{proposition}

\begin{proof}
Individual bytes are reachable by initialization.

Assume the statement holds for all entries
shorter than $m$ bytes.

If a length-$m$ candidate is accepted, the
procedure has identified a split into two
reachable shorter sequences.
Both possess valid construction trees by induction.
Joining their roots produces a valid construction
tree for the candidate.

Conversely, the root of any valid construction
tree has two nonempty shorter children.
Both have already been accepted by the
length-ordered procedure, which examines their
split and accepts the candidate.
\end{proof}

Structural reachability does not guarantee
that one fixed greedy merge ordering operationally
realizes every structurally reachable sequence.

\subsection{Cross-representation failure}

Consider a three-byte Unicode character represented
by the hexadecimal byte sequence

\begin{Verbatim}
E4 B8 AD
\end{Verbatim}

A binary construction from individual bytes
requires at least one of

\begin{Verbatim}
E4 B8
B8 AD
\end{Verbatim}

as an intermediate sequence.

Neither intermediate sequence is independently
valid UTF-8.

A Unicode-oriented vocabulary with individual
byte fallback can contain the complete character
while omitting both intermediate sequences.

Consequently, intersections involving heterogeneous
representations can retain complete Unicode tokens
while eliminating their possible binary byte-level
derivations.

The two examined byte-fallback vocabularies
contained no standalone-invalid multibyte sequences.

At minimum support levels twelve and thirteen,
such fragments were therefore absent.

No Han-containing candidates were structurally
reachable at these thresholds under the specified
binary construction model.

At support eleven, the inventory admitted 510
invalid multibyte fragments, and 5,111 of the
5,158 Han-containing candidates became
structurally reachable.

This discontinuity concerns the canonicalized
candidate inventory.
It is not a failure of the original byte-fallback
tokenizers.

\subsection{UTF-8 prerequisite recovery}

For every independently decodable candidate,
we extract its constituent Unicode characters.

For each character, missing UTF-8 byte prefixes
of lengths two through the complete character
encoding length are introduced as auxiliary
candidate entries.

Let $H(C)$ denote this helper inventory.

For a permitted candidate pool $C$, the recovered
inventory is

\begin{equation}
C^+=(C\cup H(C)\cup B)\cap R(C\cup H(C)).
\end{equation}

When explicit filtering is applied, $C$ in
this expression denotes the inventory remaining
after the corresponding exclusions.

Helpers consume ordinary vocabulary capacity.

\begin{BVVTable}
{Structural reconstruction of original candidate
entries before explicit release-oriented filtering.
The recovered column excludes the additional
helpers themselves.}
{recovery}

\begin{tabular}{@{}lrrrr@{}}
\toprule
Pool & Original & Strict & Helpers & Recovered \\
\midrule
Core & 37,405 & 33,441 & 416 & 36,034 \\
Consensus 12 & 50,118 & 44,267 & 477 & 48,977 \\
Consensus 11 & 64,904 & 63,618 & 107 & 63,748 \\
Consensus 7 & 139,665 & 138,740 & 148 & 138,786 \\
Union & 591,902 & 584,836 & 142 & 585,599 \\
Alliance Strict & 131,319 & 104,660 & 560 & 129,278 \\
Alliance & 219,147 & 166,347 & 638 & 218,185 \\
\bottomrule
\end{tabular}

\end{BVVTable}

The largest increase occurred in the Alliance
inventory, where 638 helper entries restored
51,838 additional original candidates.

The number of structurally reachable Han-containing
entries increased from zero to 21,722 out of
21,730.

\BVVFigure[0.92]
{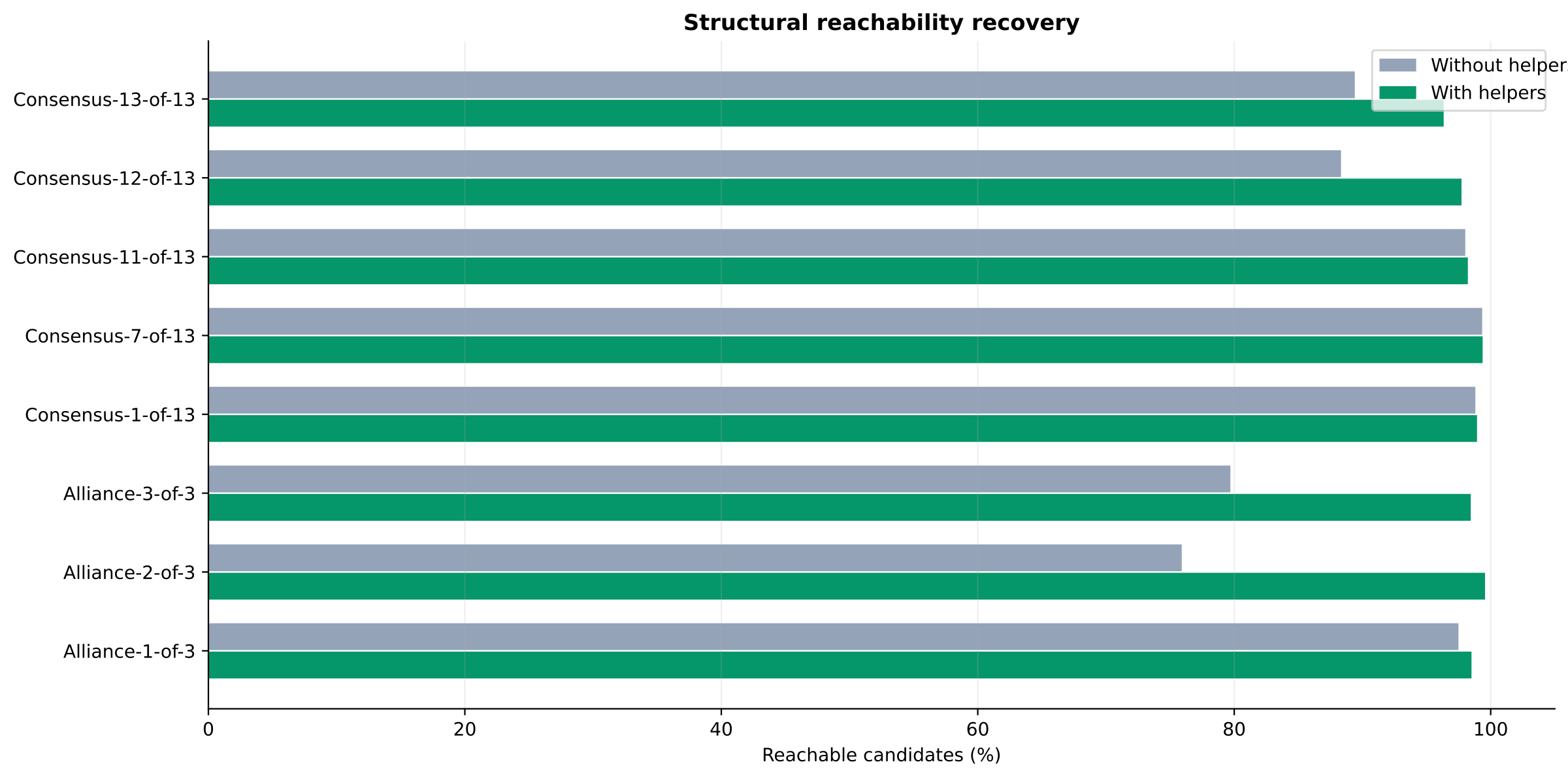}
{Structural reachability before and after
auxiliary UTF-8 prerequisite recovery.}
{reachability}

The recovery procedure is deterministic but
is not claimed to minimize the number of
auxiliary sequences.

\subsection{Final construction pools}

Explicitly excluded control-like surfaces and
remaining structurally unreachable candidates
are removed before executable synthesis.

\begin{BVVTable}
{Final candidate inventories. Unreachable denotes
remaining original entries excluded by structural
filtering after the indicated explicit exclusions.}
{pools}

\begin{tabular}{@{}lrrrrr@{}}
\toprule
Pool & Original & Filtered & Unreachable & Helpers & Final \\
\midrule
Core & 37,405 & 0 & 1,371 & 416 & 36,450 \\
Consensus 11 & 64,904 & 0 & 1,156 & 107 & 63,855 \\
Consensus 7 & 139,665 & 0 & 879 & 148 & 138,934 \\
TriLingua & 591,902 & 6,251 & 52 & 142 & 585,741 \\
Alliance Strict & 131,319 & 0 & 2,041 & 560 & 129,838 \\
Alliance & 219,147 & 0 & 962 & 638 & 218,823 \\
\bottomrule
\end{tabular}

\end{BVVTable}

The complete recovered union, referred to as
TriLingua in the construction implementation,
contains 585,741 entries.

The six materialized binary inventories occupy
approximately 19.37 MiB.

Further structural diagnostics are reported
in Appendix~\ref{app:structural}.

% ============================================================
% 5. BVV-ASM
% ============================================================

\section{BVV-ASM Synthesis Method}
\label{sec:synthesis}

\subsection{Problem formulation}

The synthesis procedure receives:

\begin{itemize}

\item published tokenizer artifacts;

\item a canonical candidate inventory;

\item an ordinary vocabulary budget;

\item optional script-allocation weights;

\item optional structural priority parameters;

\item optionally, a boundary-admissibility policy.

\end{itemize}

The output is an executable ByteLevel BPE
tokenizer containing a complete individual-byte
alphabet, contiguous token identifiers, and
an ordered binary merge sequence.

The objective is not to recover the original
source training distributions.

Instead, available ordinal evidence and source
support are used as heuristic signals for
constructing a new representation under a
specified vocabulary budget.

\subsection{Rank extraction}

For explicit Hugging Face BPE merge lists,
we identify the earliest available serialized
merge producing a candidate surface.

For tiktoken-compatible vocabularies, we use
the mergeable byte-sequence rank.

For Tekken, the special-token prefix offset
is removed where required to recover the
underlying ordinary byte rank.

Arbitrary vocabulary identifiers are not treated
as universally comparable BPE priorities.

For source $i$, normalized rank evidence is

\begin{equation}
q_i(t)=\frac{r_i(t)+1}{R_i},
\end{equation}

where $r_i(t)$ is the zero-based source-specific
rank and $R_i$ is the corresponding rank-space
size.

These normalized positions are ordinal proxy
signals rather than calibrated token probabilities.

The first output rank of a source BPE surface
also constitutes a projection of potentially
multiple incoming merge rules.

It does not preserve the complete source
merge graph.

\subsection{Cross-tokenizer rank fusion}

Let $I(t)$ denote the set of representative
sources providing usable rank evidence for
candidate $t$.

We calculate

\begin{equation}
Q(t)=
\operatorname{median}_{i\in I(t)}q_i(t).
\end{equation}

For candidates without evidence, we use $Q(t)=1$.

The basic priority is

\begin{equation}
P(t)=
\left(
\frac{\max(1,s(t))}{n}
\right)^\alpha
\frac{1}{1+\lambda Q(t)}.
\label{eq:priority}
\end{equation}

The principal construction experiments use

\begin{equation}
\alpha=0.5,\qquad\lambda=10.
\end{equation}

The support component favors agreement among
published vocabulary artifacts.

The rank component favors candidates occurring
relatively early in their respective source
rank spaces.

\subsection{Script-conditioned rank normalization}

A candidate may occur relatively late in the
global rank space of an English-dominant source
while ranking among its earliest Cyrillic or
Han entries.

For candidate $t$ belonging to scheduling category
$c$, let $E_{i,c}$ denote the evidence-bearing
entries of that category in the current candidate
pool for source $i$.

The within-category rank is

\begin{equation}
q_{i,c}(t)=
\frac{\operatorname{position}_{i,c}(t)}
{|E_{i,c}|}.
\end{equation}

The combined rank is

\begin{equation}
q_i^*(t)=
(1-\eta)q_i(t)+\eta q_{i,c}(t).
\end{equation}

The subsequent median aggregation operates on
these combined rank observations.

Balanced, publicly named Tri, and Backbone use
$\eta=0.8$.

Dynamic, publicly named General, and Quota use
$\eta=0$.

\subsection{Executable merge construction}

The ordinary vocabulary is initialized with
all individual bytes.

For a candidate $t$, let $\Replay(t,M)$ denote
the segmentation produced by the currently
constructed ordered merge list $M$.

If

\begin{equation}
\Replay(t,M)=(u,v),
\qquad uv=t,
\end{equation}

the procedure appends the rule

\begin{equation}
(u,v)\longrightarrow t.
\end{equation}

The resulting token receives the next available
ordinary identifier.

The procedure adds at most one incoming merge
rule per new vocabulary surface.

Candidates with more than two current components
require additional intermediate merges before
they can be admitted.

The acceptance condition is related to BPE-guided
insertion \citep{didenko2026}, but is embedded
here in a multi-source budget-constrained
scheduling procedure.

\begin{proposition}
\label{prop:atomicity}
Under the reference replay semantics, a fresh
merge appended when a candidate currently
reduces to exactly two components constructs
that candidate as one token in isolation.
\end{proposition}

\begin{proof}
All earlier merge priorities remain unchanged.

Replay therefore first reaches the same
two-component segmentation.

The new lower-priority rule combines those
components into the intended token.

Later appended rules cannot change this completed
isolated segmentation because no adjacent pair
remains.
\end{proof}

The proposition concerns the constructed
byte-level merge semantics.

Additional runtime pre-tokenization boundaries
can prevent the corresponding merge sequence
from being applied to an entire input surface.

\subsection{Static multipass scheduling}

The initial Static-v1 algorithm orders candidate
entries by decreasing priority and processes
them sequentially.

Unavailable candidates are deferred until the
next complete pass.

This can introduce dependency starvation.

A high-priority candidate may become executable
during a pass after creation of an intermediate
token.
However, the candidate is not reconsidered until
a subsequent pass.

If the vocabulary budget is exhausted before that
pass begins, the candidate is omitted.

This behavior is particularly relevant when
the candidate pool substantially exceeds the
available vocabulary budget.

\subsection{Event-driven dependency scheduling}

Suppose the current segmentation is

\begin{equation}
\Replay(t,M)=(p_1,p_2,\ldots,p_m),
\qquad m>2.
\end{equation}

We identify admissible adjacent dependencies

\begin{equation}
D(t)=
\{p_jp_{j+1}:
1\leq j<m,\;
p_jp_{j+1}\in C\setminus V\}.
\end{equation}

For each dependency, the candidate is registered
as a waiting consumer.

When a new token becomes available, all candidates
currently waiting for that token are reactivated.

Obsolete subscriptions are removed and the
segmentation is recomputed upon reconsideration.

If no admissible next merge remains under the
current construction policy, the candidate is
marked as blocked.

\medskip

\noindent
\textbf{Algorithm 1. Event-driven BPE construction}

\begin{Verbatim}
Input:
    Candidate inventory C containing individual bytes
    Priority function P
    Ordinary vocabulary budget K >= 256

Initialize:
    V = all individual bytes
    M = empty merge list
    Q = priority queues containing C minus V
    W = dependency-to-candidate index

while size(V) < K and Q is not empty:

    t = select next candidate from Q
    p = replay(t, M)

    if size(p) == 2:

        append merge (p[0], p[1]) -> t
        insert t into V

        for each candidate u waiting for t:
            remove obsolete subscriptions of u
            reactivate u in Q

    else:

        D = admissible adjacent dependencies of p

        if D is not empty:
            register t as waiting for D
        else:
            mark t as blocked

return V, M
\end{Verbatim}

The algorithm does not enumerate every possible
binary construction tree.

It operates on the decomposition exposed by
the evolving merge order.

The implementation maintains complementary
indices from dependencies to waiting candidates
and from candidates to current dependencies.

\subsection{Script-balanced scheduling}

The balanced scheduler partitions non-byte
candidates into eight mutually exclusive categories.

\begin{BVVTable}
{Soft script-allocation policy used in the
principal balanced constructions.}
{quotas}

\begin{tabular}{@{}lr@{}}
\toprule
Category & Target weight \\
\midrule
Latin & 40.0\% \\
Cyrillic & 18.0\% \\
Han & 28.0\% \\
Partial UTF-8 & 2.0\% \\
Number & 1.0\% \\
Whitespace & 0.5\% \\
Mixed & 0.5\% \\
Other & 10.0\% \\
\midrule
Total & 100.0\% \\
\bottomrule
\end{tabular}

\end{BVVTable}

Let $A$ be the set of active categories at
the currently selected scheduling tier.

Let $n_c$ denote the number of accepted merges
in category $c$, and $w_c$ its target weight.

The next active category is selected according to

\begin{equation}
c^*\in\arg\min_{c\in A}\frac{n_c}{w_c}.
\end{equation}

The highest-priority active candidate from the
selected category is then evaluated.

Allocation is soft: temporarily blocked or
exhausted categories do not prevent progress
in other categories.

The categories represent writing systems and
structural token properties rather than explicit
language labels.

They should not be confused with the overlapping
writing-system indicators used for descriptive
vocabulary statistics.

\subsection{Optional structural priors}

The Backbone configuration combines three
additional mechanisms.

First, Unicode anchors elevate selected
single-character Cyrillic and highly supported
Han entries and specific UTF-8 prefixes.

Second, dependency priority inheritance propagates
a fraction of a candidate's priority to components
of a preferred structural decomposition:

\begin{equation}
P'(u)=\max(P(u),\delta P(t)).
\end{equation}

The principal configuration uses $\delta=0.90$.

Third, majority-supported candidates receive
a multiplicative priority boost:

\begin{equation}
P'(t)=
\begin{cases}
\kappa P(t),
&s(t)\geq\lceil n/2\rceil,\\
P(t),&\text{otherwise}.
\end{cases}
\end{equation}

We use $\kappa=2$.

The consensus backbone is a preference mechanism,
not a requirement that every majority-supported
candidate be retained.

These mechanisms are evaluated principally as a
combined configuration.
Their individual causal contributions are not
identified by the principal comparison.

\subsection{Deterministic ordering and export}

For principal ordinary candidates, the recorded
tie-breaking hierarchy is:

\begin{enumerate}

\item descending aggregate priority;

\item descending source support;

\item increasing byte length;

\item lexicographic byte order.

\end{enumerate}

Helper entries are processed with an earlier
priority tier and increasing byte length.

The unrestricted synthesized configurations use:

\begin{itemize}

\item identity normalization;

\item reversible ByteLevel serialization;

\item disabled automatic prefix spaces;

\item disabled regex-based splitting;

\item no whole-piece merge bypass.

\end{itemize}

The principal original construction budget is
131,072 positions, of which 256 are reserved
for the control protocol.

The ordinary vocabulary therefore contains
130,816 entries and 130,560 ordered merge rules.

The relationship between ordinary and total
vocabulary capacity is formalized in
Section~\ref{sec:protocol}.

\subsection{Prefix monotonicity}

\begin{proposition}
\label{prop:prefix}
Let $M_a$ and $M_b$ be nested prefixes of the
same append-only merge sequence with $a<b$.

Under unchanged byte-level pre-tokenization and
the specified replay semantics,

\begin{equation}
N_{M_b}(x)\leq N_{M_a}(x).
\end{equation}
\end{proposition}

\begin{proof}
All rules belonging to the shorter prefix retain
their previous priorities.

The newly appended rules have lower priority
and introduce fresh output symbols.

Replay therefore reaches the shorter-prefix
segmentation before permitting additional
lower-priority operations.

Every additional successful binary merge reduces
the current symbol count by one.
\end{proof}

The proposition concerns nested prefixes only.

It does not imply that independently constructed
larger vocabularies necessarily produce shorter
segmentations.

Implementation details and computational
complexity are discussed in
Appendix~\ref{app:algorithm}.

% ============================================================
% 6. Optimal segmentation
% ============================================================

\section{Optimal Segmentation and Loss Decomposition}
\label{sec:oracle}

\subsection{Minimum-token segmentation}

For a byte string $x$ of length $L$ and
vocabulary $V$, define

\begin{align}
D(0)&=0,\\
D(j)&=
\min_{\substack{0\leq i<j\\x[i:j]\in V}}
\left(D(i)+1\right).
\end{align}

The minimum attainable token count is $D(L)$.

Each byte position is a vertex of a directed
acyclic graph.
Every dictionary match contributes a unit-cost
edge.

We enumerate matches using Aho--Corasick
\citep{aho1975} and solve the resulting
shortest-path recurrence.

The implementation resolves ties by preferring
the longer final token.

This is an application of the fixed-vocabulary
minimum-token objective investigated by
PathPiece \citep{schmidt2024}.

\begin{proposition}
\label{prop:oracle}
If $V$ contains every individual byte, the
dynamic-programming recurrence returns the
minimum token count for every finite input
byte string.
\end{proposition}

\begin{proof}
A complete segmentation exists because every
individual byte is available.

The final token of a segmentation of $x[0:j]$
must correspond to a dictionary match $x[i:j]$.

In an optimal solution the preceding prefix
must itself be optimally segmented.
Otherwise, replacing it with a shorter segmentation
would reduce the total token count.

The recurrence considers every admissible final
token and therefore determines the minimum.
\end{proof}

For $z$ reported dictionary matches, the
post-construction matching and dynamic-programming
stage requires

\begin{equation}
O(L+z)
\end{equation}

time and linear dynamic-programming storage.

\subsection{Selection and ordering differences}

Let $C$ be a complete candidate inventory,
$V\subseteq C$ a selected vocabulary, and $M$
an executable BPE merge list over $V$.

For identical input bytes and compatible
segmentation constraints,

\begin{equation}
N_C^*\leq N_V^*\leq N_M.
\end{equation}

We define

\begin{align}
L_{\mathrm{selection}}
&=N_V^*-N_C^*,\\
L_{\mathrm{ordering}}
&=N_M-N_V^*,\\
L_{\mathrm{total}}
&=N_M-N_C^*.
\end{align}

Consequently,

\begin{equation}
L_{\mathrm{total}}=
L_{\mathrm{selection}}+
L_{\mathrm{ordering}}.
\label{eq:decomposition}
\end{equation}

The selection component includes the effect of
reducing vocabulary capacity.

The ordering component measures the difference
between the executed segmentation and unrestricted
dictionary segmentation over the selected
vocabulary.

It does not imply that another fixed BPE ordering
can necessarily attain the dictionary minimum.

The decomposition is exact at the level of token
counts.
It is not a causal decomposition of the synthesis
algorithm because vocabulary selection and merge
ordering interact during construction.

\subsection{Segmentation regret}

For a fixed vocabulary, define

\begin{equation}
\Regret(T)=
100\left(\frac{N_T}{N^*}-1\right),
\end{equation}

where $N^*$ denotes the minimum token count on
the same input.

The regret experiments additionally include
forward longest-match, backward longest-match,
and byte-only segmentation.

These policies permit direct comparison of
segmentation behavior without changing the
underlying vocabulary or identifier assignments.

% ============================================================
% 7. Experimental protocol
% ============================================================

\section{Corpora and Experimental Protocol}
\label{sec:experimental}

\subsection{Evaluation collections}

The principal corpus uses the November 2023
Wikipedia snapshot distributed through the
Wikimedia Wikipedia dataset
\citep{wikimedia2023}.

The primary language editions are Russian,
English, and Chinese, collectively TRI.

The additional-language evaluation, XL40,
contains forty further Wikipedia editions.

\begin{BVVTable}
{Frozen evaluation collections. Fresh Wikipedia
and Wikisource provide additional neural evaluation
conditions. XL40 is evaluated intrinsically.}
{corpora}

\begin{tabular}{@{}lrrr@{}}
\toprule
Collection & Languages & Documents & UTF-8 bytes \\
\midrule
TRI validation & 3 & 1,619 & 6,318,575 \\
TRI test & 3 & 1,437 & 6,299,068 \\
Fresh Wikipedia & 3 & 1,641 & 6,361,555 \\
Wikisource & 3 & 395 & 6,315,028 \\
XL40 test & 40 & 8,482 & 43,201,608 \\
\bottomrule
\end{tabular}

\end{BVVTable}

\begin{BVVTable}
{Primary Wikipedia evaluation document counts.}
{tri-documents}

\begin{tabular}{@{}lrr@{}}
\toprule
Language & Validation & Test \\
\midrule
Russian & 502 & 440 \\
English & 778 & 685 \\
Chinese & 339 & 312 \\
\midrule
Total & 1,619 & 1,437 \\
\bottomrule
\end{tabular}

\end{BVVTable}

Intrinsic evaluation processes complete articles.

The original Unicode input is preserved.

A separate content digest computed after NFC
normalization and whitespace collapsing is used
for canonical document duplicate detection and
deterministic split assignment.

The normalization used for duplicate detection
does not modify the stored evaluation text.

Fresh Wikipedia contains additional documents
from the same snapshot after exclusion of
previously used canonical test documents.

Wikisource contains a frozen sample of Russian,
English, and Chinese main-namespace pages.

Page revisions and extracted-text checksums
were recorded.

Wikisource constitutes a different textual
collection, but is not assumed to consist
exclusively of fiction or to be free of shared
quotations and subdocument overlap with Wikipedia.

\subsection{Development and evaluation separation}

An additional training subset was prepared during
the broader experimental program.

The corpus-free synthesis algorithms do not read
this training subset or estimate pair frequencies
from it.

It is subsequently used in the controlled
frequency-training and neural experiments.

Validation measurements informed methodological
development.

The principal original Backbone configuration was
selected before the designated primary intrinsic
test evaluation.

The large-vocabulary experiments, boundary
ablations, and neural experiments were subsequently
conducted as extensions of the established
evaluation program.

These extensions reuse previously examined
evaluation collections.

Fresh Wikipedia provides an additional set of
documents from the same underlying source rather
than an independently sampled new domain.

\subsection{Intrinsic metrics}

For language $\ell$ and tokenizer $T$, denote
total emitted tokens by $N_\ell(T)$, total input
bytes by $B_\ell$, and total Unicode code points
by $C_\ell$.

Bytes per token and characters per token are

\begin{align}
\BPT_\ell(T)&=\frac{B_\ell}{N_\ell(T)},\\
\CPT_\ell(T)&=\frac{C_\ell}{N_\ell(T)}.
\end{align}

For language group $G$, macro token cost is

\begin{equation}
\TPB_G(T)=
\frac{1}{|G|}
\sum_{\ell\in G}\frac{N_\ell(T)}{B_\ell}.
\end{equation}

The reported Macro BPT is

\begin{equation}
\MacroBPT_G(T)=\frac{1}{\TPB_G(T)}.
\label{eq:macro-bpt}
\end{equation}

This is the harmonic mean of the individual
language BPT values.

Pooled bytes per token are defined as

\begin{equation}
\MicroBPT_G(T)=
\frac{\sum_{\ell\in G}B_\ell}
{\sum_{\ell\in G}N_\ell(T)}.
\end{equation}

Unlike Macro BPT, this measure weights languages
according to their input byte counts.

Relative normalized token savings are

\begin{equation}
S_G(T,R)=
100\left(
1-\frac{\TPB_G(T)}{\TPB_G(R)}
\right).
\label{eq:saving}
\end{equation}

Positive values indicate lower normalized token
cost for $T$ relative to reference $R$.

Multilingual efficiency comparisons use Macro BPT,
whereas same-vocabulary segmentation regret is
calculated from aggregate token counts.

Consequently, reported Macro BPT values need
not equal the ratio of aggregate input bytes to
aggregate emitted tokens.

\subsection{Intrinsic statistical evaluation}

We use paired document-level bootstrap resampling
with 10,000 repetitions \citep{efron1979}.

Documents are resampled independently within
each language.

The same sampled indices are used for both
tokenizers in each paired comparison.

We report percentile-based 95\% confidence
intervals.

XL40 paired comparisons retain only documents
reconstructed exactly by both compared tokenizers.

The intervals measure document-sampling variability
conditional on the selected languages, domains,
and evaluated configurations.

They are not simultaneous confidence intervals
across all reported comparisons.

Neural seed variation and neural document
resampling are treated separately in
Section~\ref{sec:neural-statistics}.

\subsection{Intrinsic implementation environment}

The reference synthesis implementation uses
Python and native tokenizer runtimes.

The recorded original synthesis environment
includes Hugging Face Tokenizers 1.0.1 and
tiktoken 0.14.0.

Construction experiments were performed on an
AMD Ryzen 9 7940HS processor without GPU
acceleration.

Construction timings exclude initial source
acquisition, preliminary vocabulary analysis,
and candidate-pool materialization.

Runtime segmentation timings include the
measured Python interfaces and their respective
backend implementations.

The subsequent neural campaign uses a separate
software and hardware environment, documented
in Section~\ref{sec:neural-hardware}.

% ============================================================
% 8. Intrinsic results
% ============================================================

\section{Intrinsic Construction Results}
\label{sec:intrinsic}

\subsection{Construction ablation}

\begin{BVVTable}
{Construction ablation at 130,816 ordinary
vocabulary entries. All configurations use
identity normalization and unrestricted
ByteLevel execution.}
{construction-ablation}

\begin{tabular}{@{}lrr@{}}
\toprule
Method & Validation Macro BPT & Test Macro BPT \\
\midrule
Static-v1 & 3.4546 & 3.4577 \\
Dynamic / General & 4.2806 & 4.3057 \\
Quota & 4.6178 & 4.6453 \\
Balanced / Tri & 4.6539 & 4.6750 \\
Backbone & \textbf{4.6564} & \textbf{4.6776} \\
\bottomrule
\end{tabular}

\end{BVVTable}

Replacing static multipass scheduling with
event-driven reactivation increased validation
Macro BPT by approximately 23.9\%.

Chinese validation token count decreased from
799,632 to 541,647.

The proportion of emitted standalone-invalid
UTF-8 fragments on Chinese text decreased from
approximately 43.91\% to 2.09\%.

For the three-source Alliance inventory, dynamic
scheduling reduced Russian validation token count
from 792,409 to 410,237 without changing the
candidate inventory or final vocabulary budget.

Scheduling therefore affects not only merge order
but also the subset of vocabulary entries admitted
under a finite capacity constraint.

\BVVFigure[0.91]
{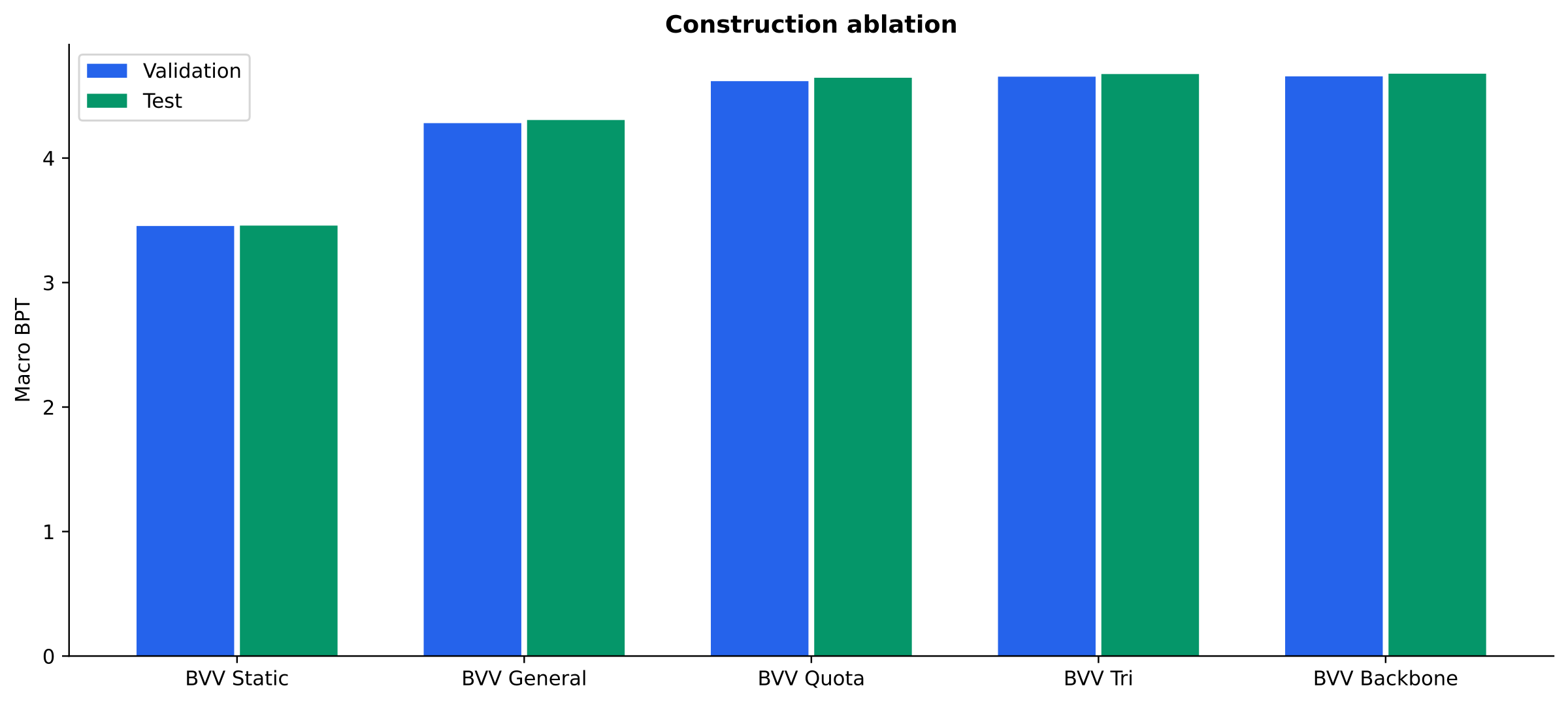}
{Construction ablation at equal ordinary
vocabulary size.}
{construction-ablation}

\subsection{Script allocation}

Dynamic selected 82,764 Latin-bearing,
4,002 Cyrillic-bearing, and 23,829 Han-bearing
entries.

Quota selected 52,687, 23,722, and 36,777,
respectively.

Relative to Dynamic, Quota reduced Russian
validation token count by 95,115 and Chinese
token count by 26,609.

The English token count increased by 14,274.

The net reduction was 107,450 tokens.

Script-conditioned rank normalization produced
a further reduction of 10,637 tokens while
retaining a closely comparable script composition.

The difference between Balanced and Backbone
was substantially smaller: 720 validation tokens
across 1,619 documents.

These measurements identify dynamic scheduling
and script allocation as the principal observed
improvements in the reported intervention
sequence.

\subsection{Selection and ordering at bounded capacity}

\begin{BVVTable}
{Validation token-count differences relative to
the full 585,741-entry dictionary reference.
All selected vocabularies contain 130,816
ordinary entries.}
{bounded-decomposition}

\begin{tabular}{@{}lrrr@{}}
\toprule
Configuration & Selection & Ordering & Total \\
\midrule
Static-v1 & 606,462 & 33,805 & 640,267 \\
Dynamic & 266,187 & 21,215 & 287,402 \\
Quota & 161,121 & 18,831 & 179,952 \\
Balanced & 149,963 & 19,352 & 169,315 \\
Backbone & 149,720 & 18,875 & 168,595 \\
\bottomrule
\end{tabular}

\end{BVVTable}

At this vocabulary capacity, the difference
associated with vocabulary selection accounts
for most of the gap relative to the complete
dictionary inventory.

For Backbone, selection accounts for approximately
88.8\% of the measured validation gap.

The corresponding proportion for Static-v1 is
approximately 94.7\%.

\BVVFigure[0.92]
{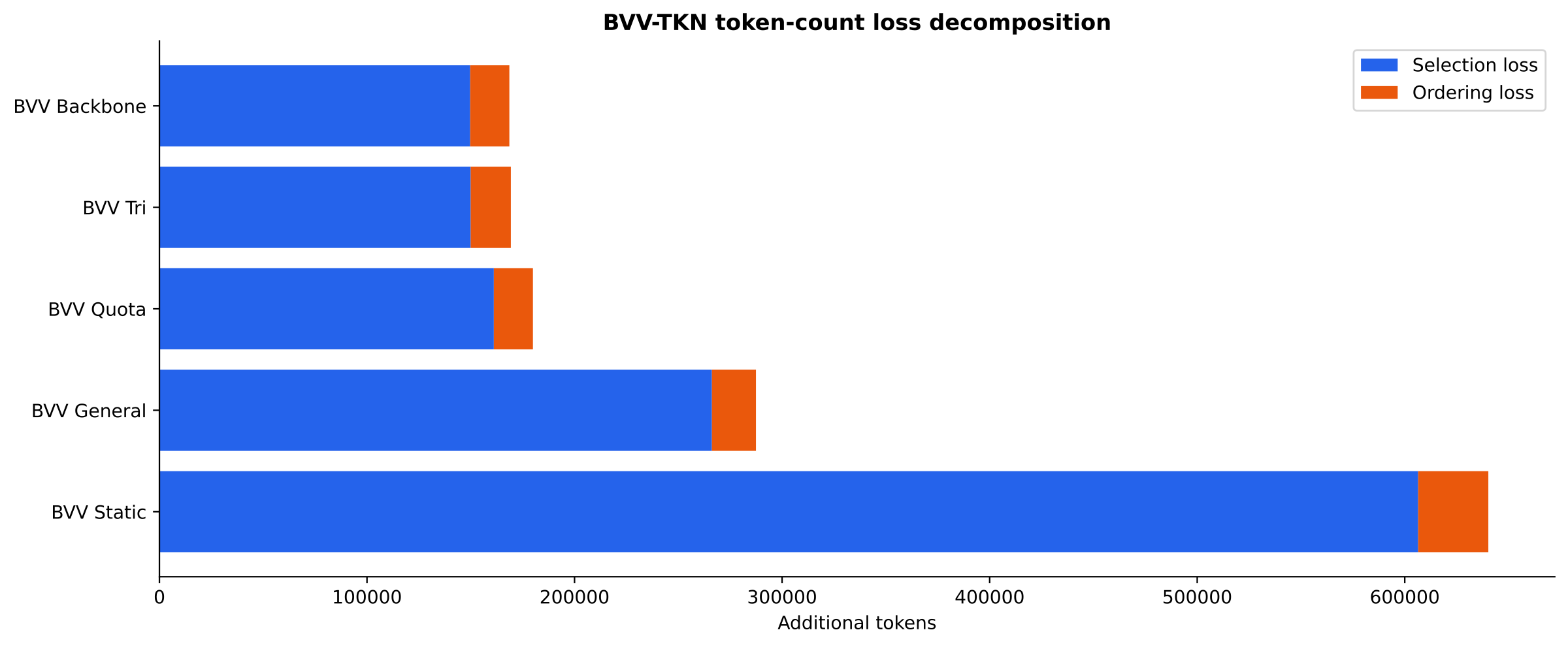}
{Selection and ordering differences for bounded
vocabulary synthesis, measured relative to the
complete recovered dictionary.}
{bounded-decomposition}

The relative importance of the two components
changes substantially when the vocabulary budget
is relaxed, as shown in Section~\ref{sec:giant}.

\subsection{Original source-tokenizer comparison}

\begin{BVVTable}
{Primary held-out Wikipedia evaluation.
Higher BPT is better. Source vocabulary sizes
may include special or reserved identifiers.
The BVV row reports ordinary vocabulary size.}
{industrial-comparison}

\begin{tabular}{@{}lrrrrr@{}}
\toprule
Tokenizer & Vocabulary & RU & EN & ZH & Macro \\
\midrule
\textbf{BVV Backbone}
& 130,816 & \textbf{5.9719} & 4.3172
& \textbf{4.1275} & \textbf{4.6776} \\
MiniMax & 200,061 & 5.0242 & \textbf{4.5517}
& 4.0465 & 4.5054 \\
DeepSeek & 129,280 & 5.0897 & 4.4497 & 3.9741 & 4.4587 \\
Qwen4 & 248,320 & 5.3797 & 4.1960 & 3.8791 & 4.3988 \\
Amazon & 262,144 & 5.6367 & 4.2629 & 3.6299 & 4.3637 \\
GLM & 154,856 & 5.4553 & 4.4034 & 3.5766 & 4.3478 \\
Gemma & 262,144 & 5.4320 & 4.2682 & 3.4935 & 4.2576 \\
GPT-OSS & 200,019 & 5.5941 & 4.4856 & 3.1906 & 4.1951 \\
Kimi & 163,840 & 4.3169 & 4.4098 & 3.6984 & 4.1163 \\
Mistral & 204,800 & 5.7426 & 4.3498 & 3.0583 & 4.1039 \\
MiMo & 151,675 & 4.4539 & 4.2093 & 3.5857 & 4.0487 \\
Ring & 157,153 & 4.4445 & 4.1251 & 3.5585 & 4.0084 \\
LongCat & 163,840 & 3.5395 & 4.2539 & 4.1100 & 3.9427 \\
Nemotron & 131,072 & 5.2029 & 4.2064 & 2.8460 & 3.8397 \\
\bottomrule
\end{tabular}

\end{BVVTable}

Backbone achieved the highest Macro BPT within
the original source comparison panel.

Its normalized token cost was 3.68\% below
MiniMax and 4.68\% below DeepSeek.

\begin{BVVTable}
{Paired primary-test document-bootstrap savings
for Backbone.}
{intrinsic-bootstrap}

\begin{tabular}{@{}lrr@{}}
\toprule
Reference & Saving & 95\% CI \\
\midrule
MiniMax & 3.68\% & 3.42--3.94\% \\
DeepSeek & 4.68\% & 4.48--4.89\% \\
Qwen4 & 5.96\% & 5.60--6.36\% \\
Amazon & 6.71\% & 6.11--7.33\% \\
Mistral & 12.26\% & 11.78--12.72\% \\
LongCat & 15.71\% & 15.33--16.10\% \\
\bottomrule
\end{tabular}

\end{BVVTable}

On Russian, Backbone required 3.84\% fewer
tokens than Mistral, with a 95\% interval of
3.52--4.16\%.

On English, Backbone required 5.43\% more
tokens than MiniMax.

On Chinese, Backbone used 0.42\% fewer tokens
than LongCat, but the confidence interval extended
from $-0.52\%$ to $+1.44\%$.

We therefore do not establish a clear advantage
over LongCat on Chinese.

\BVVFigure[0.86]
{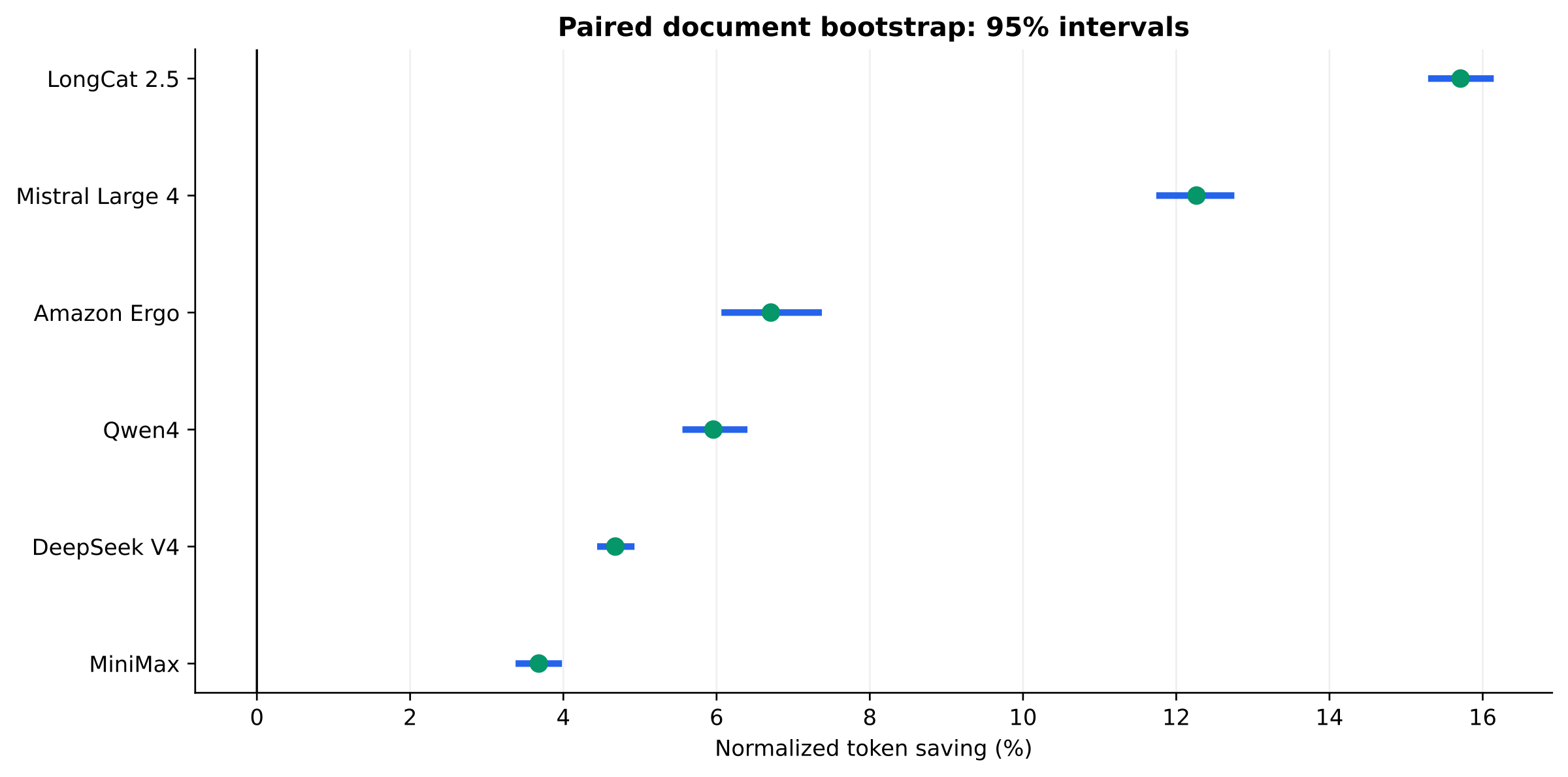}
{Paired document-bootstrap intervals for primary
normalized token savings relative to selected
source tokenizers.}
{intrinsic-bootstrap}

These comparisons concern complete tokenizer
configurations with their respective execution
policies.

They do not isolate vocabulary construction
from pre-tokenization, normalization, or source
vocabulary-allocation differences.

The controlled corpus-trained baselines introduced
later provide a separate comparison.

\subsection{Nested vocabulary scaling}

The append-only construction permits smaller
executable tokenizers to be extracted by retaining
prefixes of the ordered merge list.

\begin{BVVTable}
{Nested Backbone prefixes on the primary test.
These are ordinary vocabulary sizes before adding
protocol positions.}
{backbone-prefixes}

\begin{tabular}{@{}rr@{}}
\toprule
Ordinary vocabulary & Macro BPT \\
\midrule
4,096 & 1.5051 \\
8,192 & 2.8051 \\
16,384 & 3.3878 \\
24,576 & 3.7088 \\
32,768 & 3.8788 \\
49,152 & 4.1127 \\
65,536 & 4.2630 \\
98,304 & 4.4942 \\
122,880 & 4.6350 \\
127,997 & 4.6643 \\
129,280 & 4.6695 \\
130,816 & 4.6776 \\
\bottomrule
\end{tabular}

\end{BVVTable}

A 98,304-ordinary-entry prefix of Balanced
achieved 4.509876 Macro BPT, numerically close
to MiniMax's 4.505424.

This exploratory comparison does not establish
statistically significant superiority.

A prefix of a large tokenizer is also not
necessarily an optimal independently constructed
small tokenizer.

\BVVFigure[0.90]
{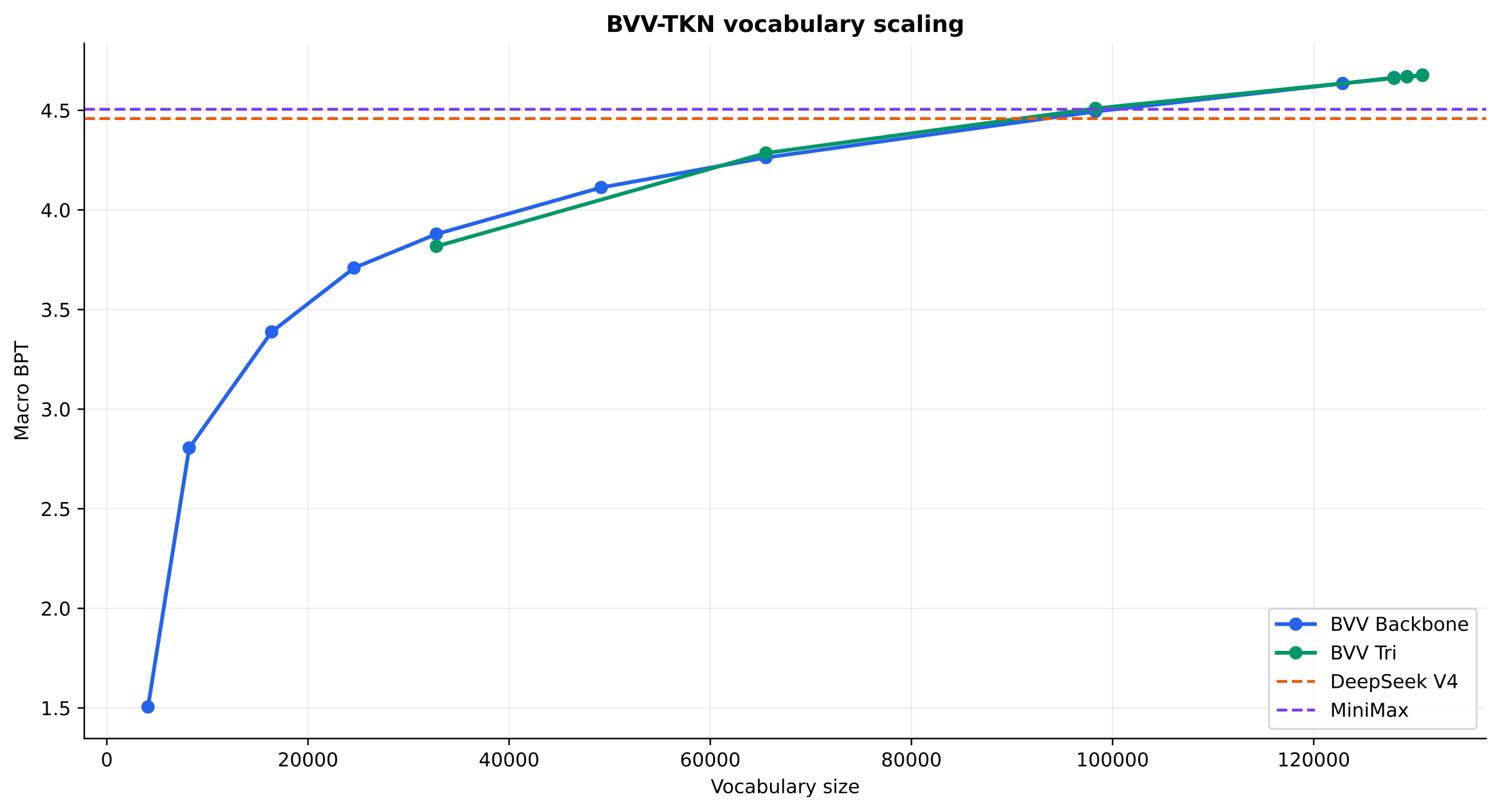}
{Vocabulary scaling through nested executable
BPE merge prefixes.}
{ordinary-scaling}

The neural capacity experiment in
Section~\ref{sec:vocabulary-scaling} investigates
whether the monotonic intrinsic improvements
extend to neural prediction.

% ============================================================
% 9. Cross-lingual evaluation
% ============================================================

\section{Cross-Lingual Intrinsic Transfer}
\label{sec:xl40}

\subsection{Additional-language evaluation}

The frozen original XL40 experiment evaluates
thirteen source representatives and nine
synthesized configurations on forty additional
Wikipedia language editions.

\begin{BVVTable}
{Original XL40 comparison panel. The subsequent
giant-vocabulary and frequency-training
experiments are reported separately. Lower
mean rank is better.}
{xl40}

\begin{tabular}{@{}lrrr@{}}
\toprule
Tokenizer & Vocabulary & Macro BPT & Mean rank \\
\midrule
Amazon & 262,144 & 4.4371 & 3.30 \\
Mistral & 204,800 & 4.3970 & 3.95 \\
GPT-OSS & 200,019 & 4.3772 & 4.38 \\
Gemma & 262,144 & 4.2345 & 4.55 \\
Nemotron & 131,072 & 4.0747 & 6.25 \\
Qwen4 & 248,320 & 3.9118 & 7.43 \\
BVV Dynamic & 130,816 & 3.8056 & 9.68 \\
BVV Alliance & 130,816 & 3.7662 & 10.10 \\
BVV Balanced & 130,816 & 3.7437 & 10.70 \\
BVV Backbone & 130,816 & 3.7280 & 10.38 \\
BVV Quota & 130,816 & 3.7254 & 11.00 \\
DeepSeek & 129,280 & 3.6070 & 11.05 \\
BVV Consensus & 130,816 & 3.5622 & 12.50 \\
BVV Balanced 96K & 98,304 & 3.5175 & 14.23 \\
Kimi & 163,840 & 3.3096 & 15.98 \\
BVV Backbone 64K & 65,536 & 3.2667 & 16.78 \\
MiniMax & 200,061 & 3.1287 & 11.65 \\
GLM & 154,856 & 3.0175 & 13.73 \\
MiMo & 151,675 & 2.9237 & 17.13 \\
Ring & 157,153 & 2.8453 & 17.20 \\
LongCat & 163,840 & 2.4617 & 19.10 \\
BVV Core 32K & 32,512 & 2.1579 & 21.98 \\
\bottomrule
\end{tabular}

\end{BVVTable}

Amazon Ergo achieved the highest XL40 Macro BPT
and the lowest mean rank.

Mistral achieved the largest number of individual
language wins.

Dynamic achieved the highest XL40 Macro BPT
among synthesized tokenizers in the original
comparison panel.

The ordering of all twenty-two configurations
by Macro BPT was identical on the XL40 validation
and test splits.

This stability concerns document sampling within
the selected Wikipedia editions rather than
cross-domain generalization.

\BVVFigure[0.95]
{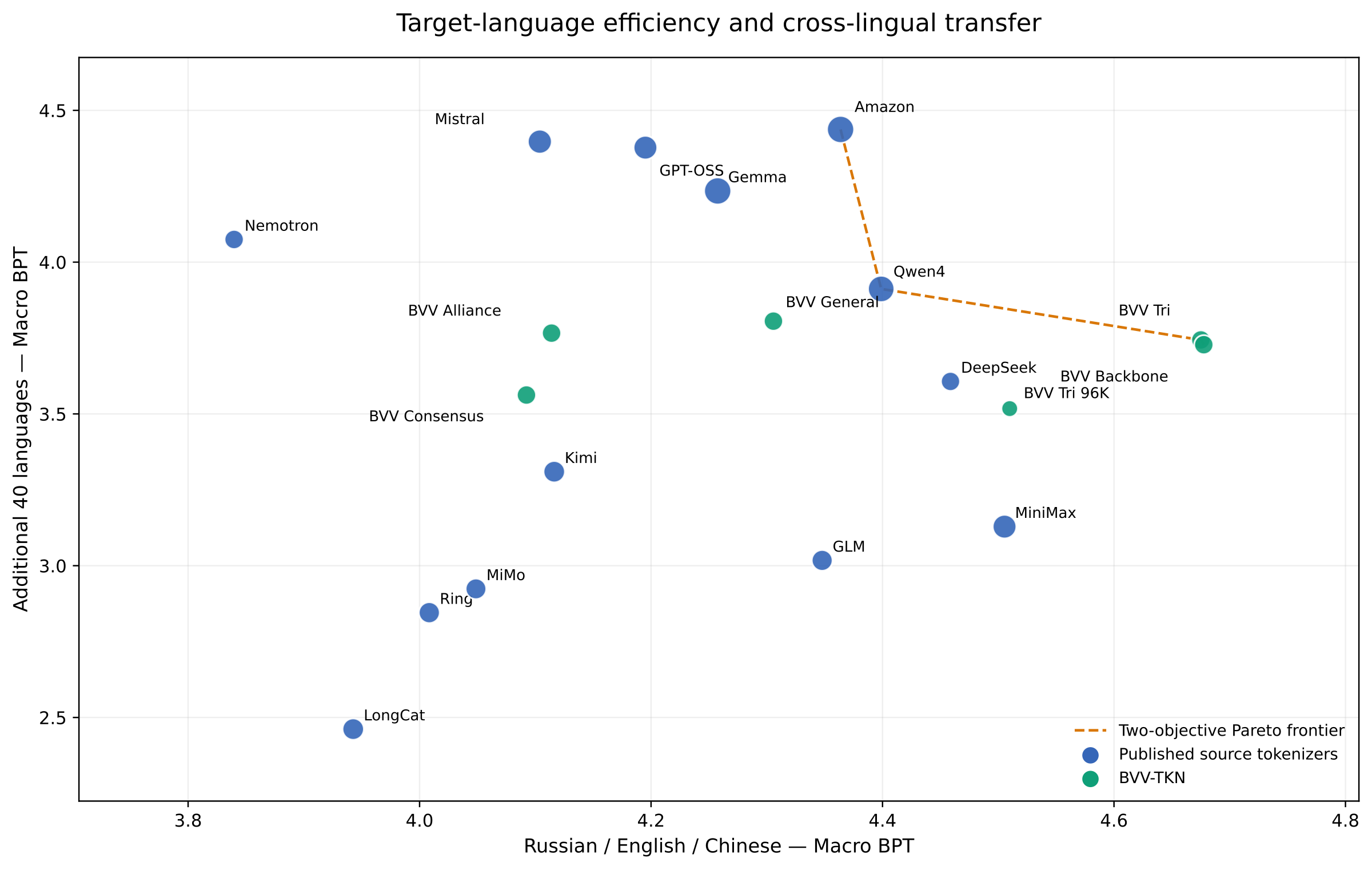}
{Target-language versus XL40 representation
efficiency. The original Pareto comparison
excludes the subsequent giant-vocabulary and
frequency-training experiments.}
{tradeoff}

\subsection{Script-level effects}

Relative to Dynamic, Backbone reduced token
counts by 19.87\% for Ukrainian, 16.89\%
for Belarusian, 16.30\% for Bulgarian, and
17.27\% for Macedonian.

The corresponding reductions were 25.99\%
for Kazakh and 27.86\% for Mongolian.

These observations are consistent with transfer
associated with writing-system allocation.

They do not independently establish script
membership as the exclusive causal mechanism.

The opposite direction was observed for all
seventeen additional predominantly Latin-script
language editions.

Backbone required approximately 5.05--12.95\%
more tokens than Dynamic on these languages.

The six-language Indic group also exhibited
increased representation costs relative to
Dynamic.

These results illustrate the distinction between
allocating vocabulary to a writing system and
optimizing representation for every language
using that writing system.

\BVVFigure[1.00]
{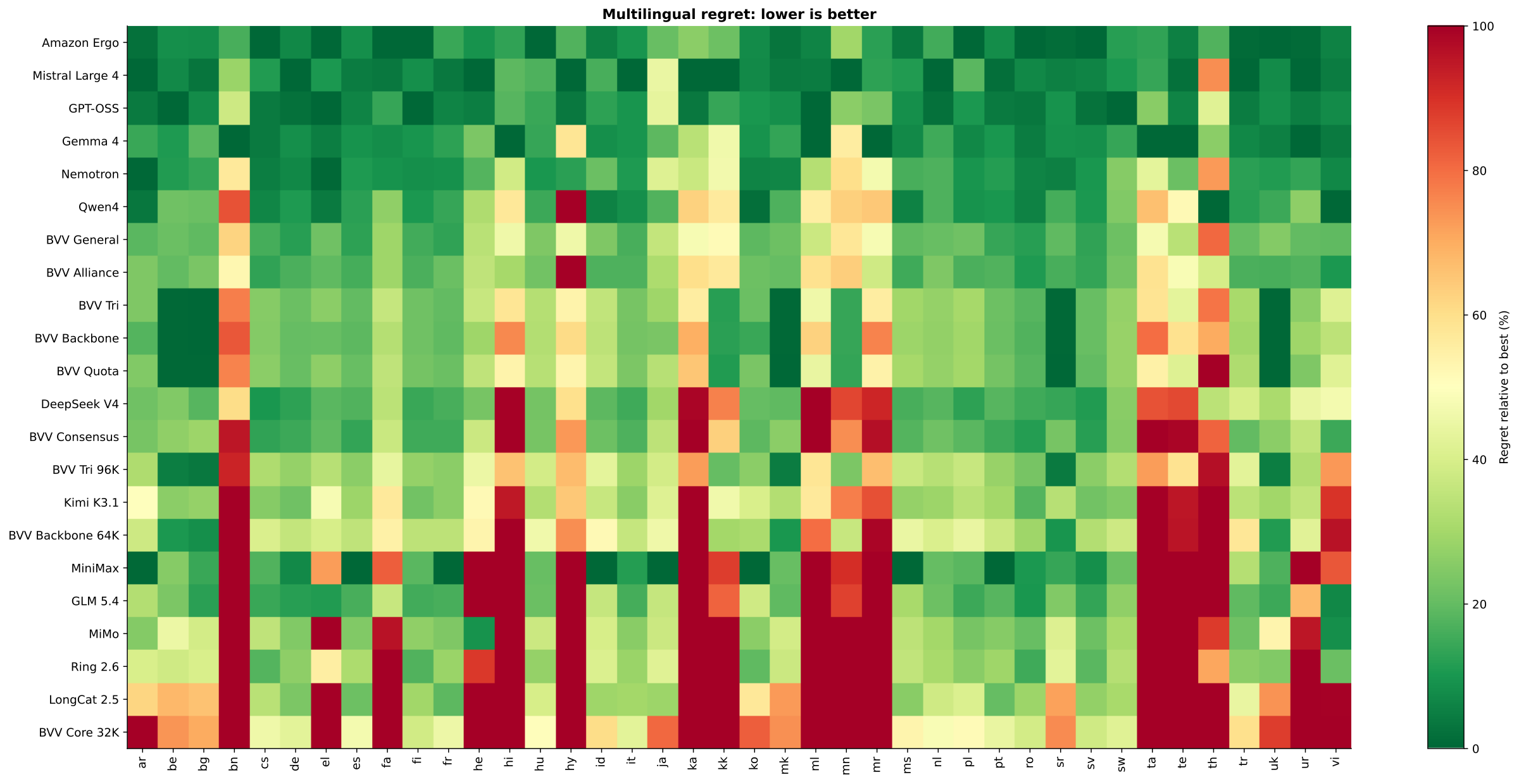}
{Relative token-count regret across the original
XL40 comparison panel. Language-specific
measurements reveal effects hidden by aggregate
multilingual scores.}
{xl40-heatmap}

\subsection{Cost of specialization}

For Backbone relative to Dynamic, the normalized
target-language token saving is

\begin{equation}
100\left(1-\frac{4.305740}{4.677575}\right)
\approx7.95\%.
\end{equation}

On XL40 the corresponding value is

\begin{equation}
100\left(1-\frac{3.805615}{3.728028}\right)
\approx-2.08\%.
\end{equation}

The paired XL40 bootstrap interval was
$-2.150\%$ to $-2.009\%$.

\begin{BVVTable}
{Observed specialization trade-off at equal
ordinary vocabulary capacity.}
{specialization}

\begin{tabular}{@{}lrr@{}}
\toprule
Relative to Dynamic & TRI saving & XL40 saving \\
\midrule
Quota & $+7.31\%$ & $-2.15\%$ \\
Balanced & $+7.90\%$ & $-1.65\%$ \\
Backbone & $+7.95\%$ & $-2.08\%$ \\
\bottomrule
\end{tabular}

\end{BVVTable}

Balanced provides a competitive aggregate
compromise.
Its primary efficiency is numerically close to
Backbone while its normalized XL40 cost is lower.

Further group-level results and illustrative
deployment-mixture calculations are provided
in Appendix~\ref{app:crosslingual}.

These measurements concern intrinsic tokenization
efficiency.

No neural training or neural evaluation on the
forty XL40 languages is reported.

% ============================================================
% 10. Giant vocabulary
% ============================================================

\section{Large-Vocabulary Materialization}
\label{sec:giant}

\subsection{Materialized dictionary reference}

The preceding experiments constrain the
ordinary vocabulary to approximately 130,000
entries.

We subsequently remove this constraint to
investigate how much of the recovered union
can be realized by a single conventional BPE
tokenizer.

A second objective is to compare segmentation
algorithms while keeping vocabulary entries
and identifiers fixed.

The recovered union contains 585,741 ordinary
byte sequences.

We serialize this inventory into an independent
binary dictionary tokenizer with deterministic
identifiers.

Identifiers zero through 255 correspond directly
to individual byte values.
The remaining identifiers are assigned by
increasing byte length and lexicographic
byte order.

The resulting inventory contains:

\begin{itemize}

\item 581,112 independently valid UTF-8 entries;

\item 4,629 independently invalid UTF-8 entries;

\item 142 infrastructure helpers;

\item a maximum token length of 1,024 bytes.

\end{itemize}

The runtime supports exact minimum-token
segmentation, forward longest-match segmentation,
and backward longest-match segmentation.

No BPE merge table is used in these three modes.

The structural exclusions inherited from the
BPE candidate pool are not mathematically required
for arbitrary dictionary segmentation.

They are retained to preserve correspondence
with the original analytical reference.

We refer to this materialized dictionary segmenter
as the \emph{Oracle}.
The term denotes optimal segmentation over the
specified dictionary, not a globally optimal
vocabulary.

\subsection{Unrestricted-budget BPE construction}

We apply Dynamic synthesis to the complete
585,741-entry candidate pool, using the pool
cardinality as the requested ordinary vocabulary
budget.

The final executable BPE contains 581,816 entries
and 581,560 ordered merge rules.

Construction terminates with no remaining active
queues or waiting subscriptions.

\begin{BVVTable}
{Large-vocabulary event-scheduler accounting.}
{giant-scheduler}

\begin{tabular}{@{}lr@{}}
\toprule
Scheduler statistic & Count \\
\midrule
Candidate considerations & 599,052 \\
Accepted merges & 581,560 \\
Deferred events & 13,567 \\
Reactivations & 13,567 \\
Blocked candidates & 3,925 \\
Waiting at termination & 0 \\
Queued at termination & 0 \\
\bottomrule
\end{tabular}

\end{BVVTable}

We define the executable vocabulary ratio as

\begin{equation}
\operatorname{EVR}=
\frac{|V_{\mathrm{executable}}|}
{|V_{\mathrm{structural}}|}.
\end{equation}

For the observed construction,

\begin{equation}
\operatorname{EVR}=
\frac{581816}{585741}
\approx99.33\%.
\end{equation}

The remaining 3,925 candidates were blocked
under the selected merge order and construction
policy.

This does not establish that no alternative
merge ordering could realize additional candidates.

The constructed tokenizer retained all 142 helpers.

Among 577,196 individually valid UTF-8 entries,
no isolated atomicity failures were observed.

Construction and verification required
approximately 44.3 seconds on the reference CPU.

\subsection{Matched-vocabulary segmentation}

We evaluate five segmentation policies on the
identical 581,816-entry vocabulary and ID mapping:

\begin{enumerate}

\item individual bytes only;

\item forward longest match;

\item backward longest match;

\item exact minimum-token dynamic programming;

\item conventional ordered BPE.

\end{enumerate}

The byte-only policy is a no-merge control using
the first 256 identifiers.

\begin{BVVTable}
{Matched-vocabulary segmentation efficiency.
Regret uses aggregate token counts relative to
the optimal segmentation of the same vocabulary.}
{giant-segmentation}

\begin{tabular}{@{}lrrrr@{}}
\toprule
Algorithm & TRI BPT & XL40 BPT & TRI regret & XL40 regret \\
\midrule
Optimal DP & 5.3202 & 5.2696 & 0.000\% & 0.000\% \\
Forward greedy & 5.3043 & 5.2220 & 0.301\% & 0.914\% \\
Reverse greedy & 5.2973 & 5.2184 & 0.432\% & 0.985\% \\
BPE & 5.2569 & 5.1191 & 1.203\% & 2.958\% \\
Byte-only & 1.0000 & 1.0000 & 431.948\% & 430.943\% \\
\bottomrule
\end{tabular}

\end{BVVTable}

Both greedy policies produce shorter sequences
than the synthesized BPE on the evaluated
aggregates.

Forward longest match remains within approximately
0.30\% of the exact minimum on TRI and 0.91\%
on XL40.

The conventional BPE tokenizer remains within
approximately 1.20\% and 2.96\%, respectively.

\BVVFigure[0.94]
{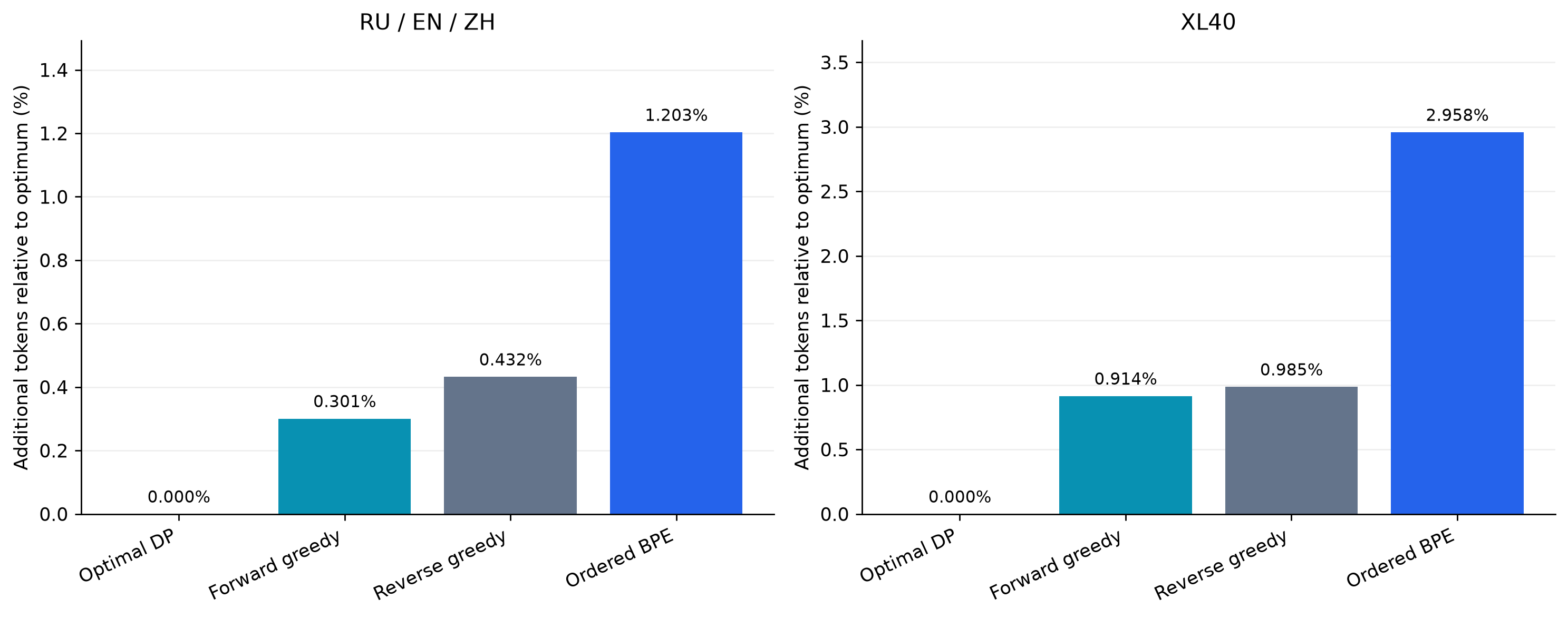}
{Matched-vocabulary segmentation efficiency on
the primary and additional-language test sets.}
{giant-same-vocabulary}

\subsection{Measured implementation throughput}

The native Hugging Face BPE implementation
processed the primary evaluation approximately
7.39 times faster than the reference
Python-assisted optimal segmentation implementation.

The corresponding XL40 ratio was approximately
6.36.

\BVVFigure[0.94]
{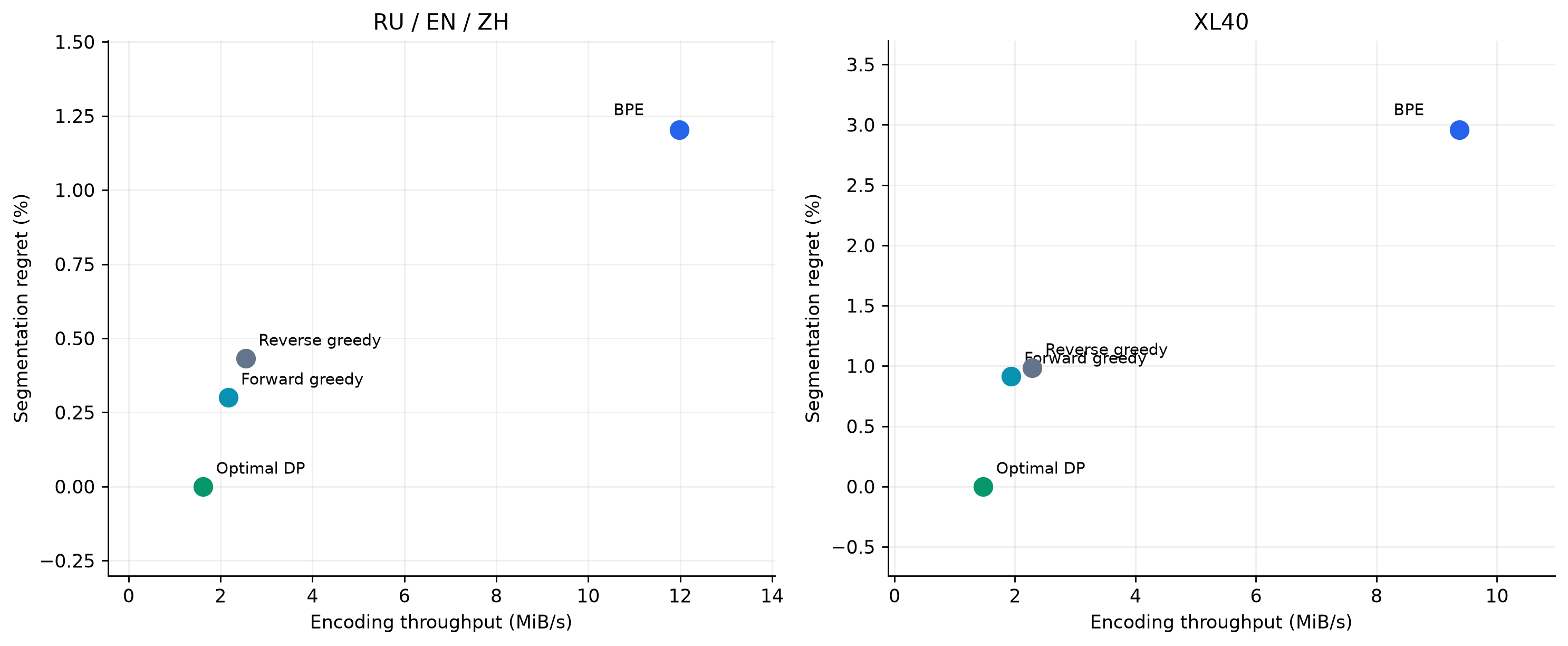}
{Measured implementation throughput and
segmentation regret. Timings compare the specific
implementations rather than inherent algorithmic
throughput limits.}
{speed-regret}

These timings compare particular implementations
and language bindings.

They do not establish an inherent asymptotic
throughput advantage of BPE over optimized
dynamic-programming implementations.

Detailed token counts and timings are reported
in Appendix~\ref{app:oracle}.

\subsection{Large-vocabulary loss decomposition}

\begin{BVVTable}
{Complete and executable vocabulary comparison.
The selected dictionary and executable BPE
share the same 581,816 entries and identifiers.}
{giant-loss}

\begin{tabular}{@{}lrr@{}}
\toprule
Representation & TRI tokens & XL40 tokens \\
\midrule
Full Oracle, 585,741 & 1,183,649 & 8,118,770 \\
Selected Oracle, 581,816 & 1,184,152 & 8,136,771 \\
Executable BPE, 581,816 & 1,198,401 & 8,377,460 \\
\bottomrule
\end{tabular}

\end{BVVTable}

On the primary test, excluding 3,925 candidates
increases the minimum token count by 503.

The difference between exact selected-vocabulary
segmentation and executable BPE is 14,249 tokens.

Consequently, 96.59\% of the remaining gap
is associated with segmentation rather than
vocabulary selection.

On XL40, the corresponding selection and ordering
differences are 18,001 and 240,689 tokens.

The ordering component represents approximately
93.04\% of the total difference.

This contrasts with budget-constrained construction
in Table~\ref{tab:bounded-decomposition}, where
vocabulary selection accounts for most of the
measured difference.

The dominant source of representation inefficiency
can therefore change as the vocabulary constraint
is relaxed.

% ============================================================
% 11. Representation costs
% ============================================================

\section{Representation Cost Beyond Token Count}
\label{sec:representation-cost}

\subsection{Vocabulary utilization}

The primary test contains approximately six MiB
of UTF-8 text.

The Giant BPE tokenizer uses 99,806 distinct
identifiers, corresponding to 17.15\% of its
vocabulary.

The remaining 482,010 entries do not occur
in this sample.

A further 35,699 entries occur exactly once.

Approximately 88.98\% of the vocabulary therefore
occurs at most once on the evaluated primary
sample.

The corresponding XL40 utilization is 42.45\%.

These observations do not establish that the
remaining entries are globally uninformative.

They illustrate the difference between a token's
availability and its observed frequency in a
finite corpus.

Section~\ref{sec:target-utilization} extends this
analysis to positive neural training targets.

\subsection{Fixed-width identifier storage}

For an inventory of size $V$, the minimum
fixed-width binary identifier representation
requires

\begin{equation}
b(V)=\lceil\log_2 V\rceil
\end{equation}

bits per token.

The original Backbone vocabulary requires 17 bits
per ordinary identifier, whereas the Giant BPE
vocabulary requires 20.

For observed token counts $f(t)$, define

\begin{equation}
\widehat p(t)=
\frac{f(t)}{\sum_u f(u)}.
\end{equation}

The empirical zero-order entropy is

\begin{equation}
\widehat H_0=
-\sum_{t:f(t)>0}
\widehat p(t)\log_2\widehat p(t).
\end{equation}

The associated representation estimate is

\begin{equation}
\widehat L_0=N\widehat H_0.
\end{equation}

\begin{BVVTable}
{Alternative representation-cost measures on
the primary test. The zero-order estimate is
fitted on the evaluated sample itself.}
{representation-cost}

\begin{tabular}{@{}lrr@{}}
\toprule
Metric & Backbone & Giant BPE \\
\midrule
Ordinary vocabulary & 130,816 & 581,816 \\
Primary test tokens & 1,346,850 & 1,198,401 \\
Fixed bits per ID & 17 & 20 \\
Fixed-width bits & 22,896,450 & 23,968,020 \\
Empirical entropy, bits/ID & 12.8295 & 13.3480 \\
Empirical zero-order bits & 17,279,352 & 15,996,252 \\
\bottomrule
\end{tabular}

\end{BVVTable}

Although Giant BPE reduces the number of tokens
by approximately 11.02\%, its densely packed
fixed-width representation requires approximately
4.68\% more bits.

Conversely, its empirical zero-order representation
estimate is approximately 7.43\% lower.

The latter estimate does not include transmission
of a probability model, dictionary metadata,
coding overhead, or contextual dependence.

The finite-sample plug-in entropy estimate can
also be biased, particularly for large vocabularies
containing many rare entries.

It is distinct from the held-out unigram and
neural predictive BPB measurements introduced
in Section~\ref{sec:neural}.

\subsection{Embedding and output costs}

For hidden dimension $d$ and vocabulary size $V$,
one embedding matrix contains

\begin{equation}
P_{\mathrm{embedding}}=Vd
\end{equation}

parameters.

At $d=768$, the full Oracle vocabulary requires
approximately 449.85 million embedding parameters.

At $d=8192$, it requires approximately
4.798 billion parameters, or 8.94 GiB in BF16.

Separate input and output embedding matrices
would require approximately 17.88 GiB.

The approximate dense output projection cost
per predicted token is

\begin{equation}
F_{\mathrm{projection}}\approx2dV.
\end{equation}

Weight tying reduces parameter storage but
does not remove the dense vocabulary projection.

\BVVFigure[0.90]
{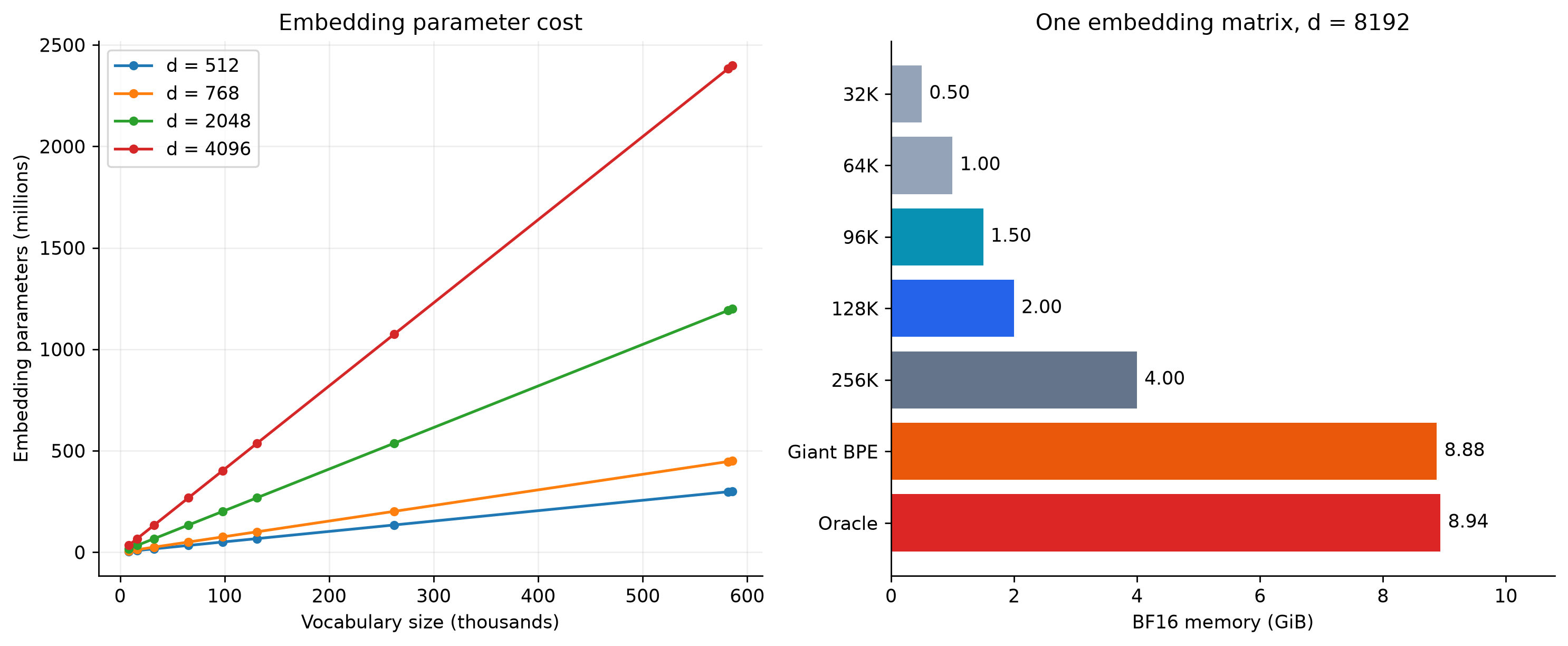}
{Embedding parameter cost as a function of
vocabulary size and hidden dimension.}
{vocabulary-cost}

At the same hidden dimension, Giant BPE requires
approximately 4.45 times as many ordinary embedding
rows as Backbone.

Its primary token-count reduction is only
approximately 11.02\%.

Consequently, fewer sequence positions do not
necessarily compensate for a substantially
larger vocabulary projection.

The neural experiments investigate this trade-off
at smaller, directly trainable vocabulary
capacities.

% ============================================================
% 12. Protocol
% ============================================================

\section{Control Protocol and Engineering Validation}
\label{sec:protocol}

\subsection{Fixed-offset protocol design}

Practical language-model training frequently
requires identifiers representing sequence
boundaries, padding, conversation roles,
document structure, and other application-specific
control information.

We developed BVV Protocol v1, a fixed-offset
extension containing 256 additional identifier
positions.

Let $V$ denote the number of ordinary vocabulary
entries.

The ordinary and protocol identifier spaces are

\begin{align}
\mathcal I_{\mathrm{ordinary}}
&=\{0,\ldots,V-1\},\\
\mathcal I_{\mathrm{protocol}}
&=\{V,\ldots,V+255\}.
\end{align}

Each control symbol $s$ is assigned a fixed
offset

\begin{equation}
o(s)\in\{0,\ldots,255\}.
\end{equation}

Its absolute identifier is

\begin{equation}
\operatorname{ID}_V(s)=V+o(s).
\label{eq:protocol-offset}
\end{equation}

The complete identifier capacity is

\begin{equation}
K=V+256.
\label{eq:protocol-total}
\end{equation}

The first three offsets correspond to beginning
of sequence (BOS), end of sequence (EOS), and
padding (PAD):

\begin{align}
\operatorname{ID}_{\mathrm{BOS}}&=V,\\
\operatorname{ID}_{\mathrm{EOS}}&=V+1,\\
\operatorname{ID}_{\mathrm{PAD}}&=V+2.
\end{align}

For the principal 130,816-entry BPE configurations,
registration produces exactly 131,072 identifiers.

The offset assignments remain constant across
the protocol family, although absolute identifiers
vary with vocabulary capacity.

\subsection{Ordinary-text preservation}

We distinguish three encoding interfaces.

\begin{enumerate}

\item Ordinary-text encoding, which interprets
the complete input as ordinary content.

\item Protocol-aware encoding, which may recognize
registered control literals.

\item Structured encoding, which encodes ordinary
content separately and inserts control identifiers
explicitly.

\end{enumerate}

Let $E_T$ denote the original ordinary encoder
and $E_{T^+}^{\mathrm{plain}}$ the ordinary-text
interface of its protocol-extended counterpart.

The desired preservation condition is

\begin{equation}
E_T(x)=E_{T^+}^{\mathrm{plain}}(x).
\label{eq:protocol-preservation}
\end{equation}

Equality refers to the complete ordered sequence
of integer identifiers, not merely to token counts
or decoded text.

For structured content, an input containing
ordinary text $x$, an explicitly inserted control
symbol $s$, and ordinary text $y$ can be represented
as

\begin{equation}
E_T(x)\mathbin{\Vert}
[\operatorname{ID}_V(s)]
\mathbin{\Vert}E_T(y).
\end{equation}

This separates ordinary content from
application-defined control information.

Disabling automatic insertion of special tokens
should not be confused with disabling recognition
of registered control literals in tokenizer
runtimes.

\subsection{Protocol-aware vocabulary scaling}

We construct a seven-member vocabulary-scaling
series from the Balanced merge sequence,
publicly named BVV-TKN Tri.

For each total capacity $K$, the ordinary
inventory contains

\begin{equation}
V(K)=K-256
\end{equation}

entries, including the initial 256 bytes.

The corresponding number of ordered binary
merge rules is

\begin{equation}
|M(K)|=K-512.
\end{equation}

\begin{BVVTable}
{Protocol-aware scaling of the Tri family.
Each configuration contains 256 protocol
identifiers. Evaluation uses ordinary-text mode.}
{protocol-scaling}

\begin{tabular}{@{}rrrrr@{}}
\toprule
Total & Ordinary & Special & TRI BPT & XL40 BPT \\
\midrule
8,192 & 7,936 & 256 & 2.403649 & 1.791546 \\
16,384 & 16,128 & 256 & 3.150730 & 2.173200 \\
32,768 & 32,512 & 256 & 3.812118 & 2.712603 \\
49,152 & 48,896 & 256 & 4.107650 & 3.045932 \\
65,536 & 65,280 & 256 & 4.283188 & 3.239493 \\
98,304 & 98,048 & 256 & 4.508769 & 3.515870 \\
131,072 & 130,816 & 256 & 4.675044 & 3.743704 \\
\bottomrule
\end{tabular}

\end{BVVTable}

\BVVFigure[0.94]
{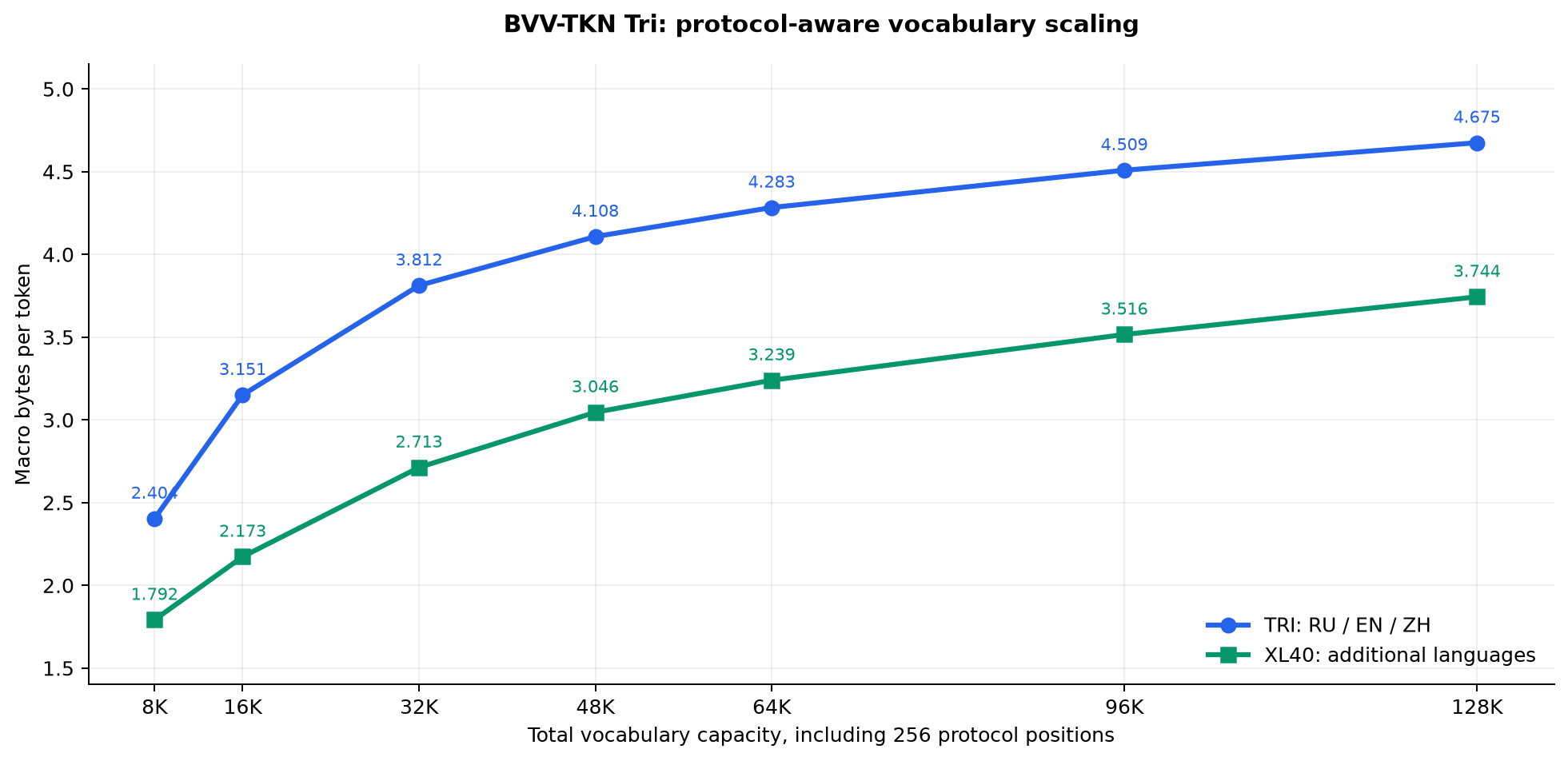}
{Protocol-aware vocabulary scaling of the
BVV-TKN Tri family. Smaller ordinary inventories
are nested prefixes of the same Balanced
merge sequence.}
{protocol-scaling}

Macro BPT increases monotonically across the
evaluated prefixes on both language groups,
consistent with Proposition~\ref{prop:prefix}.

Increasing total capacity from 8,192 to 131,072
reduces normalized token cost by approximately
48.59\% on TRI and 52.14\% on XL40.

Increasing capacity from 98,304 to 131,072
increases the number of embedding rows by 33.33\%.

The corresponding normalized token-cost reductions
are approximately 3.56\% on TRI and 6.09\%
on XL40.

\BVVFigure[0.98]
{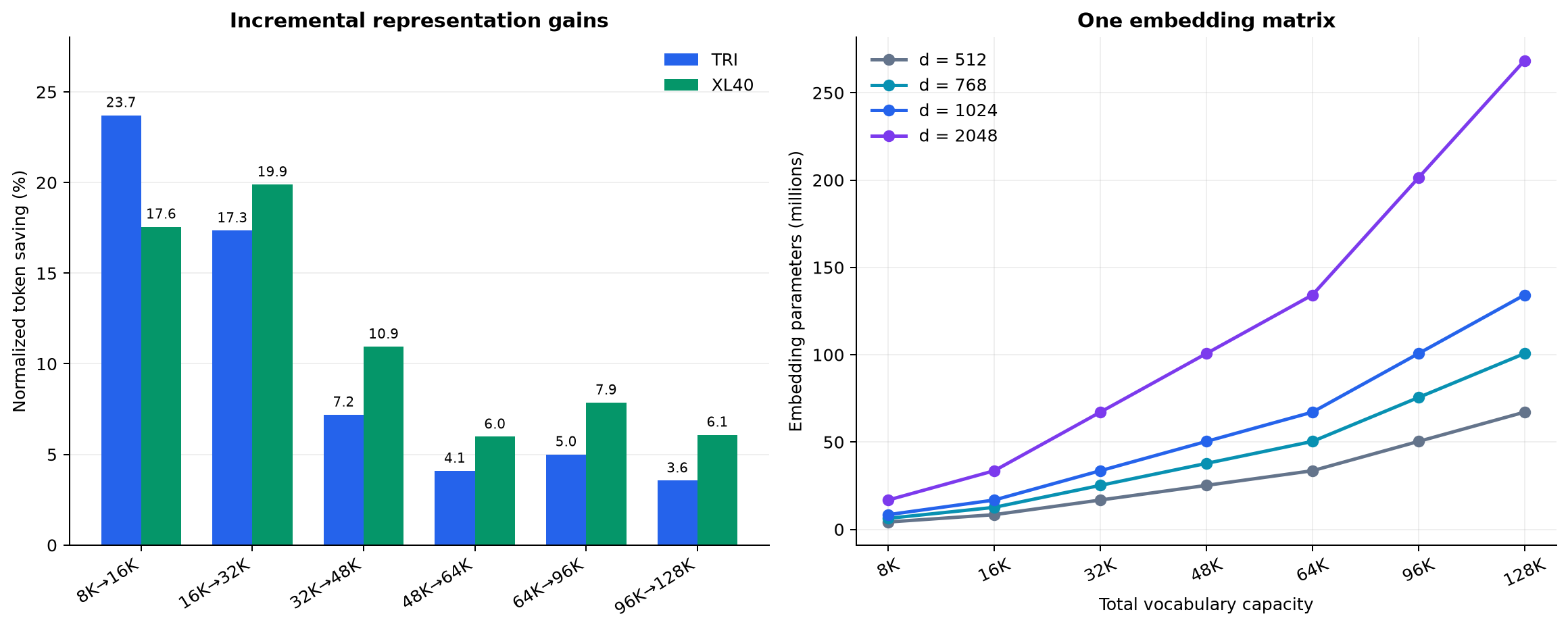}
{Incremental normalized token-cost reductions
between successive vocabulary capacities and
the corresponding parameter counts of one
embedding matrix at selected hidden dimensions.
Vocabulary increments are not uniformly spaced.}
{protocol-efficiency}

The distinction between ordinary vocabulary
size and complete identifier capacity is important
when comparing tokenizers intended for neural
model initialization.

For example, Tri 96K contains 98,048 ordinary
entries and 256 protocol entries, whereas an
additional experimental variant retains exactly
98,304 ordinary entries and appends the protocol,
producing 98,560 total identifiers.

Unless stated otherwise, subsequent neural
experiment names such as 16K, 32K, and 128K
refer to complete identifier capacity.

\subsection{Matched-budget construction}

The protocol extension permits a matched-capacity
comparison between Core and Tri.

Both tokenizers contain 32,512 ordinary entries
and 256 control identifiers.

\begin{BVVTable}
{Matched-capacity comparison of Core and Tri
at 32,768 total identifiers.}
{protocol-core-tri}

\begin{tabular}{@{}lrr@{}}
\toprule
Property & Core 32K & Tri 32K \\
\midrule
Ordinary entries & 32,512 & 32,512 \\
Protocol entries & 256 & 256 \\
Total capacity & 32,768 & 32,768 \\
Ordered merges & 32,256 & 32,256 \\
\midrule
TRI Macro BPT & 3.030557 & 3.812118 \\
XL40 Macro BPT & 2.157875 & 2.712603 \\
\midrule
TRI saving & Reference & 20.50\% \\
XL40 saving & Reference & 20.45\% \\
\bottomrule
\end{tabular}

\end{BVVTable}

At identical total capacity, Tri reduces normalized
token cost by approximately 20.50\% on the
primary languages and 20.45\% on XL40.

Restricting candidates to unanimously supported
vocabulary entries can discard surfaces that
are valuable for multilingual representation.

The two configurations differ in both inventory
and construction policy.
The comparison does not isolate the contribution
of any single algorithmic component.

\BVVFigure[0.98]
{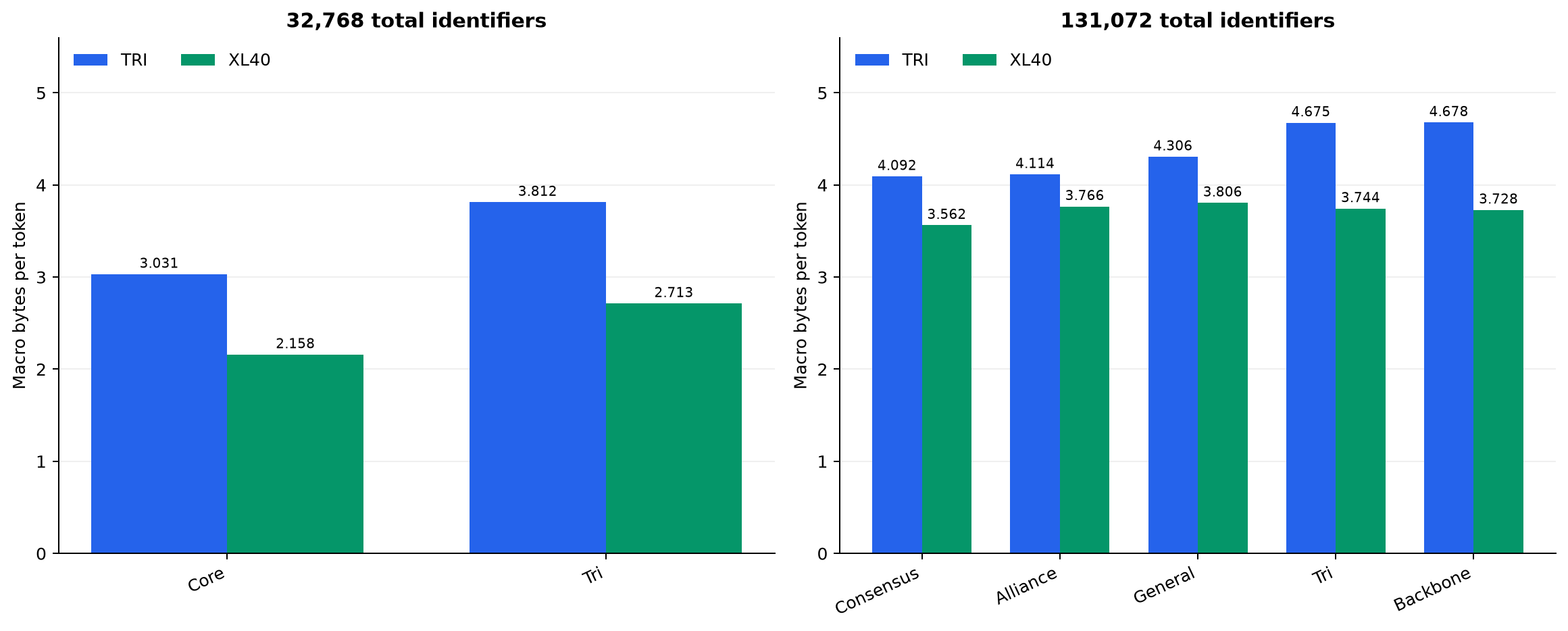}
{Representation efficiency at matched total
vocabulary capacities with the same 256-position
control protocol.}
{protocol-matched-budget}

\subsection{Independent engineering validation}

We developed an offline validation suite,
\texttt{tok\_test.py}, which operates independently
of the synthesis entry point and does not modify
the evaluated tokenizer artifacts.

For ByteLevel BPE configurations, validation
includes:

\begin{itemize}

\item artifact integrity and serialized
configuration consistency;

\item contiguous vocabulary identifiers and
complete individual-byte coverage;

\item binary merge topology, parent availability,
and output identifiers;

\item consistency of vocabulary and merge exports;

\item exact Unicode and UTF-8 reconstruction;

\item deterministic repeated encoding;

\item comparison against a separate Python
implementation of ordered BPE replay;

\item isolated vocabulary-entry atomicity;

\item batch and reloading consistency;

\item protocol registration, boundaries,
decoding, and ordinary-parent equivalence.

\end{itemize}

For independently valid UTF-8 surfaces,
isolated atomicity is evaluated through the native
ordinary-text interface.

For standalone-invalid UTF-8 entries, byte-level
construction is examined through reference replay
rather than passing invalid Unicode strings to a
text-only interface.

The dictionary Oracle is additionally evaluated
using arbitrary binary inputs, independent
dynamic-programming and longest-match references,
byte-offset reconstruction, and structured
message encoding.

A standalone-invalid UTF-8 token is not considered
a reconstruction failure when the complete token
sequence restores the original input bytes.

\subsection{Qualification and corpus regression}

The initial qualification run covered eight
ordinary BPE artifacts, sixteen protocol-enabled
BPE artifacts, and one materialized dictionary
Oracle.

All twenty-five evaluated artifacts passed their
requested checks without reported errors or
warnings.

The qualification run completed in approximately
114.9 seconds on the reference system.

Seventeen protocol-enabled release artifacts
were subsequently prepared and locally verified:
sixteen BPE configurations and one dictionary
Oracle.

The release-time evaluation reused the frozen
TRI and XL40 test collections.

Together, these collections contain 9,919
documents and 49,500,676 UTF-8 bytes across
43 Wikipedia language editions.

No ordinary-parent identifier-sequence mismatches
were observed across

\begin{equation}
16\times9919=158704
\end{equation}

paired document-level comparisons.

The Oracle was evaluated in optimal, forward
greedy, and reverse greedy modes.

Counting the sixteen BPE configurations and
three Oracle segmentation policies, the principal
release-time measurements comprise

\begin{equation}
(16+3)\times9919=188461
\end{equation}

document-policy evaluations.

These counts represent repeated evaluations
of the same 9,919 unique documents rather than
additional independent corpus samples.

The complete local preparation and evaluation
procedure required approximately 729.45 seconds.

The protocol-enabled artifact catalog and
additional qualification details are reported
in Appendix~\ref{app:protocol}.

The neural experiments use the same identifier
capacity convention but do not train the full
conversational protocol.

BOS is explicitly inserted as initial context,
and padding targets are excluded from the loss.

Registration of control identifiers does not
establish learned conversational behavior,
tool use, reasoning, or multimodal capabilities.

% ============================================================
% 13. Boundary experiments
% ============================================================

\section{Controlled Pre-tokenization Ablations}
\label{sec:boundaries}

\subsection{Motivation}

The preceding experiments principally use
unrestricted ByteLevel segmentation.

This permits merges across boundaries that
conventional pre-tokenizers may prohibit,
including punctuation, numeric sequences,
whitespace, and multiword expressions.

However, disabling a runtime regular expression
does not create arbitrary vocabulary entries.

The synthesized inventory remains constrained
by candidate membership and executable
dependencies.

We distinguish three interventions:

\begin{enumerate}

\item changing the runtime boundary policy while
retaining an existing vocabulary and merge list;

\item reconstructing a vocabulary after filtering
candidates according to a boundary policy;

\item training a conventional frequency BPE under
the corresponding boundary policy.

\end{enumerate}

These interventions answer different questions.

Post-hoc restriction measures sensitivity of an
existing tokenizer to runtime boundaries.

Boundary-aware reconstruction additionally
allows vocabulary capacity to be reallocated.

Frequency training introduces a different source
of vocabulary-selection evidence.

\subsection{Post-hoc restrictions}

For an existing tokenizer, normalized restriction
cost is

\begin{equation}
\Delta_P=
100\left(
\frac{\TPB_P}{\TPB_{\mathrm{free}}}-1
\right).
\end{equation}

\begin{BVVTable}
{Change in normalized TRI token cost after applying
a boundary policy to frozen 130,816-entry BPE
vocabularies. Values are percentages relative to
unrestricted execution.}
{boundaries}

\begin{tabular}{@{}lrrr@{}}
\toprule
Policy & Tri & Backbone & General \\
\midrule
ASCII comma & 0.218 & 0.215 & 0.198 \\
Three comma forms & 1.411 & 1.391 & 1.171 \\
Punctuation runs & 4.323 & 4.261 & 3.775 \\
Punctuation and symbols & 4.395 & 4.332 & 3.837 \\
Single digits & 5.068 & 5.070 & 4.089 \\
Up to three digits & 0.625 & 0.625 & $-0.003$ \\
GPT2 & 4.387 & 4.324 & 3.813 \\
Hybrid & 0.631 & 0.636 & 0.021 \\
\bottomrule
\end{tabular}

\end{BVVTable}

\ResearchFigure{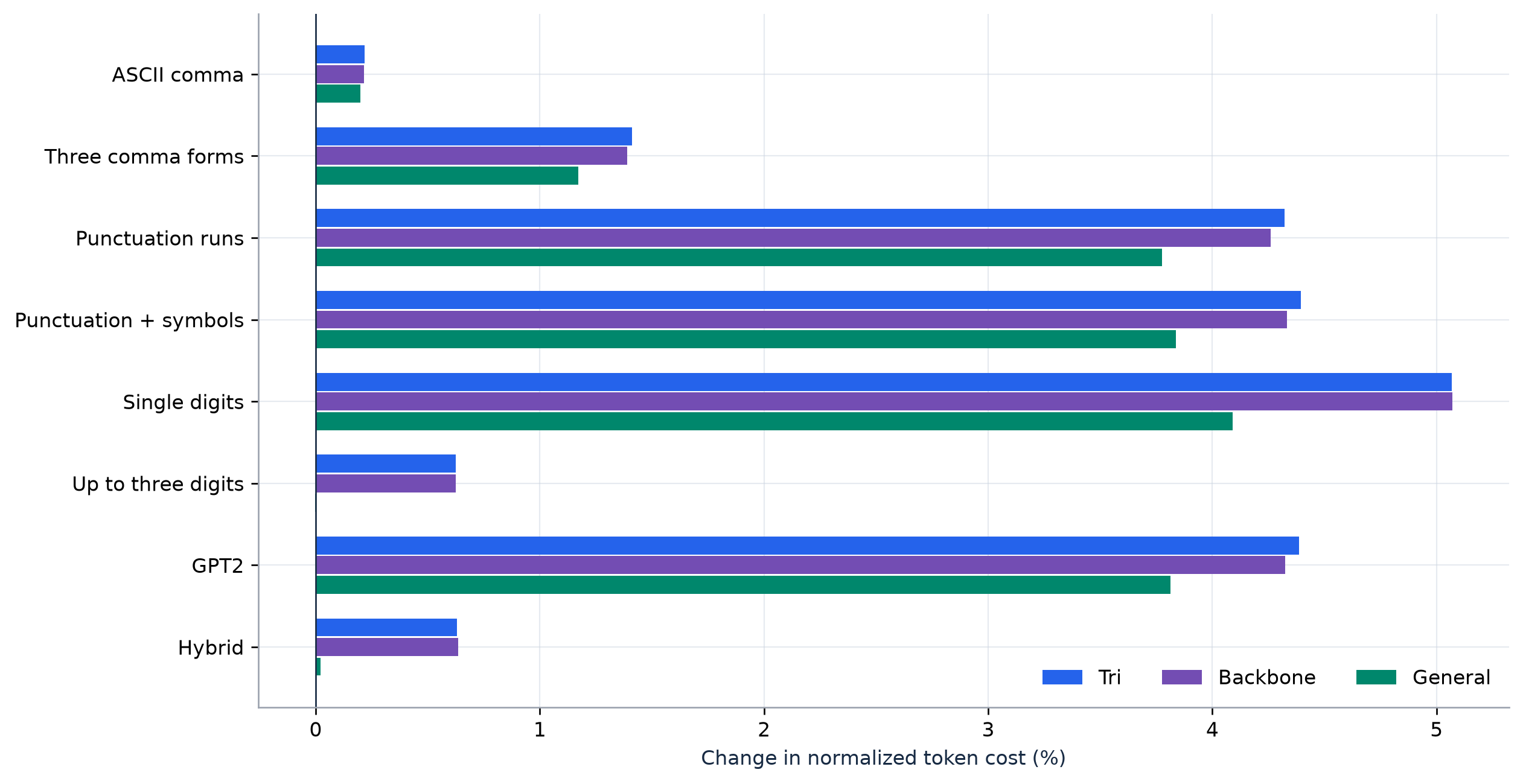}
{Sensitivity of frozen BPE configurations to
post-hoc pre-tokenization restrictions.
Individual interventions interact and their
effects should not be added.}
{boundary-ablation}

ASCII comma isolation increases Backbone token
cost by only approximately 0.215\%.

The broader GPT2-style policy increases cost
by 4.324\%, reducing Macro BPT from 4.677575
to 4.483687.

The latter value is slightly below the original
MiniMax reference of 4.505424.

The Hybrid policy retains a Macro BPT of 4.648017.

The original source-panel advantage is therefore
sensitive to the segmentation policy.

The ASCII-comma intervention alone is insufficient
to explain its magnitude.

Small negative changes are possible because
restricting an early greedy merge can permit a
different sequence of later merges.

Unlike exact minimum-token dictionary segmentation,
greedy BPE need not improve monotonically when
segmentation boundaries are removed.

\subsection{Boundary-aware reconstruction}

For independently decodable Unicode candidates,
we examine whether the specified pre-tokenizer
produces a single fragment in isolation.

Candidates failing this criterion are excluded
before reconstruction.

Individual bytes and partial UTF-8 infrastructure
remain available.

Structural reachability is recomputed before
rank aggregation and dependency scheduling.

The isolation criterion is a construction policy,
not a proof that an excluded candidate is
impossible in every surrounding context.

\begin{BVVTable}
{Boundary-aware reconstruction of the
585,741-entry recovered inventory.}
{boundary-pool}

\begin{tabular}{@{}lrrr@{}}
\toprule
Policy & Boundary exclusions & Additional structural & Remaining \\
\midrule
Free & 0 & 0 & 585,741 \\
GPT2 & 93,417 & 139 & 492,185 \\
Hybrid & 1,685 & 0 & 584,056 \\
\bottomrule
\end{tabular}

\end{BVVTable}

At 32,512 ordinary entries, post-hoc GPT2
pre-tokenization produces 1,834 independently
valid UTF-8 vocabulary surfaces that no longer
encode to their own identifier in isolation.

Boundary-aware GPT2 reconstruction reduces
this observed count to zero.

Macro BPT increases from 3.700408 for post-hoc
restriction to 3.718282 following reconstruction.

The corresponding unrestricted Tri configuration
achieves 3.812118.

Hybrid reconstruction retains 3.811042 Macro BPT,
close to unrestricted execution.

The Hybrid policy allows an optional leading
non-alphanumeric character before a letter
sequence and limits decimal runs to three digits.

It is not equivalent to complete punctuation
isolation.

The exact implementation of a boundary policy,
including its regular expression and execution
runtime, is part of the tokenizer specification.

A descriptive policy name alone is insufficient
for byte-identical reproduction.

\subsection{Atomicity and predictability}

An isolated non-atomic vocabulary entry is not
necessarily absent from every possible contextual
encoding.

Conversely, isolated atomicity does not imply
high empirical utilization or favorable neural
prediction.

The post-hoc and reconstructed policies are
therefore retained as distinct experimental
conditions in the neural comparison.

This permits the structural consequences of a
boundary intervention to be distinguished from
its measured predictive consequences.

% ============================================================
% 14. Frequency baselines
% ============================================================

\section{Corpus-Trained Baselines and Rank Controls}
\label{sec:baselines}

\subsection{Frequency-trained BPE}

We train conventional ByteLevel BPE tokenizers
using the same initial byte coverage, identity
normalization, and ordinary vocabulary capacity
as the corresponding synthesized configurations.

The tokenizer-training collection contains
approximately 32 MiB from each of the Russian,
English, and Chinese Wikipedia training subsets.

Frequency training therefore uses approximately
96 MiB in total.

These tokenizer artifacts are frozen before
the subsequent neural experiments.

Increasing the language-model training corpus
does not retrain or modify the frequency
tokenizers.

We evaluate unrestricted, GPT2-style, and
Hybrid pre-tokenization.

The frequency trainer operates on UTF-8-safe
fragments of at most 1,024 bytes, with minimum
frequency two and a maximum configured token
length of 128 serialized symbols.

These fragment boundaries are shared by all
frequency-training policies.

They are not imposed on the full-document
intrinsic evaluation.

The term \emph{Frequency Free} denotes
frequency-trained BPE without the additional
runtime regex boundary policy.
It does not denote corpus-free construction.

\subsection{Matched 32K representation}

\begin{BVVTable}
{Selected matched-capacity configurations.
Each contains 32,512 ordinary entries and
256 protocol positions. Higher BPT is better.}
{matched32}

\begin{tabular}{@{}lrr@{}}
\toprule
Configuration & TRI Macro BPT & XL40 Macro BPT \\
\midrule
Frequency Free & \textbf{4.797970} & 1.769476 \\
Frequency Hybrid & 4.397023 & 1.766974 \\
Frequency GPT2 & 4.333190 & 1.770264 \\
BVV Backbone & 3.874000 & \textbf{2.799572} \\
BVV Tri & 3.812118 & 2.712603 \\
BVV Hybrid rebuilt & 3.811042 & 2.713678 \\
BVV GPT2 rebuilt & 3.718282 & 2.686343 \\
BVV General & 3.284736 & 2.719742 \\
\bottomrule
\end{tabular}

\end{BVVTable}

Unrestricted frequency-trained BPE achieves
the highest target-language compression among
these 32K configurations.

It reduces normalized TRI token cost by
approximately 20.55\% relative to BVV Tri.

Conversely, BVV Tri reduces normalized XL40
token cost by approximately 34.77\% relative
to Frequency Free.

The frequency baseline is directly specialized
to the target mixture, whereas the synthesized
inventory inherits structural information from
multilingual source tokenizers.

These observations characterize a measured
specialization--coverage trade-off.

They do not establish universal superiority
of either construction approach.

\subsection{Observed boundary-crossing tokens}

We measure emitted token surfaces containing
letter--punctuation, punctuation--letter,
letter--whitespace--letter, and other specified
Unicode patterns.

Only independently decodable UTF-8 surfaces
are examined for these textual patterns.

Their occurrence counts are divided by the
total number of emitted tokens, including partial
UTF-8 entries.

\begin{BVVTable}
{Observed boundary-related token occurrences
at 32K, as percentages of emitted tokens.
Zero denotes no observed matching occurrence.}
{crossings}

\begin{tabular}{@{}lrrr@{}}
\toprule
Category & BVV Tri & Frequency Free & Frequency GPT2 \\
\midrule
RU multiword pattern & 0 & 4.5373 & 0 \\
EN multiword pattern & 0 & 11.3368 & 0 \\
RU letter--punctuation & 0 & 1.2983 & 0 \\
EN letter--punctuation & 0.0009 & 4.2854 & 0 \\
RU comma-containing & 0.3123 & 3.3541 & 0.3775 \\
EN comma-containing & 0.2669 & 4.2698 & 0.2858 \\
ZH punctuation--letter & 2.0771 & 3.3257 & 0.0037 \\
ZH partial UTF-8 & 13.5589 & 4.3852 & 3.4558 \\
\bottomrule
\end{tabular}

\end{BVVTable}

Despite both using unrestricted runtime execution,
Frequency Free and BVV Tri exhibit substantially
different boundary-crossing behavior.

For example, the examined English multiword
pattern occurs in approximately 11.34\% of
Frequency Free token occurrences but is not
observed for Tri.

This is consistent with the hypothesis that
historical source-tokenizer construction policies
indirectly constrain the surfaces available to
BVV.

The experiment does not separately identify
historical pre-tokenization as the unique cause
of these differences.

\subsection{Rank evidence ablation}

We construct a support-only variant without
candidate rank observations and a shuffled-rank
control.

The shuffled control permutes observed rank
vectors among candidates with the same scheduling
category, source support count, and number of
rank observations.

The permutation uses one fixed construction seed.

\begin{BVVTable}
{Rank controls at 32K. Neural results use
Series A and three paired training seeds.}
{ranks}

\begin{tabular}{@{}lrrr@{}}
\toprule
Configuration & TRI BPT & XL40 BPT & Wiki BPB \\
\midrule
Real rank fusion & 3.812118 & 2.712603 & 1.725823 \\
Support only & 3.362130 & 2.458048 & 1.716655 \\
Shuffled ranks & 2.784768 & 2.000926 & 1.748352 \\
\bottomrule
\end{tabular}

\end{BVVTable}

\ResearchFigure{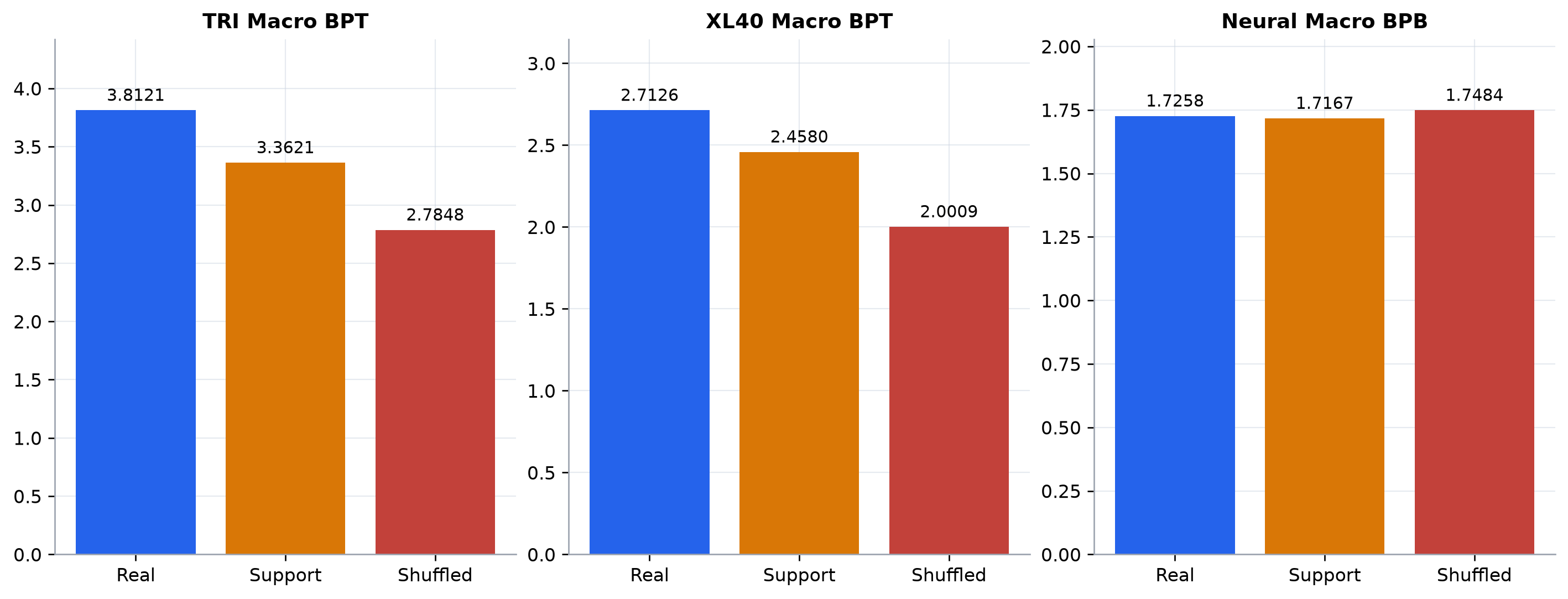}
{Rank-evidence interventions at equal vocabulary
capacity. Real rank assignments improve intrinsic
compression relative to both controls.
Neural prediction exhibits a different ordering.}
{rank-ablation}

Real rank assignments reduce normalized TRI
token cost by approximately 11.80\% relative
to support alone and 26.95\% relative to the
examined shuffled-rank control.

However, support-only construction achieves
a lower mean neural BPB than Tri in Series A.

Rank information is therefore useful for
vocabulary compression without necessarily
optimizing every neural modeling objective.

The three neural seeds do not constitute three
independent tokenizer-rank permutations.

The complete intrinsic inventory used in the
neural campaign is provided in
Appendix~\ref{app:intrinsic}.

% ============================================================
% 15. Neural methodology
% ============================================================

\section{Controlled Neural Language Modeling}
\label{sec:neural}

\subsection{Experimental design}

We conduct \TotalRuns{} decoder-only Transformer
training runs using three backbone architectures
and 26 tokenizer or segmentation configurations.

Twenty-three serialized BPE artifacts are used.

Three additional policies reuse the same Tri
vocabulary with alternative segmentation.

The principal comparison fixes total identifier
capacity at 32,768, comprising 32,512 ordinary
tokens and 256 control positions.

\begin{BVVTable}
{Neural experimental matrix. Data budgets are
approximate raw UTF-8 volumes.}
{neural-design}

\begin{tabular}{@{}llrrrr@{}}
\toprule
Series & Backbone & Train MiB & Configs & Seeds & Runs \\
\midrule
A & Mini & 96 & 14 & 3 & 42 \\
B & Small & 96 & 8 & 3 & 24 \\
C & Mini & 768 & 8 & 3 & 24 \\
D & Small & 768 & 8 & 3 & 24 \\
E & Medium & 1,536 & 4 & 3 & 12 \\
F & Small & 768 & 12 & 3 & 36 \\
\midrule
Total & & & 54 & & 162 \\
\bottomrule
\end{tabular}

\end{BVVTable}

The 54 configuration--series cells correspond
to 26 distinct tokenizer or segmentation
configurations, several of which are evaluated
under multiple training conditions.

Series A--D form a two-by-two backbone and
training-budget comparison for eight common
32K configurations.

Series A additionally contains six exploratory
conditions.

Series E examines four configurations at a
larger joint model and data budget.

Series F varies vocabulary capacity while
retaining the Small Transformer backbone.

The A--D comparison changes both the amount of
available data and the duration of the optimizer
schedule.

It is not a pure data-diversity intervention.

Series E additionally changes architecture,
and therefore cannot isolate the effect of
increasing training data alone.

\subsection{Model architecture}
\label{sec:architecture}

All models are decoder-only Transformers
\citep{vaswani2017}.

They use rotary positional representations
\citep{su2021roformer}, RMS normalization
\citep{zhang2019rmsnorm}, SwiGLU feed-forward
layers \citep{shazeer2020glu}, causal scaled
dot-product attention, and tied input and output
embeddings.

Linear projections omit bias terms.

Dropout is disabled.

\begin{BVVTable}
{Decoder-only Transformer architectures.
Parameter counts include tied embeddings at
32,768 total identifiers.}
{architectures}

\begin{tabular}{@{}lrrrrr@{}}
\toprule
Model & Layers & Hidden & Heads & FFN & Parameters \\
\midrule
Mini & 6 & 384 & 6 & 1,024 & 23,204,736 \\
Small & 8 & 512 & 8 & 1,408 & 42,476,032 \\
Medium & 12 & 768 & 12 & 2,048 & 110,119,680 \\
\bottomrule
\end{tabular}

\end{BVVTable}

The head dimension is 64 in all three
architectures.

For the reported bias-free architecture with
two RMS normalization vectors per block and
one final normalization vector, the parameter
count can be expressed as

\begin{equation}
P_{\mathrm{total}}
=
L(4d^2+3dh+2d)+d+Kd,
\label{eq:model-parameters}
\end{equation}

where $L$ is the number of layers,
$d$ the hidden dimension,
$h$ the feed-forward dimension, and
$K$ the complete identifier capacity.

The four attention projections contribute
$4d^2$ parameters per block.
The three SwiGLU projections contribute $3dh$.

The Transformer backbone is initialized before
the embedding matrix using a separate deterministic
randomization sequence.

This preserves backbone initialization across
vocabulary capacities under matching seeds.

For same-vocabulary segmentation comparisons,
the initial parameter configuration is matched.

\subsection{Training corpora}

\begin{BVVTable}
{Actual neural training collections. Larger
budgets retain the same source snapshot and
approximately equal language-level byte
allocation.}
{training-data}

\begin{tabular}{@{}lrrr@{}}
\toprule
Budget & Documents & UTF-8 bytes & Steps \\
\midrule
96 MiB & 25,039 & 100,671,353 & 1,732 \\
768 MiB & 210,105 & 805,319,457 & 13,925 \\
1,536 MiB & 432,267 & 1,610,619,540 & 27,922 \\
\bottomrule
\end{tabular}

\end{BVVTable}

Each training collection contains approximately
equal raw-byte budgets for Russian, English,
and Chinese.

All tokenizer conditions within a training budget
receive the same ordered raw-text fragment
inventory for a matching training seed.

The training corpus is traversed once per run.

The paired initialization and data-order seeds are

\begin{equation}
\{42,1729,202612\}.
\end{equation}

The frequency-trained tokenizers remain fixed
across these neural data budgets.

\subsection{Matched raw context}

Documents are divided into independently encoded
UTF-8-safe fragments of at most 1,024 bytes.

The byte limit refers to original UTF-8 content,
not to token count.

Fragment boundaries and source-document order
are shared across tokenizer conditions.

Every fragment begins with an explicitly inserted
BOS identifier.

The objective predicts every ordinary token
of the fragment, including the first token
conditioned on BOS.

Right-padding targets are ignored.

EOS is not included as a prediction target.

No conversation markers or instruction templates
are injected.

The neural evaluation therefore measures
short-fragment causal language modeling rather
than long-context packed pretraining or
instruction following.

Whole-document intrinsic BPT and fragment-level
neural token counts need not coincide exactly.

The matched raw context also does not imply
matched token sequence lengths.
Different tokenizers produce different numbers
of positions for the same source fragment.

\subsection{Optimization}

We use AdamW \citep{loshchilov2019adamw} with

\begin{equation}
\beta_1=0.9,\qquad
\beta_2=0.95,\qquad
\epsilon=10^{-8}.
\end{equation}

The peak learning rate is

\begin{equation}
5\times10^{-4}.
\end{equation}

The schedule includes 5\% linear warmup followed
by cosine decay to approximately 10\% of the
peak learning rate.

Weight decay is 0.1 and the gradient-norm
clipping threshold is 1.0.

The global batch contains 64 raw-text fragments.

The microbatch is eight in Series A and F
and sixteen in Series B--E.

Gradients are accumulated across microbatches.

Training uses FP32 parameters with BF16 automatic
mixed precision.

\begin{BVVTable}
{Common neural optimization settings.
The training duration depends on the raw-text
budget.}
{optimization}

\begin{tabular}{@{}ll@{}}
\toprule
Property & Value \\
\midrule
Optimizer & AdamW \\
Peak learning rate & $5\times10^{-4}$ \\
Warmup & 5\% of schedule \\
Final learning rate & Approximately 10\% of peak \\
Weight decay & 0.1 \\
Gradient clipping & 1.0 \\
Dropout & 0 \\
Global batch & 64 fragments \\
Microbatch A, F & 8 fragments \\
Microbatch B--E & 16 fragments \\
Maximum raw fragment & 1,024 UTF-8 bytes \\
Parameter storage & FP32 \\
Automatic mixed precision & BF16 \\
Embedding weights & Tied \\
Positive targets & Ordinary tokens \\
Initial context & BOS \\
EOS target & Disabled \\
Training traversals & One \\
\bottomrule
\end{tabular}

\end{BVVTable}

\subsection{Byte-normalized training objective}

For a batch $\mathcal B$, let $B(x)$ denote
the original UTF-8 byte length of fragment $x$.

Let

\begin{equation}
E_T(x)=(t_1,\ldots,t_{N_T(x)})
\end{equation}

be the deterministic ordinary segmentation under
tokenizer $T$.

Writing $t_0=\mathrm{BOS}$, the optimization
objective is

\begin{equation}
\mathcal L_{\mathcal B}
=
\frac{
-\displaystyle\sum_{x\in\mathcal B}
\sum_{i=1}^{N_T(x)}
\ln P_\theta(t_i\mid t_0,\ldots,t_{i-1})
}{
\displaystyle\sum_{x\in\mathcal B}B(x)
}.
\label{eq:training-loss}
\end{equation}

The same normalization is used across tokenizer
conditions.

This differs from conventional averaging over
non-padding target tokens.

If $N_{\mathcal B}$ is the number of positive
targets and $B_{\mathcal B}$ the raw byte count,
the corresponding relation is

\begin{equation}
\mathcal L_{\mathrm{byte}}
=
\frac{N_{\mathcal B}}{B_{\mathcal B}}
\mathcal L_{\mathrm{token}}.
\end{equation}

The multiplier depends on the tokenizer and
batch composition.

Byte normalization aligns the stated objective
with prediction cost per unit of source text.

It does not eliminate differences in optimization
dynamics, gradient scales, target distributions,
or computational work.

\subsection{Neural evaluation metric}

Token-level perplexity is not directly comparable
across tokenizers with different segmentations.

For each language, we calculate

\begin{equation}
\BPB_\ell(T,\theta)
=
\frac{
-\displaystyle\sum_{x\in\mathcal D_\ell}
\sum_{i=1}^{N_T(x)}
\ln P_\theta(t_i\mid t_0,\ldots,t_{i-1})
}{
B_\ell\ln 2
}.
\label{eq:bpb}
\end{equation}

The primary aggregate is

\begin{equation}
\MacroBPB=
\frac{1}{3}
\sum_{\ell\in\{\mathrm{RU,EN,ZH}\}}
\BPB_\ell.
\end{equation}

Lower BPB is better.

This quantity measures the negative log-likelihood
of the tokenizer's deterministic canonical
identifier sequence normalized by original
source bytes.

It does not marginalize over all possible token
sequences decoding to the same byte string.

The measurement also excludes the cost of
transmitting fragment lengths, EOS, and tokenizer
metadata.

We therefore interpret BPB as a normalized
canonical-sequence prediction metric rather than
a complete lossless file-compression measurement.

\subsection{Compression and conditional prediction}

For a fixed language and an identical fragment
collection, let the average predictive cost per
ordinary token be

\begin{equation}
H_{\mathrm{token},\ell}
=
\frac{
-\sum_x\sum_i\log_2
P_\theta(t_i\mid t_0,\ldots,t_{i-1})
}{
N_\ell
}.
\end{equation}

Then

\begin{equation}
\BPB_\ell=
\frac{N_\ell}{B_\ell}
H_{\mathrm{token},\ell}
=
\frac{H_{\mathrm{token},\ell}}
{\BPT_\ell}.
\label{eq:bpb-factorization}
\end{equation}

This identity separates the number of prediction
targets per byte from the average predictive
cost of those targets.

Higher compression reduces the first factor,
but can coincide with an increase in the second.

For two tokenizer--model pairs evaluated on the
same fragments,

\begin{equation}
\frac{\BPB_\ell(T_1)}
{\BPB_\ell(T_2)}
=
\frac{\BPT_\ell(T_2)}
{\BPT_\ell(T_1)}
\frac{H_{\mathrm{token},\ell}(T_1)}
{H_{\mathrm{token},\ell}(T_2)}.
\end{equation}

The identity holds at the language level for
identical input segmentation conditions.

Whole-document intrinsic BPT should not be
substituted directly for fragment-level BPT
in this expression.

This distinction is central to interpreting
the neural results.

\subsection{Predictive baselines}

A uniform distribution over the complete
identifier space has prediction cost

\begin{equation}
\BPB_{\mathrm{uniform}}
=
\frac{N\log_2 K}{B}.
\end{equation}

We additionally fit a zero-order predictive
distribution using observed training frequencies.

With additive smoothing $\alpha=0.5$,

\begin{equation}
\widehat P(t)
=
\frac{f_{\mathrm{train}}(t)+\alpha}
{N_{\mathrm{train}}+\alpha K}.
\end{equation}

The resulting unigram BPB is evaluated on
held-out inputs.

Unlike the empirical entropy estimate in
Section~\ref{sec:representation-cost}, this
baseline fits its probability distribution
using training data rather than the test
sample itself.

The uniform, unigram, and neural predictors
therefore provide three distinct evaluations
of the same deterministic representation.

\subsection{Statistical evaluation}
\label{sec:neural-statistics}

We report means and sample standard deviations
across three paired neural training seeds.

For selected comparisons, we additionally perform
a paired stratified document bootstrap with
10,000 repetitions \citep{efron1979}.

Fragment-level negative log-likelihoods are
aggregated by source document.

Per-document negative log-likelihood is averaged
over matching trained seeds.

Documents are then resampled independently
within each language, using paired indices for
the compared configurations.

The reported difference is

\begin{equation}
\Delta_{\mathrm{BPB}}=
\BPB_{\mathrm{target}}
-
\BPB_{\mathrm{reference}}.
\end{equation}

Negative differences favor the target.

Relative prediction improvement is defined as

\begin{equation}
S_{\mathrm{BPB}}(T,R)=
100\left(
1-\frac{\MacroBPB(T)}{\MacroBPB(R)}
\right).
\end{equation}

The percentile intervals characterize document
sampling variability conditional on the evaluated
trained model instances.

They do not capture the complete uncertainty
associated with neural initialization, tokenizer
construction, corpus selection, or model scale.

No multiple-comparison correction is applied
to the exploratory interval collection.

\subsection{Hardware and software}
\label{sec:neural-hardware}

The reported neural campaign used four NVIDIA
H100 80GB HBM3 devices executing independent
single-GPU training jobs.

The recorded neural environment includes:

\begin{itemize}

\item Python 3.11.11;

\item PyTorch 2.8.0;

\item CUDA 12.8;

\item Tokenizers 0.22.1;

\item NumPy 2.2.6.

\end{itemize}

The \TotalRuns{} training runs processed
approximately \TotalTokensB{} billion training
token targets and \TotalRawGiB{} GiB of cumulative
raw-text exposure, including repeated use of the
same corpora across configurations and seeds.

The sum of recorded training-loop durations
was approximately \TotalGPUHours{} GPU-hours.

Evaluation, initialization, checkpoint writing,
and corpus preparation are excluded from this
training-loop total.

The cumulative exposure does not represent
\TotalRawGiB{} GiB of unique training data.

% ============================================================
% 16. Neural results
% ============================================================

\section{Neural Language-Modeling Results}
\label{sec:neural-results}

\subsection{Compression and prediction}

    \begin{table}[!htbp]
        \centering
        \footnotesize
        \caption{Mean Wikipedia test Macro BPB over three
training seeds for the principal 32K comparisons.
All reported configurations use 32,768 total
identifiers. Lower is better. Dashes indicate
unmeasured configuration--series combinations.}
        \label{tab:neural-main}
        \begin{adjustbox}{max width=\linewidth}
            \begin{tabular}{@{}lrrrrr@{}}
\toprule
\textbf{Tokenizer} & \textbf{A} & \textbf{B} & \textbf{C} & \textbf{D} & \textbf{E} \\
\midrule
BVV Tri & 1.72582 & 1.66434 & 1.33469 & 1.26993 & 1.13877 \\
Frequency Free & 2.00644 & 1.98308 & 1.35205 & 1.29205 & 1.16222 \\
Frequency GPT2 & 1.75766 & 1.70831 & 1.30997 & 1.25080 & 1.12983 \\
Frequency Hybrid & 1.76110 & 1.71502 & 1.31392 & 1.25467 & -- \\
BVV GPT2 rebuilt & 1.71760 & 1.65459 & 1.33284 & 1.26669 & -- \\
BVV Hybrid rebuilt & 1.72335 & 1.66043 & 1.33511 & 1.26837 & 1.13720 \\
BVV Backbone & 1.70974 & 1.65380 & 1.32656 & 1.25993 & -- \\
Optimal DP & 1.72680 & 1.66472 & 1.33529 & 1.26871 & -- \\
\bottomrule
\end{tabular}

        \end{adjustbox}
    \end{table}%

At the smaller 96 MiB training budget,
BVV Tri achieves lower test BPB than both
the unrestricted and GPT2-style frequency
baselines.

For the Mini architecture, Tri achieves
approximately 1.72582 BPB, compared with
2.00644 for Frequency Free and 1.75766 for
Frequency GPT2.

The corresponding relative BPB reductions are
13.99\% and 1.81\%.

For the Small architecture, the reductions
are approximately 16.07\% and 2.57\%,
respectively.

These observations contrast with the intrinsic
representation ranking, where Frequency Free
achieves the highest target-language BPT.

\ResearchFigure{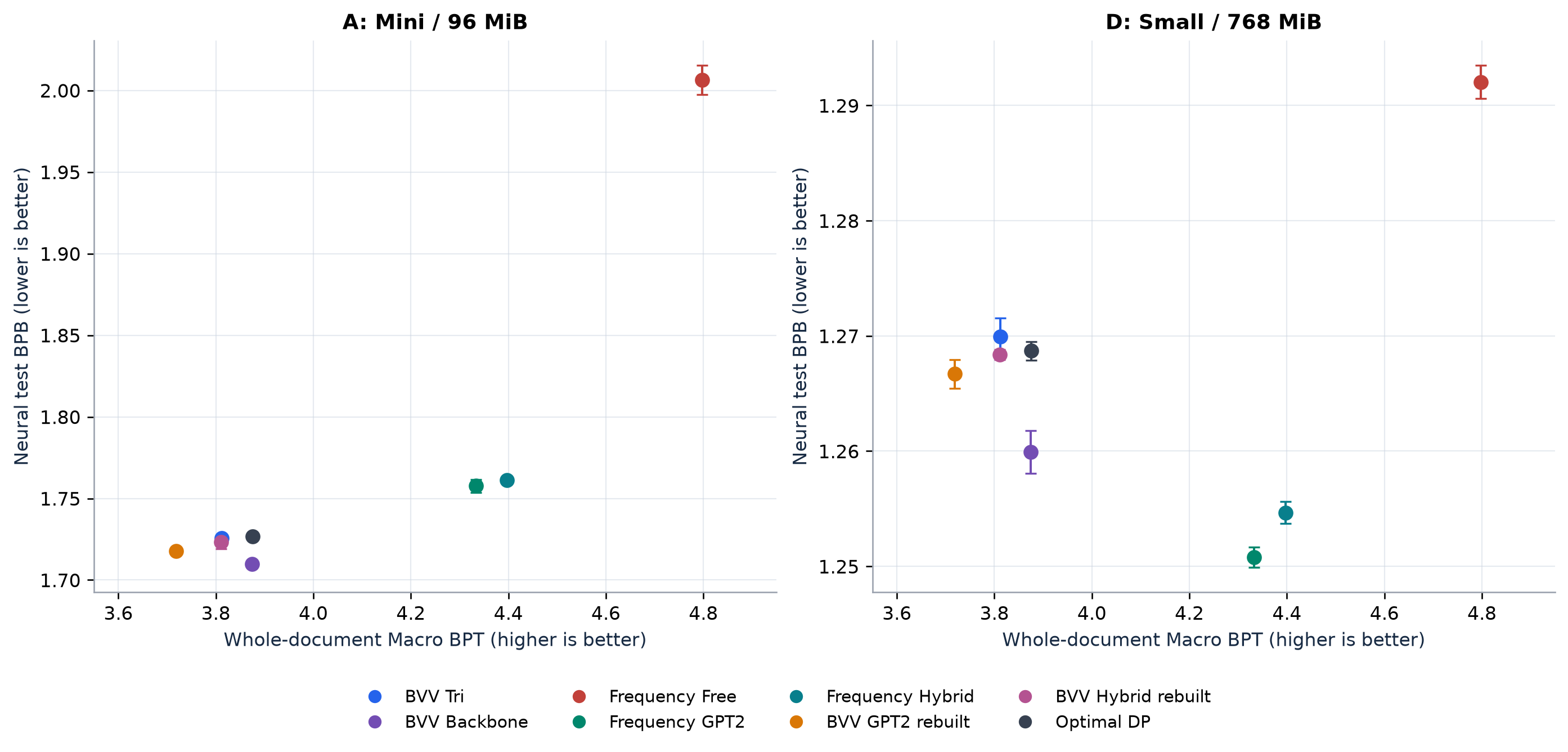}
{Whole-document intrinsic compression versus
fragment-level neural test prediction.
Each point represents a 32K tokenizer configuration.
Vertical error bars indicate sample standard
deviations across three neural seeds.}
{compression-neural}

In terms of Equation~\ref{eq:bpb-factorization},
the lower number of positions produced by
Frequency Free does not compensate for the
predictive cost of those positions under the
examined small-budget neural training conditions.

This observation concerns finite trained models.

It is not a claim that the underlying text
contains different information when represented
by different reversible tokenizers.

\subsection{Training-budget-dependent reversal}

Increasing the training corpus from approximately
96 to 768 MiB changes the relative ordering
between BVV Tri and Frequency GPT2.

For Mini, Frequency GPT2 achieves approximately
1.30997 BPB compared with 1.33469 for Tri.

For Small, the corresponding values are
approximately 1.25080 and 1.26993.

Frequency GPT2 additionally achieves the lowest
mean test BPB among the four Series E conditions,
at approximately 1.12983 compared with 1.13877
for Tri.

The larger training budgets substantially reduce
the disadvantage of unrestricted Frequency Free
relative to Tri.

For Mini, the relative advantage of Tri over
Frequency Free decreases from approximately
13.99\% in Series A to 1.28\% in Series C.

Frequency Free nevertheless retains a higher
mean primary-test BPB than Frequency GPT2 in
all five principal 32K series.

\begin{BVVTable}
{Relative Wikipedia BPB savings of Tri.
Positive values favor Tri. Comparisons are
computed from the reported mean scores and
rounded for presentation.}
{neural-relative}

\begin{tabular}{@{}llrr@{}}
\toprule
Series & Backbone & vs.\ Frequency Free & vs.\ Frequency GPT2 \\
\midrule
A & Mini, 96 MiB & $+13.99\%$ & $+1.81\%$ \\
B & Small, 96 MiB & $+16.07\%$ & $+2.57\%$ \\
C & Mini, 768 MiB & $+1.28\%$ & $-1.89\%$ \\
D & Small, 768 MiB & $+1.71\%$ & $-1.53\%$ \\
E & Medium, 1,536 MiB & $+2.02\%$ & $-0.79\%$ \\
\bottomrule
\end{tabular}

\end{BVVTable}

These measurements establish a ranking reversal
within the evaluated training regimes.

They do not establish a universal crossover
threshold for larger models or other corpora.

\ResearchFigure{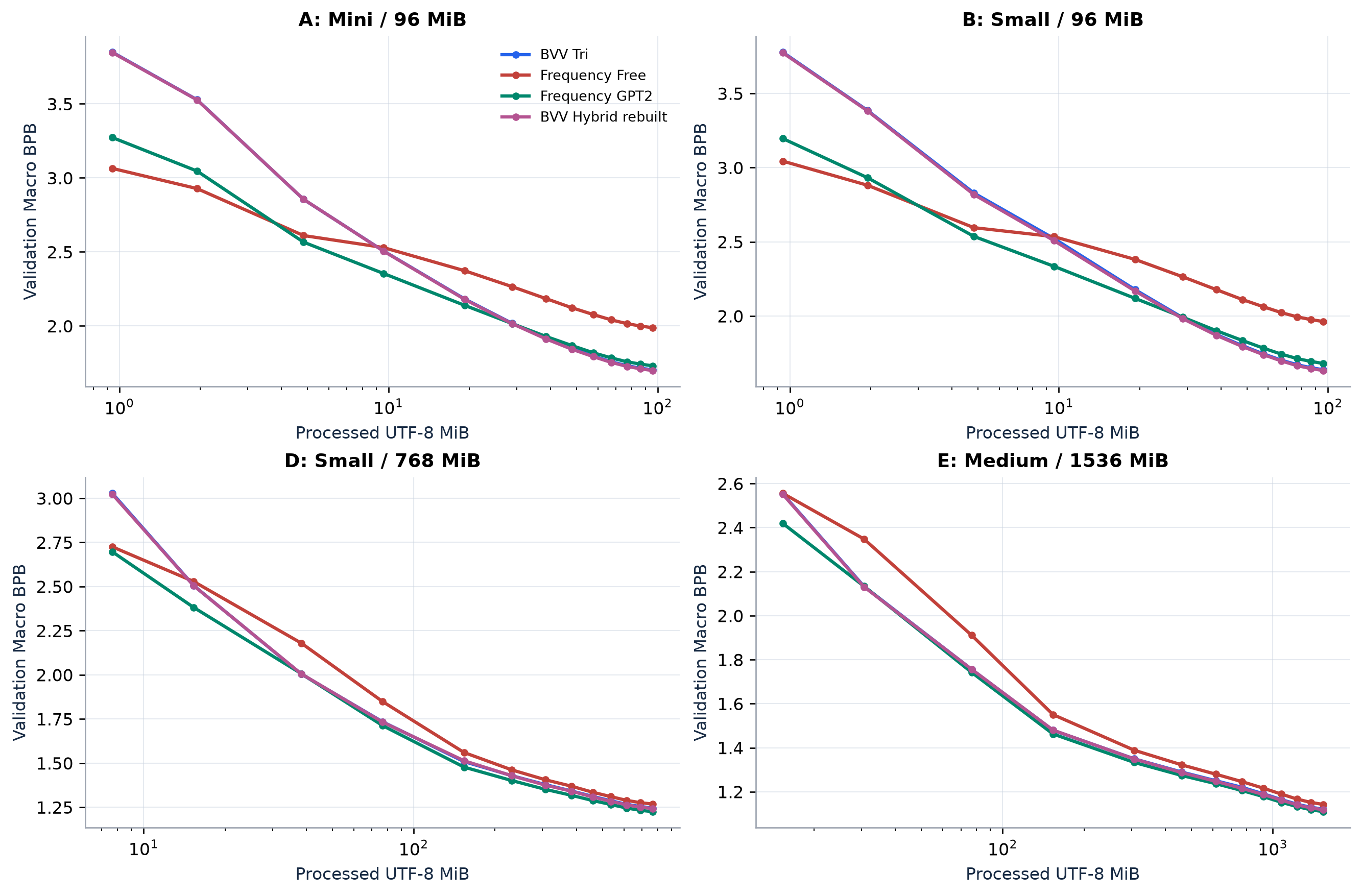}
{Mean validation learning curves at matched
processed raw-text budgets. The validation curves
use a fixed subset of fragments. The initial
untrained point is omitted from the logarithmic
horizontal axis.}
{learning-curves}

\subsection{Matched runtime boundary policy}

We compare frequency-trained GPT2-style BPE
against boundary-aware BVV GPT2 reconstruction.

Both configurations use the corresponding
GPT2-style runtime boundary policy and the
same vocabulary capacity.

\begin{BVVTable}
{Matched GPT2 boundary policy.
Differences are reconstructed BVV minus
frequency-trained Wikipedia BPB. Values are
calculated from the displayed six-decimal
series means.}
{matched-policy}

\begin{tabular}{@{}lrrr@{}}
\toprule
Series & BVV GPT2 & Frequency GPT2 & Difference \\
\midrule
A & 1.717601 & 1.757655 & $-0.040054$ \\
B & 1.654593 & 1.708311 & $-0.053718$ \\
C & 1.332841 & 1.309965 & $+0.022876$ \\
D & 1.266693 & 1.250799 & $+0.015894$ \\
\bottomrule
\end{tabular}

\end{BVVTable}

The difference changes sign for both backbone
architectures when the training budget increases.

The observed reversal therefore cannot be
explained solely by the absence of a runtime
regular-expression pre-tokenizer in the original
BVV configuration.

Vocabulary selection, merge order, training
target distributions, and computational work
remain different.

\subsection{Zero-order and contextual prediction}

\begin{BVVTable}
{Uniform, training-fitted unigram, and trained
Transformer prediction in Series A. All columns
report test Macro BPB.}
{predictive}

\begin{tabular}{@{}lrrr@{}}
\toprule
Tokenizer & Uniform & Unigram & Neural \\
\midrule
BVV Tri & 3.94279 & 3.17870 & 1.72582 \\
BVV Hybrid rebuilt & 3.94390 & 3.17619 & 1.72335 \\
Frequency GPT2 & 3.47248 & 2.86088 & 1.75766 \\
Frequency Free & 3.13738 & 2.83234 & 2.00644 \\
\bottomrule
\end{tabular}

\end{BVVTable}

Frequency Free exhibits the lowest uniform and
zero-order BPB in this comparison.

Nevertheless, it exhibits the highest trained
neural BPB.

The ordering therefore depends on the predictive
model used to evaluate the representation.

\ResearchFigure{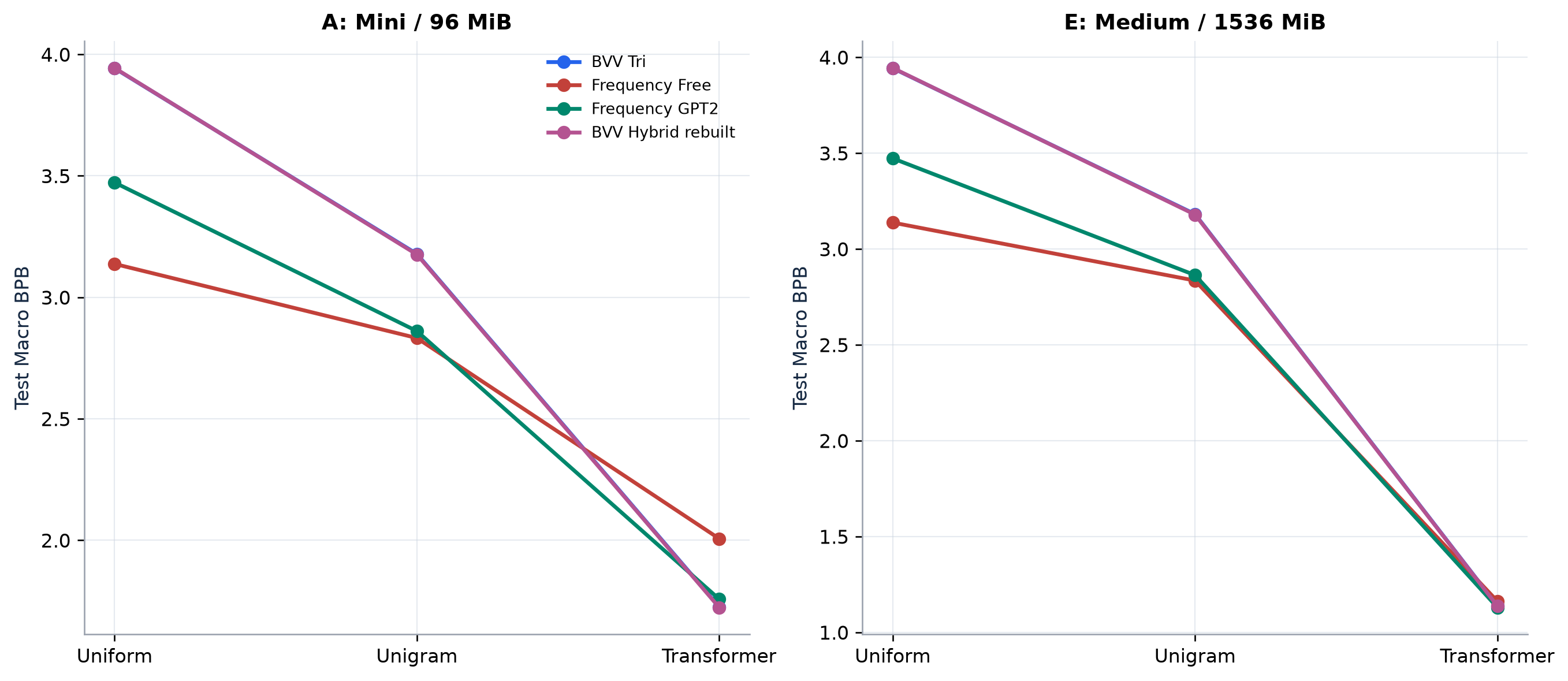}
{Uniform, training-fitted unigram, and trained
Transformer BPB at two experimental budgets.
Connecting lines indicate different predictive
models, not successive neural training epochs.}
{predictive-baselines}

The difference between unigram and neural BPB
can be used as a descriptive measure of additional
predictive improvement from contextual modeling.

It is not a direct estimate of mutual information
or an isolated measure of semantic representation
quality.

For example, Tri improves from 3.17870 unigram
BPB to approximately 1.72582 neural BPB in
Series A.

Frequency Free improves from 2.83234 to
approximately 2.00644.

The latter begins with a more efficient
zero-order representation but obtains a smaller
observed improvement from the trained contextual
predictor under this regime.

\subsection{Unicode infrastructure and Backbone}

Backbone achieves lower mean Wikipedia BPB
than Tri in all four Series A--D comparisons.

At 32K, the proportion of emitted Chinese tokens
that are not independently valid UTF-8 decreases
from approximately 13.56\% for Tri to 2.84\%
for Backbone.

On the fragment-level test representation,
the number of boundaries inside Unicode code
points decreases from 50,581 to 8,972.

In Series D, Chinese BPB decreases from
1.659895 to 1.635227.

\begin{BVVTable}
{Tri and Backbone at 32,768 total identifiers.
Differences are Backbone minus Tri mean
Wikipedia BPB.}
{backbone-neural}

\begin{tabular}{@{}lrrr@{}}
\toprule
Series & Tri & Backbone & Difference \\
\midrule
A & 1.725823 & 1.709740 & $-0.016083$ \\
B & 1.664336 & 1.653798 & $-0.010538$ \\
C & 1.334693 & 1.326564 & $-0.008129$ \\
D & 1.269932 & 1.259934 & $-0.009998$ \\
\bottomrule
\end{tabular}

\end{BVVTable}

The observed association is consistent with a
potential benefit from improved Unicode
infrastructure.

However, Backbone combines Unicode anchors,
priority inheritance, and consensus weighting.

The experiment does not identify the isolated
contribution of any single intervention.

Moreover, an independently invalid UTF-8 token
is not intrinsically incorrect in a reversible
byte-level tokenizer.

The relevant question is how the distribution
of such fragments affects representation and
learning under the evaluated conditions.

\subsection{Interpreting rank evidence}

The rank controls in Table~\ref{tab:ranks}
provide a further example of different intrinsic
and neural rankings.

Removing observed rank evidence substantially
reduces intrinsic compression, yet the support-only
configuration achieves a lower mean Series A
BPB than Tri.

The shuffled-rank control performs worse than
Tri on both intrinsic TRI compression and the
Series A neural test.

These results support the usefulness of the
examined rank assignments for representation
efficiency.

They do not establish that the same priority
function is optimal for neural prediction,
nor that one randomized control characterizes
the distribution over all possible rank
permutations.

% ============================================================
% 17. Same-vocabulary neural segmentation
% ============================================================

\section{Same-Vocabulary Neural Segmentation}
\label{sec:neural-segmentation}

We compare four segmentation policies using
the identical 32,512-entry Tri byte vocabulary
and identifier mapping.

The models have identical architecture,
vocabulary capacity, and matched initial
parameters within each seed.

Only the segmentation policy changes the
representation of the input text.

\begin{BVVTable}
{Same-vocabulary neural modeling in Series A.
BPT is measured on complete documents.
BPB is measured on matched raw-text fragments.}
{same-vocab-neural}

\begin{tabular}{@{}lrrrr@{}}
\toprule
Policy & TRI BPT & Wiki BPB & Fresh BPB & OOD BPB \\
\midrule
BPE & 3.812118 & 1.725823 & 1.712448 & 2.173681 \\
Forward greedy & 3.853400 & 1.720489 & 1.705857 & 2.164865 \\
Reverse greedy & 3.845058 & 1.726177 & 1.713188 & 2.175107 \\
Optimal DP & 3.875502 & 1.726800 & 1.713854 & 2.174803 \\
\bottomrule
\end{tabular}

\end{BVVTable}

\ResearchFigure{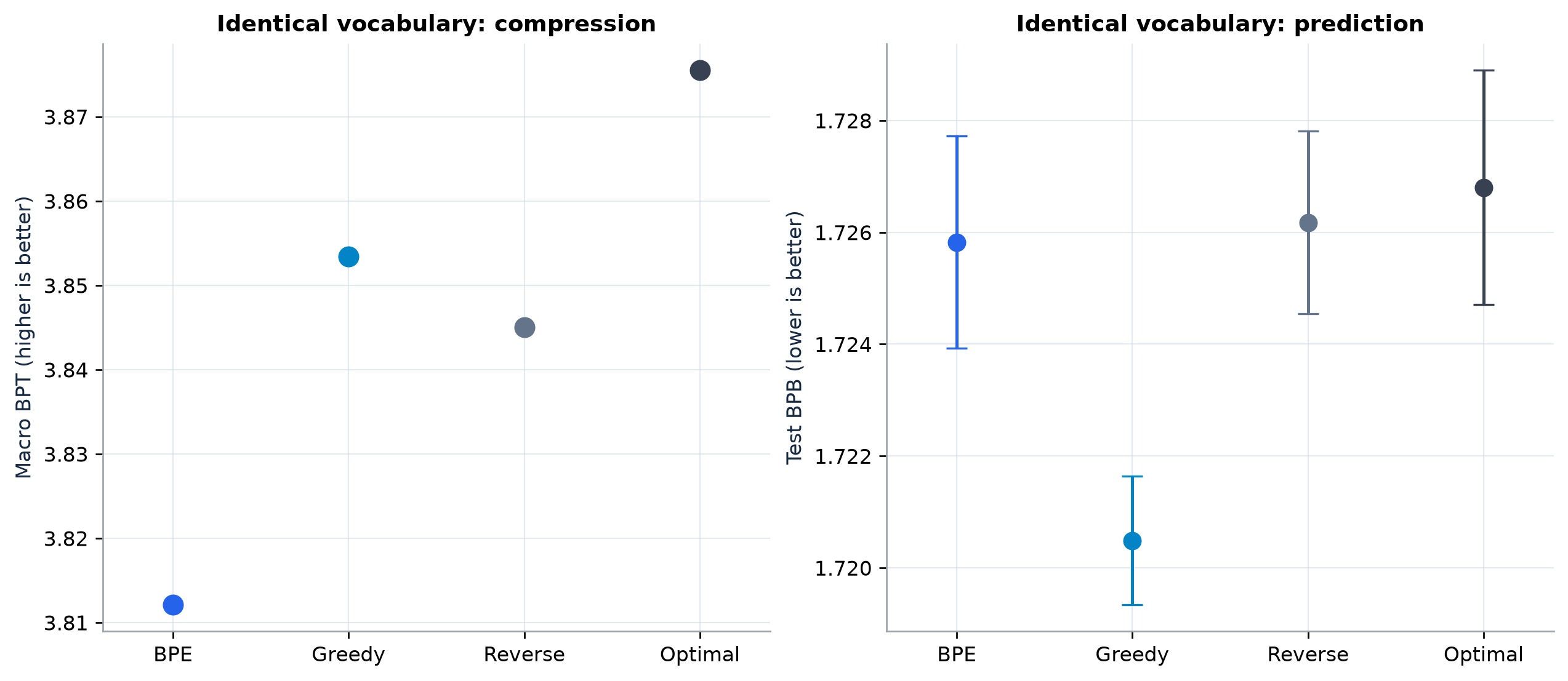}
{Compression and neural prediction with the
same ordinary byte vocabulary and identifier
mapping. Error bars indicate standard deviations
across three training seeds.}
{segmentation}

Exact minimum-token segmentation achieves
the highest BPT but not the lowest neural BPB.

Forward greedy segmentation achieves the lowest
mean BPB of the four policies in Series A.

The paired document-bootstrap difference between
BPE and Optimal DP on the original test is
$-0.000977$ BPB, with a 95\% interval of
$[-0.002078,0.000191]$.

The interval includes zero.

\begin{BVVTable}
{Ordered BPE versus exact minimum-token
segmentation over the same Tri 32K vocabulary.
Differences are BPE minus Optimal DP mean
Wikipedia BPB.}
{dp-neural-series}

\begin{tabular}{@{}lrrr@{}}
\toprule
Series & BPE & Optimal DP & Difference \\
\midrule
A & 1.725823 & 1.726800 & $-0.000977$ \\
B & 1.664336 & 1.664724 & $-0.000388$ \\
C & 1.334693 & 1.335286 & $-0.000593$ \\
D & 1.269932 & 1.268706 & $+0.001226$ \\
\bottomrule
\end{tabular}

\end{BVVTable}

In Series D, Optimal DP achieves approximately
1.26871 BPB compared with 1.26993 for BPE.

The direction of the small difference therefore
changes across training conditions.

These measurements connect the intrinsic Oracle
experiments to neural modeling.

Even when the vocabulary and initial model
parameters are matched, reducing the number
of representation units does not necessarily
improve the predictive performance of the
trained Transformer.

Minimum token count is therefore not a sufficient
criterion for selecting a neural segmentation
policy.

The results do not establish equivalence of
all four segmentation methods, particularly
because the two greedy alternatives were not
evaluated across every training regime.

% ============================================================
% 18. Vocabulary scaling
% ============================================================

\section{Vocabulary Capacity and Neural Prediction}
\label{sec:vocabulary-scaling}

\subsection{Fixed-backbone design}

For hidden dimension $d$ and complete identifier
capacity $K$, a tied embedding and output
matrix contains

\begin{equation}
P_{\mathrm{vocab}}=Kd
\end{equation}

parameters.

With fixed Transformer blocks,

\begin{equation}
P_{\mathrm{total}}
=
P_{\mathrm{blocks}}+Kd,
\end{equation}

where $P_{\mathrm{blocks}}$ includes the
non-vocabulary model parameters.

The Small architecture contains 25,698,816
non-vocabulary parameters.

Increasing capacity from 16,384 to 131,072
positions therefore increases the total parameter
count from approximately 34.09 million to
92.81 million while leaving the Transformer
blocks unchanged.

This is a fixed-backbone experiment, not a
fixed-total-parameter experiment.

\begin{BVVTable}
{Vocabulary scaling with fixed Small Transformer
blocks on approximately 768 MiB. The 32K points
are taken from Series D; the remaining points
are from Series F. Global batch is fixed, but
microbatch sizes differ between these series.}
{vocabulary-scaling}

\begin{tabular}{@{}rrrrr@{}}
\toprule
Capacity & M params & Tri BPT & Tri BPB & Freq.\ GPT2 BPB \\
\midrule
16,384 & 34.09 & 3.1507 & 1.275909 & 1.247096 \\
32,768 & 42.48 & 3.8121 & 1.269932 & 1.250799 \\
49,152 & 50.86 & 4.1077 & 1.273478 & -- \\
65,536 & 59.25 & 4.2832 & 1.282288 & 1.293776 \\
98,304 & 76.03 & 4.5088 & 1.298564 & -- \\
131,072 & 92.81 & 4.6750 & 1.312866 & 1.364615 \\
\bottomrule
\end{tabular}

\end{BVVTable}

\ResearchFigure{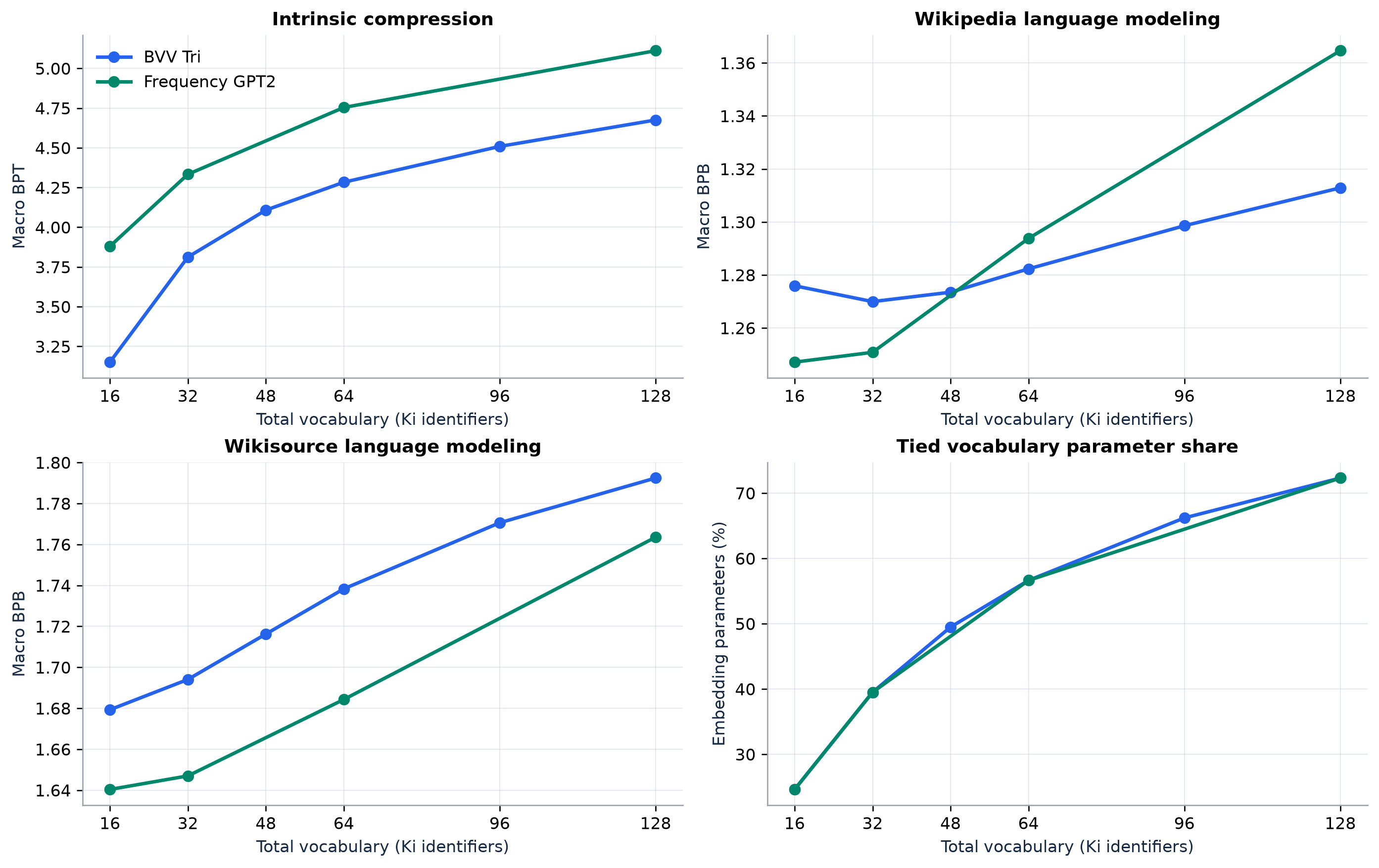}
{Vocabulary scaling with fixed Small Transformer
blocks. Larger vocabulary capacity improves
intrinsic BPT while increasing the vocabulary
parameter fraction. Neural BPB exhibits a
different dependence on capacity.}
{vocabulary-scaling}

Within the evaluated Tri configurations,
32K achieves the lowest mean Wikipedia BPB.

Within the frequency-trained GPT2 configurations,
16K achieves the lowest mean Wikipedia BPB.

The latter also achieves the lowest observed mean
primary-test BPB among the combined Small-backbone
configurations evaluated on 768 MiB.

The experiment does not establish a global optimum
because smaller capacities and additional training
budgets were not exhaustively evaluated.

\subsection{Increasing parameter allocation}

The fraction of model parameters assigned to
the tied vocabulary matrix is

\begin{equation}
\rho_{\mathrm{vocab}}=
\frac{Kd}{P_{\mathrm{blocks}}+Kd}.
\end{equation}

For the Small architecture, vocabulary parameters
account for approximately 24.6\% of total parameters
at 16K and 72.3\% at 128K.

At 128K, the vocabulary matrix therefore contains
substantially more parameters than the remainder
of the Transformer.

For Tri, increasing capacity from 32K to 128K
improves whole-document TRI BPT from approximately
3.8121 to 4.6750.

The corresponding mean Wikipedia neural BPB
increases from 1.269932 to 1.312866.

For Frequency GPT2, the corresponding BPB
increases from 1.250799 to 1.364615.

Additional vocabulary parameters do not provide
the same type of capacity as additional attention
or feed-forward layers.

These measurements illustrate why total parameter
count alone is insufficient to characterize the
effective architectural change.

\subsection{Positive target utilization}
\label{sec:target-utilization}

\begin{BVVTable}
{Positive target utilization of nested Tri
vocabularies on the 768 MiB training corpus.
The final column reports the fraction of ordinary
entries observed at most ten times.}
{tail}

\begin{tabular}{@{}rrrrr@{}}
\toprule
Capacity & Zero & 1--10 & At most 10 & Fraction \\
\midrule
16,384 & 587 & 808 & 1,395 & 8.65\% \\
32,768 & 1,326 & 2,215 & 3,541 & 10.89\% \\
49,152 & 2,552 & 4,121 & 6,673 & 13.65\% \\
65,536 & 4,253 & 6,323 & 10,576 & 16.20\% \\
98,304 & 9,336 & 11,528 & 20,864 & 21.28\% \\
131,072 & 16,321 & 17,422 & 33,743 & 25.79\% \\
\bottomrule
\end{tabular}

\end{BVVTable}

The proportion of rarely observed ordinary
targets increases with vocabulary capacity.

At 128K, 16,321 ordinary entries are never
observed as positive targets in the training
collection.

A total of 33,743 ordinary entries are observed
at most ten times.

This pattern is consistent with a statistical
cost of larger inventories under limited training
data.

However, it does not explain the complete result.

The 128K Frequency GPT2 tokenizer has substantially
fewer unused ordinary entries than Tri but a
higher mean Wikipedia neural BPB at the same
capacity.

An identifier absent as a positive training
target can still receive gradients through
the dense output distribution.

Positive target frequency should therefore not
be interpreted as a complete count of embedding
parameter updates.

\subsection{Interaction with vocabulary construction}

At 16K and 32K, Frequency GPT2 achieves lower
mean Wikipedia BPB than Tri.

At 64K and 128K, the ordering reverses.

At 128K, Tri achieves 1.312866 BPB compared
with 1.364615 for Frequency GPT2.

On Wikisource, however, Frequency GPT2 achieves
lower mean BPB at all four shared vocabulary
capacities.

Vocabulary construction and capacity therefore
interact with the evaluation domain.

The measurements do not support a universal
ordering of vocabulary sizes or construction
procedures.

% ============================================================
% 19. Domain transfer
% ============================================================

\section{Cross-Domain Neural Evaluation}
\label{sec:transfer}

The neural evaluation uses three test collections.

The original Wikipedia test preserves comparability
with the initial tokenizer study.

Fresh Wikipedia supplies additional documents from
the same snapshot.

Wikisource provides a different textual collection
in the same three languages.

The latter is treated as an out-of-domain
evaluation relative to the Wikipedia training
distribution.

\ResearchFigure{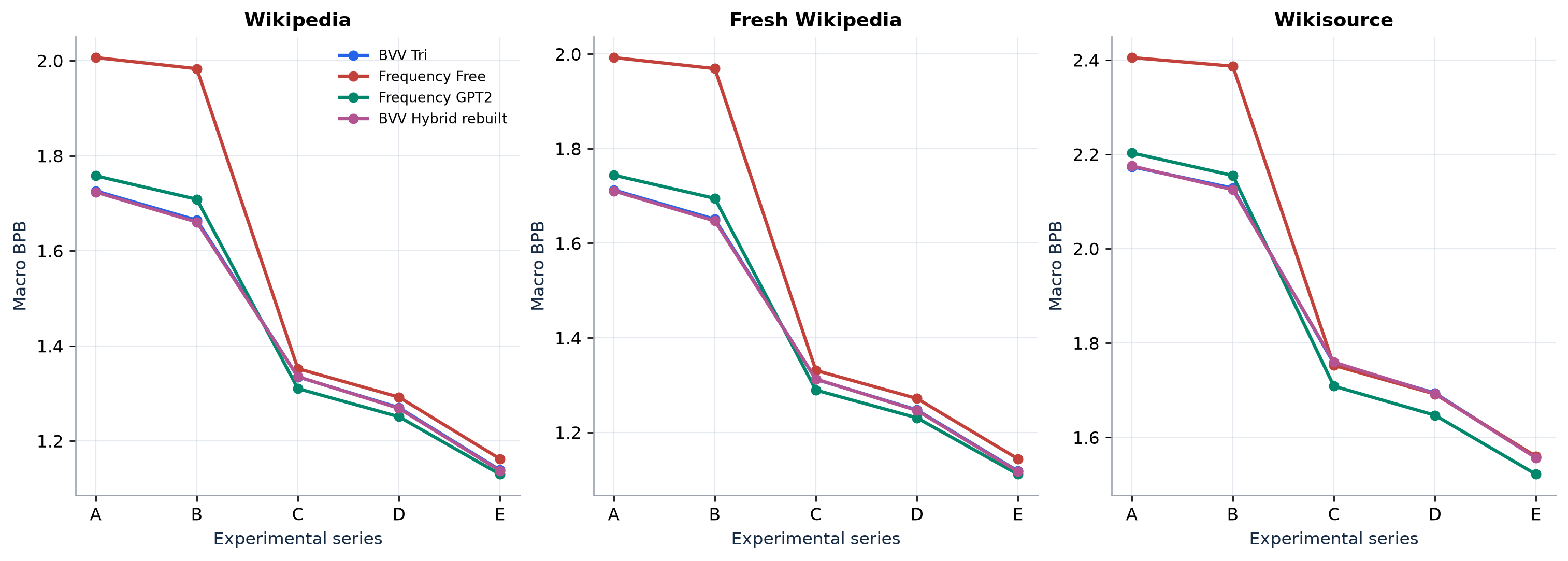}
{Mean neural BPB across the original Wikipedia
test, additional Wikipedia documents, and
Wikisource. Series letters identify different
training conditions rather than equally spaced
scaling increments.}
{domain-transfer}

\begin{BVVTable}
{Series E cross-domain neural results.
All configurations use 32,768 total identifiers
and the Medium Transformer.}
{domain-e}

\begin{tabular}{@{}lrrr@{}}
\toprule
Tokenizer & Wikipedia & Fresh Wikipedia & Wikisource \\
\midrule
BVV Tri & 1.138765 & 1.118252 & 1.557341 \\
Frequency Free & 1.162224 & 1.144033 & 1.559794 \\
Frequency GPT2 & 1.129829 & 1.111466 & 1.521874 \\
BVV Hybrid rebuilt & 1.137202 & 1.117003 & 1.556564 \\
\bottomrule
\end{tabular}

\end{BVVTable}

In Series E, Frequency GPT2 achieves approximately
1.52187 Wikisource BPB, compared with 1.55734
for Tri and 1.55656 for reconstructed Hybrid BVV.

The relative advantage of Frequency GPT2 over
Tri is approximately 2.28\% when normalized
by Tri BPB.

The difference between Tri and unrestricted
Frequency Free is substantially smaller on
Wikisource at the larger training budgets.

The paired document-bootstrap intervals for this
comparison include zero in Series C, D, and E.

The Fresh Wikipedia results additionally permit
inspection of whether the primary ranking is
specific to the previously examined documents.

For example, in Series D the Frequency GPT2
configuration achieves 1.230674 Fresh Wikipedia
BPB compared with 1.247459 for Tri.

In Series A, the corresponding ordering is
reversed: Tri achieves 1.712448 compared with
1.743916 for Frequency GPT2.

These observations are consistent with the
training-budget-dependent reversal on the
original test.

They do not imply that every individual
comparison generalizes to arbitrary document
collections.

The cross-domain evaluation remains restricted
to Russian, English, and Chinese.

It does not establish neural transfer to the
forty XL40 languages.

% ============================================================
% 20. Computational efficiency
% ============================================================

\section{Computational Efficiency}
\label{sec:compute}

\subsection{Analytical computation proxy}

Matching raw-text exposure does not match the
number of generated training targets or the
computational work performed by each model.

For approximate accounting of linear layers
and attention operations, the implementation
uses the proxy

\begin{align}
F_{\mathrm{proxy}}\approx{}&
6P_{\mathrm{blocks}}N_{\mathrm{padded}}
\nonumber\\
&+6P_{\mathrm{vocab}}N_{\mathrm{valid}}
\nonumber\\
&+12Ld\sum_b B_bT_b^2,
\label{eq:flops}
\end{align}

where $L$ is the number of Transformer layers,
$d$ is the hidden dimension,
$N_{\mathrm{padded}}$ counts processed padded
backbone positions,
$N_{\mathrm{valid}}$ counts positive target
positions, and $B_b,T_b$ are the microbatch
dimensions.

This is an analytical proxy rather than a
hardware-counter measurement.

Effective causal attention work, kernel fusion,
memory traffic, padding behavior, and device
utilization may differ from the estimate.

The complete campaign accounts for approximately
\TotalEstimatedEFLOP{} estimated training EFLOP
under this convention.

\subsection{Measured training-loop cost}

\begin{BVVTable}
{Series E training-loop cost and final prediction
metrics. Durations and computational estimates
are averaged across three neural seeds.}
{compute-e}

\begin{tabular}{@{}lrrrr@{}}
\toprule
Configuration & M targets & Seconds & PFLOP & Wiki BPB \\
\midrule
Tri & 433.34 & 3,163 & 451.84 & 1.138765 \\
Frequency Free & 342.45 & 2,682 & 355.68 & 1.162224 \\
Frequency GPT2 & 379.22 & 2,850 & 393.12 & 1.129829 \\
BVV Hybrid rebuilt & 433.43 & 3,175 & 452.31 & 1.137202 \\
\bottomrule
\end{tabular}

\end{BVVTable}

Frequency Free processes the smallest number
of positive targets and has the lowest estimated
computational work among the four Series E
configurations.

It nevertheless achieves the highest mean
Wikipedia BPB.

Frequency GPT2 processes fewer training positions
than Tri while also achieving lower mean test
BPB.

Relative to Tri in Series E, Frequency GPT2
reduces the reported mean training-loop duration
by approximately 9.9\% and the analytical
computation proxy by approximately 13.0\%.

Consequently, the comparison cannot be reduced
to a preference for either maximal or minimal
sequence length.

These timing measurements concern the reported
implementation and hardware configuration.

\ResearchFigure{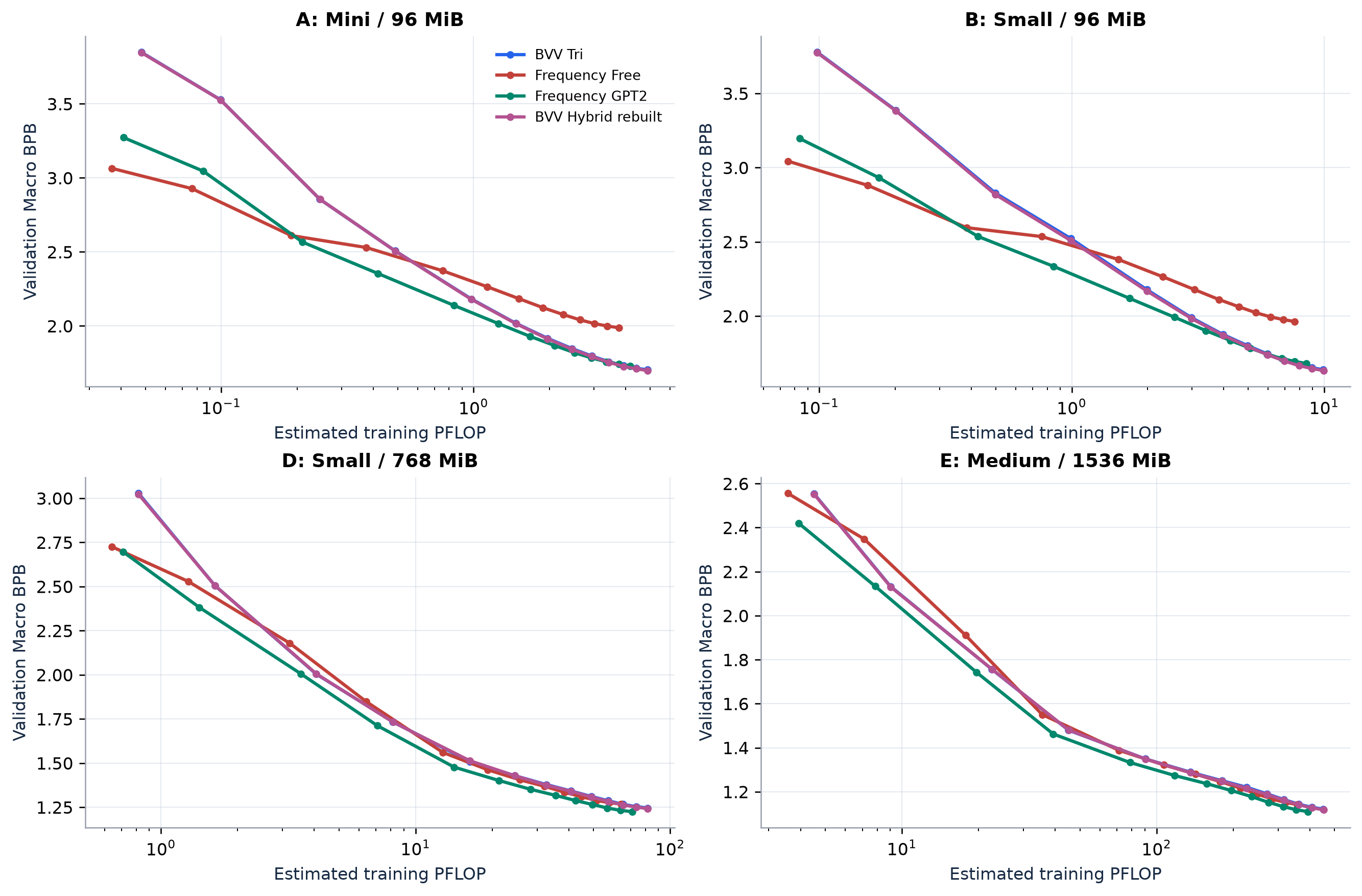}
{Validation BPB as a function of the cumulative
analytical training FLOP proxy. Different
tokenizer conditions reach different final
computational budgets.}
{compute-curves}

\subsection{Retrospective common-budget comparison}

For a secondary descriptive analysis, we linearly
interpolate the recorded validation learning
curves at the minimum final estimated FLOP
budget among four common configurations within
each seed.

The resulting values are averaged across seeds.

    \begin{table}[!htbp]
        \centering
        \footnotesize
        \caption{Validation Macro BPB at retrospective common
estimated computational budgets. The validation
subset is fixed. These are interpolated values,
not additional independently trained endpoints.}
        \label{tab:compute-results}
        \begin{adjustbox}{max width=\linewidth}
            \begin{tabular}{@{}lrrrrr@{}}
\toprule
\textbf{Series} & \textbf{PFLOP} & \textbf{Tri} & \textbf{Free} & \textbf{GPT2} & \textbf{Hybrid BVV} \\
\midrule
A & 3.769 & 1.74054 & 1.98803 & 1.74211 & 1.73609 \\
B & 7.651 & 1.68058 & 1.96288 & 1.69360 & 1.67466 \\
C & 32.905 & 1.33214 & 1.32796 & 1.28966 & 1.33134 \\
D & 64.085 & 1.26950 & 1.26803 & 1.23217 & 1.26653 \\
E & 355.681 & 1.14588 & 1.14226 & 1.11759 & 1.14345 \\
\bottomrule
\end{tabular}

        \end{adjustbox}
    \end{table}%

The smaller-budget experiments retain comparatively
competitive BVV configurations.

At the larger budgets, Frequency GPT2 achieves
lower interpolated validation BPB among these
four configurations.

The relative ordering between Tri and unrestricted
Frequency Free also depends on whether comparison
is performed at equal raw-text exposure or at
the retrospectively matched estimated computation.

For example, the Series C interpolated validation
values are 1.33214 for Tri and 1.32796 for
Frequency Free, whereas Tri achieves lower final
primary-test BPB at equal raw-text exposure.

The two measurements use different endpoints and
evaluation subsets and should not be interpreted
as directly interchangeable.

Because the original learning-rate schedules
are normalized by optimizer steps rather than
estimated FLOPs, this retrospective analysis
is not equivalent to prospective compute-matched
training.

Absolute throughput additionally depends on
microbatch size, padding, memory movement,
and GPU utilization.

% ============================================================
% 21. Uncertainty and replication
% ============================================================

\section{Uncertainty and Replication}
\label{sec:uncertainty}

The neural campaign uses three paired training
seeds per configuration.

The document-level analysis contains
\BootstrapComparisons{} paired bootstrap
comparisons across evaluated configurations
and domains.

    \begin{table}[!htbp]
        \centering
        \footnotesize
        \caption{Selected paired Wikipedia test bootstrap
contrasts for BVV Tri minus the indicated
frequency-trained reference. Negative values
favor Tri. Intervals are conditional on the
trained instances and are not adjusted for
multiple comparisons.}
        \label{tab:bootstrap-main}
        \begin{adjustbox}{max width=\linewidth}
            \begin{tabular}{@{}llrrr@{}}
\toprule
\textbf{Series} & \textbf{Reference} & \textbf{Difference} & \textbf{Lower} & \textbf{Upper} \\
\midrule
A & Frequency Free & -0.280613 & -0.285979 & -0.275857 \\
A & Frequency GPT2 & -0.031832 & -0.034084 & -0.029541 \\
B & Frequency Free & -0.318743 & -0.324470 & -0.313666 \\
B & Frequency GPT2 & -0.043975 & -0.046409 & -0.041433 \\
C & Frequency Free & -0.017355 & -0.019356 & -0.015387 \\
C & Frequency GPT2 & +0.024728 & +0.023265 & +0.026246 \\
D & Frequency Free & -0.022113 & -0.023918 & -0.020292 \\
D & Frequency GPT2 & +0.019134 & +0.017713 & +0.020631 \\
E & Frequency Free & -0.023459 & -0.025046 & -0.021812 \\
E & Frequency GPT2 & +0.008936 & +0.007715 & +0.010243 \\
\bottomrule
\end{tabular}

        \end{adjustbox}
    \end{table}%

\ResearchFigure{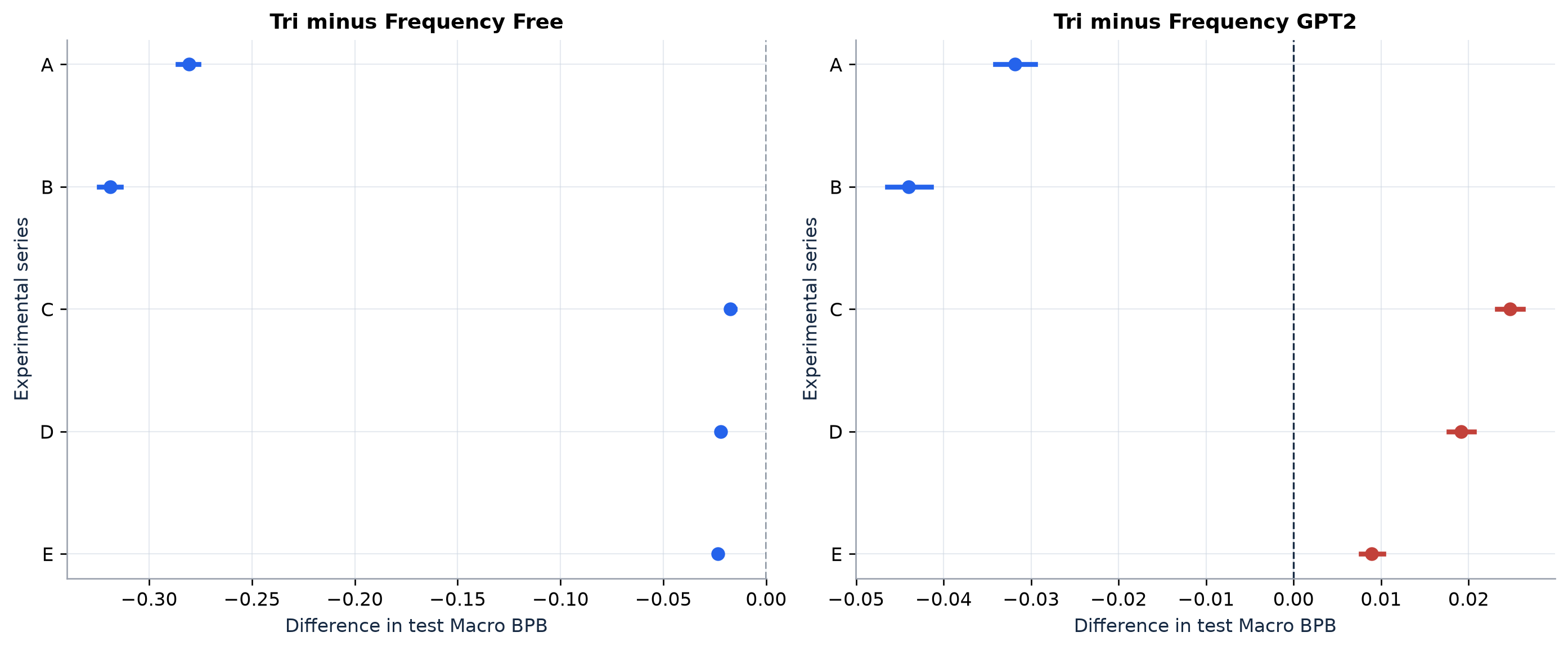}
{Paired stratified document-bootstrap intervals
for neural test BPB differences. Negative
differences favor Tri. The intervals describe
document-sampling variability conditional on
the evaluated trained models.}
{bootstrap}

For Tri versus Frequency GPT2, the estimated
difference changes from $-0.031832$ BPB in
Series A to $+0.024728$ BPB in Series C.

For the Small architecture, the corresponding
change is from $-0.043975$ in Series B to
$+0.019134$ in Series D.

The observed direction is consistent across
the three individual neural seeds within each
of these four series.

The differences reported in the bootstrap table
are computed from the underlying experimental
records.

They may differ in the last decimal place from
subtractions of rounded means in other tables.

\subsection{Interpreting the intervals}

Three distinct sources of variability are
relevant to the experiments:

\begin{enumerate}

\item sampling evaluation documents;

\item changing neural initialization and
training order;

\item changing the tokenizer construction
procedure or its randomization.

\end{enumerate}

The paired bootstrap addresses the first source,
conditional on the trained instances.

The sample standard deviations reported with
the complete neural results characterize the
limited observed variation across the three
training seeds.

Most tokenizer constructions are deterministic
under fixed source artifacts and implementation
settings.

The shuffled-rank experiment, however, evaluates
one particular tokenizer permutation.

Consequently, the number of neural runs should
not be interpreted as the number of independent
tokenizer-construction replications.

\subsection{Additional hardware observation}

A separate preliminary replication on an NVIDIA
RTX 4060 Laptop GPU produced a similar ordering
for the four initial configurations.

This observation is treated as a supplementary
implementation check rather than as a separately
powered statistical replication.

Exact numerical equality across GPU architectures,
software versions, and numerical kernels is
not assumed.

% ============================================================
% 22. Discussion
% ============================================================

\section{Discussion}
\label{sec:discussion}

\subsection{What is retained in published tokenizers?}

Published tokenizer artifacts contain several
forms of reusable information.

Vocabulary membership records explicitly
represented sequences.

Relative merge positions provide ordinal evidence
about previous construction decisions.

Cross-source agreement identifies sequences
retained under multiple vocabulary designs.

The synthesis experiments demonstrate that these
signals can support executable tokenizer construction
without estimating new pair frequencies.

The observed effectiveness of Dynamic additionally
suggests that published vocabulary structure has
practical utility even without explicit script
allocation.

The rank controls indicate that the assignment of
rank evidence matters for intrinsic compression.

However, the support-only comparison demonstrates
that rank-based compression improvements are not
automatically neural prediction improvements.

The source tokenizers themselves embody historical
data and engineering choices.

Corpus-free synthesis should therefore be understood
as structural reuse rather than learning a tokenizer
in the absence of any prior corpus information.

\subsection{Structural and operational reachability}

The aggregation experiments distinguish four
properties of a candidate:

\begin{enumerate}

\item membership in a canonical byte inventory;

\item existence of a binary construction tree;

\item isolated operational construction under
a particular merge ordering and boundary policy;

\item actual emission on a specified corpus.

\end{enumerate}

None of the first three properties alone determines
the empirical frequency or predictive utility
of the candidate.

UTF-8 helper construction addresses the second
property.

Event-driven scheduling and replay-based insertion
address the third under the specified construction
semantics.

Corpus evaluation addresses the fourth.

The boundary experiments further show that
isolated operational behavior can change even when
the serialized vocabulary and merge rules remain
unchanged.

\subsection{Compression is not a complete learning objective}

The results distinguish several properties that
are frequently conflated in tokenizer evaluation:

\begin{enumerate}

\item the number of identifiers required to
represent a text;

\item the number of bits required by a specified
identifier coding scheme;

\item vocabulary utilization and target-frequency
distribution;

\item predictability of the canonical identifier
sequences under a trained model;

\item computational work required to process
those sequences.

\end{enumerate}

These properties are mathematically related,
but they do not induce a common empirical ranking.

The giant-vocabulary experiments illustrate that
a representation can reduce token count while
increasing fixed-width identifier storage.

The zero-order and neural experiments demonstrate
that a representation with lower held-out unigram
BPB can nevertheless have higher contextual
neural BPB.

The same-vocabulary segmentation experiments
show that exact minimum-token segmentation does
not consistently minimize neural prediction cost.

These observations are consistent with the
factorization in Equation~\ref{eq:bpb-factorization}.

Fewer prediction targets can be beneficial,
but their average predictive difficulty also
matters.

\subsection{Why might the ranking change?}

Unrestricted frequency-trained BPE achieves
particularly high in-domain BPT and strong
zero-order predictive performance.

Its disadvantage during small-budget neural
training is consistent with several possible
mechanisms:

\begin{itemize}

\item more demanding prediction of joint
lexical surfaces;

\item fewer positive training targets per
unit of raw text;

\item differences in the distribution of
reusable subword structure;

\item different exposure frequencies of
individual vocabulary entries;

\item differences in gradient and optimization
dynamics;

\item differences in computational work under
equal raw-text consumption.

\end{itemize}

These mechanisms are plausible interpretations,
not independently identified causal effects.

The runtime boundary experiments provide
additional evidence that unrestricted BVV and
unrestricted frequency training should not be
treated as equivalent construction procedures.

BVV inherits a candidate inventory constrained
by previously published tokenizer designs.

Removing explicit runtime boundaries therefore
does not necessarily reproduce the multiword
and punctuation-crossing behavior of a frequency
tokenizer trained without those boundaries.

The matched GPT2-policy comparison further shows
that the observed training-budget-dependent
reversal is not solely an artifact of different
runtime boundary policies.

\subsection{When is corpus-free synthesis useful?}

At the larger evaluated neural training budgets,
conventional frequency-trained GPT2-style BPE
provides a strong combination of in-domain
representation efficiency and neural prediction.

BVV nevertheless provides an alternative when:

\begin{itemize}

\item additional tokenizer-frequency estimation
is undesirable;

\item a representative multilingual tokenizer
training corpus is unavailable;

\item broad inherited vocabulary coverage is
a design objective;

\item controlled nested vocabulary construction
is required;

\item the researcher wishes to investigate
structural information encoded in published
tokenizers.

\end{itemize}

These are potential use cases rather than
guarantees of deployment superiority.

The measured benefits depend on the target
language mixture, available training data,
architecture, and representation objective.

\subsection{Vocabulary allocation as architecture design}

Vocabulary capacity changes both the input
representation and the neural architecture.

With tied embeddings, an increase in vocabulary
size allocates additional parameters to a matrix
whose rows also serve as output classes.

The same increase does not expand Transformer
depth, attention head count, or feed-forward
capacity.

Our fixed-backbone experiments demonstrate that
increasing the number of vocabulary parameters
can coincide with worse prediction despite
improved intrinsic compression.

The increasing proportion of rare targets provides
one possible contributing mechanism.

Nevertheless, utilization alone is insufficient
to determine the observed ordering.

A complete language-model design should therefore
consider vocabulary allocation, sequence length,
training distribution, output cost, and predictive
performance jointly.

\subsection{Engineering implications}

The protocol extension distinguishes lexical
vocabulary construction from application-level
identifier allocation.

Ordinary vocabulary entries determine which
byte sequences can be represented by lexical
identifiers.

The control protocol defines a separate interface
for sequence organization and future model
training.

The empirical preservation of complete ordinary
identifier sequences across evaluated BPE
configurations indicates that these two concerns
can be separated under the specified encoding
modes.

However, validation of a tokenizer implementation
does not certify a complete language-model
deployment.

Model integration additionally requires explicit
handling of identifier capacity, control symbols,
input boundaries, model configuration, and
training conventions.

% ============================================================
% 23. Limitations
% ============================================================

\section{Limitations and Ethical Considerations}
\label{sec:limitations}

\paragraph{Training scale.}

The neural experiments cover models from
approximately 23 million to 110 million parameters.

They are controlled early language-modeling
experiments rather than large-scale production
pretraining.

The results do not establish optimal vocabulary
sizes for billion-parameter models.

\paragraph{Training distribution.}

All neural training data originate from three
Wikipedia language editions.

Wikisource provides an additional evaluation
collection but does not establish comprehensive
cross-domain generalization.

The reported experiments do not cover conversational
training, source code, mathematical corpora, or
a representative mixture of production data.

\paragraph{Language selection.}

The forty-three evaluated Wikipedia editions
are not a statistically representative sample
of all languages.

The additional forty editions are evaluated
only at the tokenizer level.

Intrinsic XL40 efficiency does not establish
neural multilingual transfer.

\paragraph{Source dependence.}

Source tokenizer families may share historical
ancestry, training data, or construction rules.

Their support counts should not be interpreted
as statistically independent votes.

A controlled single-source synthesis study
would further clarify the contribution of
cross-source aggregation.

\paragraph{Source runtime reconstruction.}

Some original tokenizers were reconstructed
from published configuration and vocabulary
artifacts rather than executed through complete
official deployment systems.

Equivalence to every official runtime and
application-specific interface was not
independently established.

\paragraph{Rank interpretation.}

Serialized ranks are ordinal proxy signals.

They do not recover the original pair-frequency
distributions or provide calibrated estimates
of the future utility of a vocabulary entry.

The shuffled-rank control evaluates one fixed
permutation rather than a distribution over
independently constructed randomized tokenizers.

\paragraph{Development and test reuse.}

Validation results influenced algorithm design.

Several additional analyses were developed after
inspection of the original test results.

The giant-vocabulary, protocol-regression,
boundary, and neural experiments therefore reuse
parts of the original evaluation program.

Fresh Wikipedia provides additional canonical
documents from the same snapshot rather than
an independent data source.

The complete experimental campaign is not
claimed to be a preregistered confirmatory study.

\paragraph{Frequency baseline scope.}

The frequency tokenizers use a fixed approximately
96 MiB training collection and a specific
implementation, minimum frequency, and maximum
configured token length.

They were not retrained on every larger neural
training budget.

The study does not exhaust conventional frequency
training methods, corpus mixtures, alternative
pre-tokenizers, or probabilistic Unigram
construction.

\paragraph{Construction objectives.}

BVV-ASM employs heuristic ordinal priorities
and a greedy executable construction procedure.

It does not solve a globally optimal vocabulary
selection or BPE merge-ordering problem.

The measured executable vocabulary ratio is
specific to the evaluated construction policy.

\paragraph{Training and compute matching.}

Raw-text exposure and fragment layouts are matched
within the specified conditions.

Token counts, estimated computational work,
padding, and processing times differ.

Vocabulary scaling additionally changes total
model parameter count.

Retrospective FLOP interpolation is not equivalent
to prospectively compute-matched optimization.

\paragraph{Optimization.}

A common optimizer and learning-rate schedule
is used across configurations.

Tokenizer-specific hyperparameter tuning could
alter the observed ordering.

The neural objective is normalized by raw batch
bytes rather than positive target-token count.

The microbatch size differs between some series,
including the combined D/F vocabulary-scaling
comparison.

\paragraph{Statistical uncertainty.}

Three training seeds provide limited information
about neural initialization and optimization
variability.

The document-bootstrap intervals are conditional
on the evaluated trained instances and are not
simultaneous confidence intervals.

The reported number of model runs should not
be interpreted as an equal number of statistically
independent construction experiments.

\paragraph{Canonical sequence likelihood.}

The reported BPB characterizes deterministic
canonical token sequences rather than fully
marginalized byte-string probabilities.

The use of independently encoded short fragments
prevents direct conclusions about full-document
streaming, long-context training, and packed
document pretraining.

\paragraph{Engineering qualification.}

The validation results concern the specified
artifact revisions, software environments,
execution modes, and evaluated inputs.

They do not constitute exhaustive verification
of every Unicode input, runtime version, concurrency
pattern, or sustained production workload.

Additional deployment-specific qualification
may require memory profiling, load testing,
cross-version compatibility checks, and
application-specific input validation.

\paragraph{Protocol compatibility.}

Registration of conversation roles, reasoning
markers, tool placeholders, or multimodal
identifiers does not establish learned behavior
associated with these symbols.

The reported neural models use BOS and padding
conventions but are not evaluated as complete
protocol-aware conversational models.

The synthesized identifiers are not directly
interchangeable with the embedding matrices of
existing pretrained models.

\paragraph{Downstream capabilities.}

The neural study evaluates causal language-model
prediction, not instruction following, reasoning,
factual accuracy, mathematical competence,
or programming ability.

Lower BPB does not independently establish
superiority on downstream tasks.

\paragraph{Language equity.}

Explicit vocabulary specialization can increase
representation costs for other writing systems.

Language-level measurements should accompany
aggregate multilingual scores when selecting a
tokenizer for deployment.

\paragraph{Licensing and redistribution.}

Public availability of a source artifact does
not automatically imply unrestricted redistribution
of derived vocabulary inventories.

Applicable source-specific licensing and
attribution requirements must be assessed before
public distribution.

% ============================================================
% 24. Conclusion
% ============================================================

\section{Conclusion}
\label{sec:conclusion}

We investigated the reuse of published tokenizer
structure for constructing executable multilingual
byte-level BPE tokenizers without additional
corpus-frequency estimation.

The examined nineteen tokenizer artifacts represent
thirteen distinct canonical byte vocabularies
containing a combined union of 591,902 sequences.

We quantified structural reachability failures
introduced by heterogeneous vocabulary aggregation
and evaluated deterministic UTF-8 prerequisite
recovery.

The proposed BVV-ASM construction procedure
combines cross-tokenizer rank evidence,
event-driven dependency scheduling, and optional
script-conditioned vocabulary allocation.

The principal specialized configuration achieves
4.678 Macro BPT on Russian, English, and Chinese
Wikipedia documents, compared with 4.505 for
the strongest source tokenizer in the original
comparison panel.

Relative to unbalanced synthesis, specialization
reduces normalized target-language token cost
by approximately 7.95\% while increasing it by
2.08\% across forty additional language editions.

A subsequent unrestricted-budget construction
realizes 581,816 of 585,741 structurally admissible
byte sequences as an executable conventional
BPE tokenizer.

Its primary token count exceeds the exact
same-vocabulary minimum by approximately 1.20\%.

We additionally establish a common 256-position
control interface and evaluate seventeen
protocol-enabled artifacts.

Across sixteen BPE configurations, the ordinary
encoding interface reproduces the complete
parent identifier sequences in all 158,704
paired document-level comparisons.

Controlled frequency-trained baselines demonstrate
that direct adaptation to the target corpus can
produce substantially shorter in-domain
representations.

However, the \TotalRuns{} neural training runs
show that the intrinsic compression ranking
does not consistently predict neural BPB.

At approximately 96 MiB of training data,
BVV Tri outperforms the examined unrestricted
and GPT2-style frequency-trained 32K baselines
on the primary neural test for both Mini and
Small Transformer backbones.

Increasing the neural training budget to
approximately 768 MiB reverses the relative
ordering between Tri and frequency-trained
GPT2-style BPE.

The reversal persists when comparing configurations
with matched GPT2-style runtime boundary policies.

Increasing vocabulary capacity at fixed Transformer
backbone size improves intrinsic compression while
frequently degrading neural predictive performance.

Exact minimum-token segmentation likewise does
not consistently improve neural BPB over alternative
segmentations of the same vocabulary.

Together, the experiments demonstrate that
vocabulary construction, structural reachability,
sequence length, identifier storage, neural
predictability, and computational cost are
related but distinct objectives.

Tokenizer design should therefore be evaluated
as a component of neural architecture and training
design rather than through token count alone.

Future work should investigate prospectively
compute-matched training, independent tokenizer
construction seeds, controlled single-source
synthesis, larger model scales, longer contexts,
broader training distributions, and downstream
linguistic and reasoning benchmarks.

% ============================================================
% Data and code availability
% ============================================================

\section*{Data and Code Availability}

\phantomsection
\addcontentsline{toc}{section}{Data and Code Availability}

The experimental implementation is organized
into tokenizer construction, independent artifact
validation, neural experimentation, and analysis
components.

\paragraph{Tokenizer construction and validation.}

\begin{itemize}

\item \texttt{tok\_loader.py}:
acquisition, integrity verification, and
canonicalization of published tokenizer artifacts;

\item \texttt{tok\_analyzer.py}:
vocabulary analysis, candidate-pool construction,
UTF-8 prerequisite recovery, BVV-ASM synthesis,
protocol construction, and multilingual intrinsic
evaluation;

\item \texttt{bvv\_oracle.py}:
materialized dictionary segmentation, exact
dynamic programming, and alternative segmentation
policies;

\item \texttt{tok\_test.py}:
structural, functional, protocol, and regression
validation.

\end{itemize}

\paragraph{Neural experimentation and analysis.}

\begin{itemize}

\item \texttt{bvv\_ablations.py}:
frequency-trained baselines, boundary
interventions, and Transformer definitions;

\item \texttt{bvv\_ablations\_ext.py}:
frozen corpus preparation, neural training,
and evaluation;

\item \texttt{bvv\_hgx.py}:
multi-GPU experimental orchestration and
statistical aggregation;

\item \texttt{bvv\_final\_figures.py}:
generation of neural experimental figures,
summary tables, and campaign-level manuscript
macros.

\end{itemize}

The principal experimental records include
source revisions, tokenizer fingerprints,
candidate-pool identities, corpus manifests,
training configurations, individual training
metrics, learning curves, and per-document
negative log-likelihood arrays.

The original Wikipedia collections are derived
from the November 2023 Wikimedia Wikipedia
dataset \citep{wikimedia2023}.

The additional cross-domain evaluation sample
was obtained from the Russian, English, and
Chinese editions of Wikisource.

The designated project namespace for research
artifact distribution is

\begin{center}
\url{https://huggingface.co/Bochkov}.
\end{center}

The original tokenizer release collection
comprises nine ordinary tokenizer artifacts
and seventeen protocol-enabled variants.

These include related vocabulary prefixes and
protocol extensions and should not be interpreted
as twenty-six independently trained tokenizers.

The neural campaign inventory is a separate
collection of experimental conditions containing
twenty-three serialized BPE artifacts and three
additional same-vocabulary segmentation policies.

The two inventories overlap but are not identical.

Source tokenizer repositories and selected
artifact revisions are documented in
Appendix~\ref{app:sources}.

Construction algorithms and reproduction commands
are provided in
Appendices~\ref{app:algorithm} and
\ref{app:reproducibility}.

Protocol-enabled configurations and engineering
validation details are documented in
Appendix~\ref{app:protocol}.

Complete neural results are provided in
Appendix~\ref{app:neural}.

Exact artifact-level reproduction requires
matching implementation revisions, source
artifacts, configuration records, corpus manifests,
and software environments.

Public redistribution of source-derived
vocabularies and corpus material remains subject
to applicable source licensing and attribution
requirements.

% ============================================================
% References
% ============================================================

\FloatBarrier
\clearpage

\phantomsection
\addcontentsline{toc}{section}{References}

\bibliographystyle{unsrtnat}
\bibliography{main}

% ============================================================
% Supplementary materials
% ============================================================

\clearpage
\appendix

\section*{Supplementary Materials}

\phantomsection
\addcontentsline{toc}{section}{Supplementary Materials}

\noindent
\textbf{BVV-TKN: Corpus-Free Synthesis of Specialized
Multilingual BPE Tokenizers}

\medskip

\noindent
The following appendices provide additional
experimental results, source inventories,
implementation details, artifact specifications,
and reproducibility information.

\bigskip

% ============================================================
% Appendix A
% ============================================================

\section{Source Tokenizer Inventory}
\label{app:sources}

\subsection{Published repositories}

The source collection consists of nineteen
tokenizer-bearing language model checkpoints.

Nominal source-model parameter counts are
provided for context only.

No source-model neural parameters are required
by the construction procedure.

\begin{BVVTable}
{Published tokenizer-bearing checkpoints examined
during artifact collection. Nominal parameter
counts are contextual metadata.}
{repositories}

\begin{tabular}{@{}lr@{}}
\toprule
Repository & Nominal parameters \\
\midrule

\texttt{moonshotai/Kimi-K3.1-Pro}
\citep{artifactkimik31pro} & 2.8T \\

\texttt{moonshotai/Kimi-K2-Instruct}
\citep{artifactkimik2} & 1T \\

\texttt{moonshotai/Kimi-K2.6}
\citep{artifactkimik26} & 1T \\

\texttt{deepseek-ai/DeepSeek-V4-Pro}
\citep{artifactdeepseekv4pro} & 1.6T \\

\texttt{meituan-longcat/LongCat-2.5}
\citep{artifactlongcat25} & 1.6T \\

\texttt{meituan-longcat/LongCat-2.0}
\citep{artifactlongcat20} & 1.6T \\

\texttt{Amazon-FMR/Ergo}
\citep{artifactamazonergo} & 1.1T \\

\texttt{mistralai/Mistral-Large-4-1T-A52B}
\citep{artifactmistrallarge4} & $\sim$1T \\

\texttt{XiaomiMiMo/MiMo-V2.6-Pro-RL}
\citep{artifactmimov26pro} & 1.02T \\

\texttt{inclusionAI/Ring-2.6-1T}
\citep{artifactring261t} & 1T \\

\texttt{inclusionAI/Ling-2.6-1T}
\citep{artifactling261t} & 1T \\

\texttt{inclusionAI/Ring-1T}
\citep{artifactring1t} & 1T \\

\texttt{zai-org/GLM-5.4}
\citep{artifactglm54} & $\sim$754B \\

\texttt{nvidia/NVIDIA-Nemotron-3-Ultra-550B-A55B-BF16}
\citep{artifactnemotronultra} & 550B \\

\texttt{MiniMaxAI/MiniMax-M3.1-Flash}
\citep{artifactminimaxm31} & 428B \\

\texttt{Qwen/Qwen3.5-397B-A17B}
\citep{artifactqwen35397b} & 397B \\

\texttt{Qwen/Qwen4-35B-A3B}
\citep{artifactqwen435b} & 35B nominal \\

\texttt{openai/gpt-oss-120b}
\citep{artifactgptoss120b} & 117B \\

\texttt{google/gemma-4-31B-it}
\citep{artifactgemma431b} & $\sim$31B \\

\bottomrule
\end{tabular}

\end{BVVTable}

\subsection{Representative revisions and rank evidence}

\begin{BVVTable}
{Representative source revisions used for
the full-union construction. Rank evidence
counts eligible multibyte candidate surfaces.}
{source-revisions}

\begin{tabular}{@{}llr@{}}
\toprule
Representative & Commit prefix & Rank evidence \\
\midrule
Kimi K3.1 & \texttt{c51ef0766d2c} & 163,328 \\
DeepSeek V4 & \texttt{b5968e9190ef} & 127,741 \\
LongCat 2.5 & \texttt{60032d966e63} & 163,360 \\
Amazon Ergo & \texttt{6c3135eb42c8} & 250,899 \\
Mistral Large 4 & \texttt{6c0166e17ab8} & 203,544 \\
MiMo & \texttt{c8cea722e6b0} & 151,387 \\
Ring & \texttt{2314abdf9e38} & 156,635 \\
GLM & \texttt{e123c583d8ce} & 154,564 \\
Nemotron & \texttt{77df655d5e9f} & 129,816 \\
MiniMax & \texttt{ce7f4df87d2e} & 199,744 \\
Qwen4 & \texttt{c93e56b88723} & 247,784 \\
GPT-OSS & \texttt{b5c939de8f75} & 199,742 \\
Gemma & \texttt{842da3794eaa} & 236,339 \\
\bottomrule
\end{tabular}

\end{BVVTable}

Source revisions are abbreviated here for
readability.

The corresponding bibliography entries identify
the recorded source repositories and revisions.

A total of 581,067 distinct candidate surfaces
received at least one usable rank observation
in the full-union construction.

This number differs from the final executable
vocabulary size because structural prerequisites,
candidates without rank observations,
single-byte entries, and blocked candidates are
handled separately.

% ============================================================
% Appendix B
% ============================================================

\section{Representation-Specific Diagnostics}
\label{app:diagnostics}

\subsection{ByteLevel mapping}

Let $g$ denote the reversible mapping from byte
values to the serialization alphabet used by
ByteLevel BPE.

For a serialized piece consisting of symbols
$c_1,\ldots,c_m$, canonical bytes are recovered
as

\begin{equation}
\phi(t)=
g^{-1}(c_1)\Vert\cdots\Vert g^{-1}(c_m).
\end{equation}

This procedure differs from UTF-8 encoding of
the serialized vocabulary string.

The initial alphabet contains all 256 possible
byte values.

\subsection{ByteFallback aliases}

The examined Amazon and Gemma artifacts contain
distinct lexical entries that map to identical
canonical bytes.

\begin{BVVTable}
{Canonicalization diagnostics for the two
examined byte-fallback representations.}
{fallback-aliases}

\begin{tabular}{@{}lrr@{}}
\toprule
Property & Amazon & Gemma \\
\midrule
Base entries & 262,144 & 262,144 \\
Registered specials & 105 & 24 \\
Analyzed entries & 262,039 & 262,120 \\
Unique canonical bytes & 261,935 & 262,010 \\
Additional representations & 104 & 110 \\
Invalid single-byte UTF-8 & 128 & 128 \\
Invalid multibyte UTF-8 & 0 & 0 \\
\bottomrule
\end{tabular}

\end{BVVTable}

The duplicate diagnostic identified hexadecimal
fallback representations and corresponding
lexical representations.

For example, a character surface representing
the ASCII letter A may coexist with an explicit
hexadecimal fallback entry for the same byte.

These entries may have different original
identifiers and operational roles.

They are collapsed only for canonical set
operations.

\subsection{Unicode normalization}

The diagnostic suite distinguishes visual
similarity, canonical Unicode equivalence,
and byte-identical reconstruction.

For instance, U+0451 and the sequence
U+0435 U+0308 are canonically equivalent but
have different byte representations.

The examined Qwen3.5 tokenizer normalizes this
example, whereas the investigated Qwen4 ordinary
implementation preserves its original
representation.

This occurs despite identical examined
base-vocabulary mappings.

The synthesized ordinary tokenizers perform
no Unicode normalization.

\subsection{Whole-piece lookup}

The following original Qwen vocabulary entries
were examined after structural reachability
analysis.

\begin{BVVTable}
{Selected isolated Qwen vocabulary diagnostics.
The final columns give emitted token counts.}
{qwen-isolated}

\begin{tabular}{@{}rrrr@{}}
\toprule
Token ID & Bytes & Qwen3.5 isolated & Qwen4 isolated \\
\midrule
168665 & 42 & 3 & 1 \\
238468 & 45 & 4 & 1 \\
107517 & 30 & 3 & 1 \\
138563 & 45 & 4 & 1 \\
\bottomrule
\end{tabular}

\end{BVVTable}

These four entries comprise two related Thai
strings and two related Chinese strings.

The first and third entries have no immediate
binary decomposition in the examined base
vocabulary representation.

The second and fourth exhibit potential
decompositions involving the shorter unreachable
entries.

In the Qwen4 runtime, the isolated strings encode
to their own vocabulary identifiers.

When a neighboring character changes the
pre-tokenization boundary, the corresponding
single-token behavior can disappear.

The observations are consistent with whole-piece
vocabulary lookup preceding ordinary byte-level
merging.

They reinforce the distinction between binary
merge reachability and operational token
occurrence.

% ============================================================
% Appendix C
% ============================================================

\section{Vocabulary Set Analysis}
\label{app:sets}

\subsection{Exact source support}

For $n$ canonical source vocabularies, define
the exact-support histogram

\begin{equation}
H(k)=|C_k|-|C_{k+1}|,
\end{equation}

with $C_{n+1}=\varnothing$.

\begin{BVVTable}
{Number of canonical byte sequences occurring
in exactly the indicated number of source
representatives.}
{exact-support}

\begin{tabular}{@{}rr@{}}
\toprule
Support & Entries \\
\midrule
1 & 224,518 \\
2 & 82,448 \\
3 & 51,232 \\
4 & 39,641 \\
5 & 28,511 \\
6 & 25,887 \\
7 & 22,568 \\
8 & 20,183 \\
9 & 16,120 \\
10 & 15,890 \\
11 & 14,786 \\
12 & 12,713 \\
13 & 37,405 \\
\bottomrule
\end{tabular}

\end{BVVTable}

Two consistency identities hold:

\begin{align}
\sum_{k=1}^{13}H(k)&=591902,\\
\sum_{k=1}^{13}kH(k)&=2424438.
\end{align}

The second identity counts all vocabulary
memberships, including sequences present in
multiple families.

\subsection{Directional containment}

\begin{BVVTable}
{Selected directional containment measurements
between canonical source vocabularies.}
{containment}

\begin{tabular}{@{}llr@{}}
\toprule
Source & Destination & Containment \\
\midrule
GLM & Qwen & 92.39\% \\
MiMo & Qwen & 86.77\% \\
DeepSeek & Qwen & 84.98\% \\
MiMo & GLM & 82.49\% \\
DeepSeek & MiniMax & 82.23\% \\
Nemotron & Amazon & 79.86\% \\
Ring & Qwen & 79.75\% \\
LongCat & Qwen & 79.18\% \\
\bottomrule
\end{tabular}

\end{BVVTable}

Containment characterizes shared canonical
content, not equivalence of complete tokenizer
implementations.

\subsection{Exact alliance decomposition}

The selected three-source alliance consists of
Amazon Ergo, Qwen4, and Gemma.

\begin{BVVTable}
{Exact decomposition of the three-source
Alliance union.}
{alliance-regions}

\begin{tabular}{@{}lr@{}}
\toprule
Region & Entries \\
\midrule
Amazon only & 51,221 \\
Qwen only & 86,845 \\
Gemma only & 64,310 \\
Amazon and Qwen only & 21,447 \\
Amazon and Gemma only & 57,948 \\
Qwen and Gemma only & 8,433 \\
All three & 131,319 \\
\midrule
Union & 421,523 \\
\bottomrule
\end{tabular}

\end{BVVTable}

The majority-supported inventory contains

\begin{equation}
131319+21447+57948+8433=219147
\end{equation}

canonical entries.

\subsection{Script retention}

For descriptive script indicator $c$, define

\begin{equation}
R_c(k)=
\frac{|C_k\cap S_c|}
{|C_1\cap S_c|}.
\end{equation}

The unanimous-support retention rates differ
substantially across the examined writing systems.

These indicators are descriptive and can overlap
for mixed-script entries.

They are distinct from the mutually exclusive
categories used by the construction scheduler.

% ============================================================
% Appendix D
% ============================================================

\section{Structural Reconstruction Details}
\label{app:structural}

\subsection{Length-ordered reachability}

\begin{Verbatim}
Input: Candidate inventory C

R = all 256 individual bytes

for t in C ordered by increasing byte length:

    if length(t) <= 1:
        continue

    for each nonempty binary split t = u || v:

        if u in R and v in R:
            add t to R
            break

return R
\end{Verbatim}

Correctness follows from
Proposition~\ref{prop:structural}.

Because every nonempty child is strictly shorter
than its parent, construction dependencies form
an acyclic relation when ordered by byte length.

\subsection{UTF-8 helper generation}

\begin{Verbatim}
Input: Candidate inventory C

H = empty set
Characters = empty set

for t in C:

    if t is independently valid UTF-8:
        add all decoded characters to Characters

for c in Characters:

    b = UTF8(c)

    for length from 2 to length(b):

        p = prefix(b, length)

        if p not in C:
            add p to H

return H
\end{Verbatim}

The procedure completes a left-prefix construction
path for individual characters.

It does not guarantee the existence of every
intermediate lexical construction required for
longer strings.

\subsection{Helper recovery efficiency}

The descriptive recovery efficiency is

\begin{equation}
E_H=
\frac{
|R(C\cup H)\cap C|-|R(C)\cap C|
}{
|H|
}.
\end{equation}

\begin{BVVTable}
{Additional reachable original entries per
introduced helper.}
{helper-efficiency}

\begin{tabular}{@{}lrrr@{}}
\toprule
Candidate pool & Additional reachable & Helpers & Efficiency \\
\midrule
Core & 2,593 & 416 & 6.23 \\
Consensus 12 & 4,710 & 477 & 9.87 \\
Consensus 11 & 130 & 107 & 1.21 \\
Consensus 7 & 46 & 148 & 0.31 \\
Union & 763 & 142 & 5.37 \\
Alliance Strict & 24,618 & 560 & 43.96 \\
Alliance & 51,838 & 638 & 81.25 \\
Alliance Union & 4,293 & 384 & 11.18 \\
\bottomrule
\end{tabular}

\end{BVVTable}

High helper efficiency indicates structural
reuse.

It does not directly measure the frequency
or compression utility of recovered candidates.

\subsection{Unreachable entries}

Following UTF-8 prerequisite recovery,
the original complete union contains 6,303
structurally unreachable entries.

\begin{BVVTable}
{Heuristic classification of structurally
unreachable original union entries after
UTF-8 recovery.}
{unreachable}

\begin{tabular}{@{}lr@{}}
\toprule
Heuristic category & Count \\
\midrule
Reserved-like & 6,227 \\
Tag-like & 69 \\
Other Unicode & 4 \\
Angle-bracket & 1 \\
Bracket control-like & 1 \\
Square-bracket & 1 \\
\midrule
Total & 6,303 \\
\bottomrule
\end{tabular}

\end{BVVTable}

The final construction pipeline explicitly
filters 6,251 entries and removes another
52 through structural filtering.

The classification is heuristic and does not
establish that the corresponding source
identifiers are never operationally used.

% ============================================================
% Appendix E
% ============================================================

\section{Executable Construction Details}
\label{app:algorithm}

\subsection{Source rank projection}

\begin{Verbatim}
Input:
    Source tokenizer T
    Admissible candidate inventory C

if explicit pair merges are available:

    for each merge in source order:

        recover the canonical result surface
        retain its earliest available rank

else if byte-sequence ranks are available:

    recover the ordinary byte rank
    remove special-token offset if applicable

normalize rank by source rank-space size
retain evidence for admissible non-byte candidates

return rank evidence
\end{Verbatim}

\subsection{Reference ordered replay}

\begin{Verbatim}
Input:
    Candidate byte string t
    Current merge table M

pieces = individual bytes of t

while any merge is applicable:

    select the applicable pair with earliest rank

    replace its non-overlapping occurrences
    from left to right

return pieces
\end{Verbatim}

For the synthesized append-only construction,
each newly accepted surface receives one incoming
merge and a fresh identifier.

This property is relevant to the isolated
insertion and prefix-monotonicity arguments.

General source tokenizers can contain additional
execution mechanisms not represented by this
reference replay.

\subsection{Subscription indices}

The event scheduler maintains complementary
indices of the form

\begin{Verbatim}
waiting_for[dependency] -> waiting candidates

subscriptions[candidate] -> current dependencies
\end{Verbatim}

A candidate with more than two current components
is suspended until a potential adjacent dependency
becomes available.

On reactivation, obsolete subscriptions are
removed.

Blocked candidates are classified relative
to the current ordering and admissible inventory.

The implementation does not introduce several
incoming rules producing the same previously
admitted byte sequence.

\subsection{Construction parameters}

\begin{BVVTable}
{Principal original synthesis settings.}
{construction-settings}

\begin{tabular}{@{}ll@{}}
\toprule
Parameter & Value \\
\midrule
Primary candidate pool & TriLingua \\
Source representatives & 13 \\
Candidate entries & 585,741 \\
Projected complete capacity & 131,072 \\
Reserved capacity & 256 \\
Ordinary entries & 130,816 \\
Ordered merges & 130,560 \\
Support exponent & 0.5 \\
Rank scaling & 10 \\
Balanced rank mixing & 0.8 \\
Inheritance decay & 0.90 \\
Consensus boost & 2.0 \\
Anchor minimum votes & 7 \\
Normalization & Identity \\
Automatic prefix space & Disabled \\
Original regex splitting & Disabled \\
Original ordinary registered specials & 0 \\
\bottomrule
\end{tabular}

\end{BVVTable}

\begin{BVVTable}
{Structural configuration differences in the
original synthesis experiments. Backbone
additionally uses a majority-support boost.}
{configuration-differences}

\begin{tabular}{@{}lccccc@{}}
\toprule
Configuration & Dynamic & Quotas & Local ranks & Anchors & Inheritance \\
\midrule
Static-v1 & No & No & No & No & No \\
Dynamic & Yes & No & No & No & No \\
Anchors & Yes & No & No & Yes & No \\
Dependency & Yes & No & No & No & Yes \\
Quota & Yes & Yes & No & No & No \\
Balanced & Yes & Yes & Yes & No & No \\
Backbone & Yes & Yes & Yes & Yes & Yes \\
\bottomrule
\end{tabular}

\end{BVVTable}

The principal score formula, candidate-pool
identity, and final ordinary vocabulary budget
remain fixed unless explicitly stated otherwise.

The exact category classifier, anchor selection,
preferred structural decompositions, ordering
of optional priority transformations, and
tie handling within implementation-specific
queues must be preserved when reconstructing
an identical artifact.

\subsection{Computational complexity}

Let $m$ denote the number of candidates and
$L$ the maximum candidate byte length.

Length-ordered structural reachability requires
at most $L-1$ split tests per candidate.

Under constant-cost substring representation
and lookup, this yields an idealized bound of

\begin{equation}
O(mL).
\end{equation}

The Python reference implementation materializes
sliced byte sequences and can incur additional
byte-copying and hashing overhead.

For naive materialized slices, the total
byte-processing cost of all split tests for a
length-$L$ candidate can be quadratic in $L$.

Sorting rank observations within source $i$
requires

\begin{equation}
O(m_i\log m_i)
\end{equation}

for $m_i$ evidence-bearing candidates.

The event-driven construction additionally
depends on the number of reactivations,
subscription operations, priority-queue operations,
and merge-replay evaluations.

Writing $A$ for the number of candidate
considerations, $S$ for subscription-index
operations, and $C_j$ for the replay cost of
consideration $j$, a descriptive implementation
cost decomposition is

\begin{equation}
\sum_{j=1}^{A}C_j
+
C_{\mathrm{queue}}
+
C_{\mathrm{subscriptions}}.
\end{equation}

This decomposition does not assume a particular
worst-case implementation of the queue and
subscription structures.

No near-linear worst-case guarantee is claimed
for the complete reference synthesis algorithm.

\subsection{Large-vocabulary scheduler accounting}

The full-union construction processes 585,485
non-byte candidate entries.

The following identities hold:

\begin{align}
581560+3925&=585485,\\
581560+3925+13567&=599052.
\end{align}

The counts correspond to accepted merges,
terminally blocked candidates, and deferred
considerations.

All 13,567 deferred events were reactivated.

No candidates remained in active queues or
waiting subscriptions at termination.

The final merge sequence contains 581,560
rules and 581,816 ordinary identifiers.

% ============================================================
% Appendix F
% ============================================================

\section{Dictionary Oracle and Segmentation Diagnostics}
\label{app:oracle}

\subsection{Binary format}

The materialized Oracle uses the format identifier
\texttt{BVVORC01}.

\begin{BVVTable}
{Materialized Oracle binary representation.}
{oracle-format}

\begin{tabular}{@{}ll@{}}
\toprule
Field & Representation \\
\midrule
Magic & Eight bytes \\
Version & Little-endian unsigned 32-bit integer \\
Vocabulary count & Little-endian unsigned 64-bit integer \\
Entry length & Little-endian unsigned 32-bit integer \\
Entry content & Raw byte payload \\
\bottomrule
\end{tabular}

\end{BVVTable}

Vocabulary identifiers are determined by record
order.

The first 256 entries represent individual
bytes.

Remaining entries are ordered by increasing
byte length and lexicographic byte order.

The file contains no executable serialized
Python objects.

\subsection{Exact segmentation procedure}

\begin{Verbatim}
Input:
    Byte string x
    Vocabulary V containing every individual byte

Build dictionary-matching automaton for V

D[0] = 0
D[1..length(x)] = infinity

for each dictionary match in increasing end order:

    i = start position of match
    j = end position of match

    candidate_cost = D[i] + 1

    if candidate_cost < D[j]:

        D[j] = candidate_cost
        predecessor[j] = i

    else if candidate_cost == D[j]:

        prefer the longer final token

reconstruct path from predecessor links

return D[length(x)], path
\end{Verbatim}

\subsection{Recovered and executable inventories}

\begin{BVVTable}
{Recovered dictionary and executable BPE
inventory features. Descriptive feature
categories may overlap.}
{giant-inventory}

\begin{tabular}{@{}lrr@{}}
\toprule
Feature & Recovered union & Executable BPE \\
\midrule
Ordinary entries & 585,741 & 581,816 \\
Latin-containing & 285,413 & 284,451 \\
Cyrillic-containing & 43,326 & 42,592 \\
Han-containing & 116,353 & 116,287 \\
Invalid standalone UTF-8 & 4,629 & 4,620 \\
Leading-space entries & 247,731 & 244,876 \\
Decimal & 1,721 & 1,721 \\
Whitespace-only & 598 & 598 \\
Helpers & 142 & 142 \\
\bottomrule
\end{tabular}

\end{BVVTable}

The most populated byte-length category in the
recovered inventory contains six-byte sequences,
with 114,111 entries.

The maximum observed entry length is 1,024 bytes.

The executable construction omits 3,925 candidate
entries, including 2,855 entries beginning with
an ordinary space.

This association motivates further investigation
of merge-priority conflicts involving leading
whitespace.

It does not establish a causal explanation for
every blocked candidate.

\subsection{Candidate-pool optimal segmentation}

\begin{BVVTable}
{Unrestricted dictionary segmentation on primary
validation for different recovered inventories.}
{pool-oracles}

\begin{tabular}{@{}lrrrrr@{}}
\toprule
Pool & Size & RU & EN & ZH & Macro \\
\midrule
Core & 36,450 & 3.224 & 3.696 & 2.540 & 3.0789 \\
Consensus 11 & 63,855 & 3.993 & 3.964 & 2.928 & 3.5534 \\
Alliance Strict & 129,838 & 5.274 & 3.998 & 3.461 & 4.1169 \\
Consensus 7 & 138,934 & 5.003 & 4.163 & 3.647 & 4.2001 \\
Alliance & 218,823 & 5.663 & 4.145 & 3.678 & 4.3494 \\
Union & 585,741 & 6.876 & 4.762 & 4.789 & 5.3169 \\
\bottomrule
\end{tabular}

\end{BVVTable}

The independently materialized full Oracle
reproduced the historical primary validation
minimum token count of 1,188,793.

\subsection{Full Oracle evaluation}

\begin{BVVTable}
{Materialized 585,741-entry dictionary results.
All three modes use the identical dictionary
and ID mapping.}
{full-oracle}

\begin{tabular}{@{}llrr@{}}
\toprule
Split & Mode & Tokens & Macro BPT \\
\midrule
TRI validation & Optimal & 1,188,793 & 5.316864 \\
TRI validation & Greedy & 1,192,519 & 5.300242 \\
TRI validation & Reverse & 1,194,159 & 5.292932 \\
TRI test & Optimal & 1,183,649 & 5.322462 \\
TRI test & Greedy & 1,187,209 & 5.306508 \\
TRI test & Reverse & 1,188,757 & 5.299576 \\
XL40 test & Optimal & 8,118,770 & 5.281052 \\
XL40 test & Greedy & 8,190,857 & 5.234674 \\
XL40 test & Reverse & 8,199,406 & 5.229286 \\
\bottomrule
\end{tabular}

\end{BVVTable}

No byte reconstruction failures were observed
in the reported Oracle evaluations.

\subsection{Matched 581,816-entry results}

\begin{BVVTable}
{Primary matched-vocabulary segmentation
measurements. Timings exclude initialization
and subsequent frequency analysis.}
{giant-tri}

\begin{tabular}{@{}lrrrr@{}}
\toprule
Mode & Tokens & Macro BPT & Used IDs & Seconds \\
\midrule
Optimal & 1,184,152 & 5.320198 & 106,881 & 3.703 \\
Greedy & 1,187,713 & 5.304253 & 105,126 & 2.773 \\
Reverse & 1,189,271 & 5.297283 & 106,679 & 2.358 \\
BPE & 1,198,401 & 5.256903 & 99,806 & 0.501 \\
Byte-only & 6,299,068 & 1.000000 & 198 & 0.016 \\
\bottomrule
\end{tabular}

\end{BVVTable}

\begin{BVVTable}
{XL40 matched-vocabulary segmentation
measurements.}
{giant-xl40}

\begin{tabular}{@{}lrrrr@{}}
\toprule
Mode & Tokens & Macro BPT & Used IDs & Seconds \\
\midrule
Optimal & 8,136,771 & 5.269649 & 260,107 & 27.960 \\
Greedy & 8,211,164 & 5.222021 & 258,585 & 21.245 \\
Reverse & 8,216,923 & 5.218425 & 258,096 & 18.000 \\
BPE & 8,377,460 & 5.119115 & 246,978 & 4.393 \\
Byte-only & 43,201,608 & 1.000000 & 205 & 0.128 \\
\bottomrule
\end{tabular}

\end{BVVTable}

The native BPE implementation achieved
approximately 9.38 MiB/s in the XL40 measurement.

The Python-assisted optimal segmentation runtime
achieved approximately 1.47 MiB/s.

These are single experimental timing observations
rather than repeated isolated microbenchmarks.

\subsection{Comparable Backbone measurements}

\begin{BVVTable}
{Matched segmentation over the 130,816-entry
Backbone ordinary vocabulary on the primary test.}
{backbone-segmentation}

\begin{tabular}{@{}lrrr@{}}
\toprule
Mode & Tokens & Macro BPT & Regret \\
\midrule
Optimal & 1,329,116 & 4.740041 & 0.000\% \\
Greedy & 1,334,097 & 4.722343 & 0.375\% \\
Reverse & 1,335,535 & 4.717237 & 0.483\% \\
BPE & 1,346,850 & 4.677575 & 1.334\% \\
Byte-only & 6,299,068 & 1.000000 & 373.929\% \\
\bottomrule
\end{tabular}

\end{BVVTable}

The ordering of segmentation efficiency is
consistent with the Giant BPE primary-test
experiment.

This descriptive result does not establish
universal dominance of longest-match segmentation
over BPE.

\subsection{Context dependence of exact segmentation}

An optimal segmentation need not remain stable
when additional input is appended.

Consider a byte vocabulary containing all
individual bytes and the additional sequences

\begin{Verbatim}
ab
abc
abcd
cdefgh
\end{Verbatim}

For input \texttt{abcd}, a single-token
representation exists.

For \texttt{abcdefgh}, the optimal representation
is

\begin{Verbatim}
[ab] [cdefgh]
\end{Verbatim}

Consequently, the optimal segmentation of a prefix
is not necessarily a prefix of the optimal
segmentation of the extended input.

This property is relevant to incremental document
editing, streaming tokenization, and cache reuse.

It does not preclude autoregressive generation
over a fixed vocabulary.

It does mean that generated token sequences need
not coincide with the canonical optimal segmentation
of their decoded text.

% ============================================================
% Appendix G
% ============================================================

\section{Cross-Lingual Evaluation Details}
\label{app:crosslingual}

\subsection{Language inventory}

\begin{BVVTable}
{Operational language groups in the XL40
evaluation.}
{xl40-languages}

\begin{tabular}{@{}llr@{}}
\toprule
Group & Language identifiers & Languages \\
\midrule
Latin & de, fr, es, it, pt, nl, sv, fi, pl,
cs, vi, id, ms, tr, sw, hu, ro & 17 \\
Cyrillic group & uk, be, bg, mk, kk, mn & 6 \\
Mixed Serbian & sr & 1 \\
Greek & el & 1 \\
Armenian & hy & 1 \\
Georgian & ka & 1 \\
Arabic-script & ar, fa, ur & 3 \\
Hebrew & he & 1 \\
Indic group & hi, bn, ta, te, ml, mr & 6 \\
Japanese & ja & 1 \\
Korean & ko & 1 \\
Thai & th & 1 \\
\midrule
Total & & 40 \\
\bottomrule
\end{tabular}

\end{BVVTable}

The grouping is operational rather than a
complete linguistic taxonomy.

The Kazakh and Mongolian filters permit
additional scripts.

Serbian is evaluated separately.

The Indic group comprises multiple writing
systems and language families.

\subsection{Script-group Macro BPT}

\begin{BVVTable}
{Intrinsic Macro BPT by operational language
group for selected synthesized configurations.}
{xl40-groups}

\begin{tabular}{@{}lrrrrr@{}}
\toprule
Group & Dynamic & Alliance & Quota & Balanced & Backbone \\
\midrule
Latin & 3.277 & 3.292 & 3.040 & 3.050 & 3.068 \\
Cyrillic & 3.930 & 3.914 & 4.966 & 4.961 & 4.961 \\
Serbian & 4.140 & 4.245 & 4.939 & 4.914 & 4.911 \\
Greek & 3.718 & 3.780 & 3.576 & 3.583 & 3.744 \\
Armenian & 3.666 & 2.450 & 3.485 & 3.476 & 3.323 \\
Georgian & 4.768 & 4.407 & 4.268 & 4.523 & 4.158 \\
Arabic & 4.621 & 4.584 & 4.426 & 4.392 & 4.463 \\
Hebrew & 3.391 & 3.366 & 3.361 & 3.328 & 3.513 \\
Indic & 5.577 & 5.444 & 5.280 & 5.204 & 4.701 \\
Japanese & 3.626 & 3.744 & 3.688 & 3.814 & 4.002 \\
Korean & 3.262 & 3.194 & 3.139 & 3.209 & 3.394 \\
Thai & 4.980 & 6.469 & 4.306 & 5.031 & 5.289 \\
\bottomrule
\end{tabular}

\end{BVVTable}

\subsection{Paired comparisons}

\begin{BVVTable}
{Selected paired XL40 comparisons. Positive
savings favor Backbone.}
{xl40-bootstrap}

\begin{tabular}{@{}lrr@{}}
\toprule
Reference & Backbone saving & 95\% CI \\
\midrule
MiniMax & $+16.076\%$ & $[15.949,16.177]\%$ \\
DeepSeek & $+3.247\%$ & $[3.158,3.336]\%$ \\
Qwen4 & $-4.929\%$ & $[-5.099,-4.708]\%$ \\
Amazon & $-19.021\%$ & $[-19.274,-18.690]\%$ \\
Gemma & $-13.585\%$ & $[-13.790,-13.331]\%$ \\
Mistral & $-17.944\%$ & $[-18.078,-17.783]\%$ \\
Dynamic & $-2.081\%$ & $[-2.150,-2.009]\%$ \\
Alliance & $-1.023\%$ & $[-1.175,-0.830]\%$ \\
Consensus 7 & $+4.447\%$ & $[4.343,4.570]\%$ \\
\bottomrule
\end{tabular}

\end{BVVTable}

The MiniMax comparison excludes three documents
with non-identical reconstruction.

The intervals are individual percentile intervals
without multiple-comparison adjustment.

\subsection{Illustrative deployment-mixture analysis}

Let $p$ denote the proportion of input bytes
drawn from the primary language mixture.

Assuming equal byte allocation among languages
within each group, expected normalized token
cost is

\begin{equation}
C_p(T)=
\frac{p}{\MacroBPT_{\mathrm{TRI}}(T)}
+
\frac{1-p}{\MacroBPT_{\mathrm{XL40}}(T)}.
\end{equation}

For two configurations $A$ and $B$, define

\begin{align}
d_T &=
\frac{1}{\MacroBPT_{\mathrm{TRI}}(A)}
-
\frac{1}{\MacroBPT_{\mathrm{TRI}}(B)},\\
d_X &=
\frac{1}{\MacroBPT_{\mathrm{XL40}}(A)}
-
\frac{1}{\MacroBPT_{\mathrm{XL40}}(B)}.
\end{align}

When the denominator is nonzero, the crossover
point satisfies

\begin{equation}
p^*=\frac{d_X}{d_X-d_T}.
\end{equation}

Only crossover values in $[0,1]$ correspond to
feasible mixtures.

The observed point estimates yield illustrative
boundaries of approximately 19\% for Dynamic
versus Balanced and 91\% for Balanced versus
Backbone.

The latter boundary is particularly sensitive
to small measurement changes because the primary
scores of Balanced and Backbone are close.

The calculation concerns intrinsic representation
cost only.

It does not predict neural BPB, training FLOPs,
or downstream application quality for the same
mixture.

% ============================================================
% Appendix H
% ============================================================

\section{Vocabulary Storage and Parameter Accounting}
\label{app:storage}

\subsection{Empirical zero-order representation}

\begin{BVVTable}
{Empirical zero-order representation estimates
on the primary test. Probabilities are fitted
on the evaluated sample.}
{entropy}

\begin{tabular}{@{}lrr@{}}
\toprule
Mode & Entropy, bits/ID & Estimated bits \\
\midrule
Giant Optimal & 13.4225 & 15,894,236 \\
Giant Greedy & 13.4372 & 15,959,496 \\
Giant Reverse & 13.4279 & 15,969,392 \\
Giant BPE & 13.3480 & 15,996,252 \\
Backbone Optimal & 12.9326 & 17,188,908 \\
Backbone Greedy & 12.9266 & 17,245,290 \\
Backbone Reverse & 12.9344 & 17,274,351 \\
Backbone BPE & 12.8295 & 17,279,352 \\
\bottomrule
\end{tabular}

\end{BVVTable}

These estimates should not be interpreted as
cross-validated predictive code lengths.

In particular, they differ from the held-out
training-fitted unigram BPB baseline.

\subsection{Embedding parameterization}

\begin{BVVTable}
{Parameter counts for one vocabulary embedding
matrix at selected hidden dimensions.}
{embedding-parameters}

\begin{tabular}{@{}rrrr@{}}
\toprule
Vocabulary & Hidden 768 & Hidden 4096 & Hidden 8192 \\
\midrule
16,384 & 12.58M & 67.11M & 134.22M \\
32,768 & 25.17M & 134.22M & 268.44M \\
65,536 & 50.33M & 268.44M & 536.87M \\
98,304 & 75.50M & 402.65M & 805.31M \\
131,072 & 100.66M & 536.87M & 1.074B \\
581,816 & 446.83M & 2.383B & 4.766B \\
585,741 & 449.85M & 2.399B & 4.798B \\
\bottomrule
\end{tabular}

\end{BVVTable}

Weight tying allows the same matrix to serve
as input embeddings and the output projection.

It does not eliminate the computational cost
of projecting hidden states into the complete
vocabulary space.

\subsection{Materialized logits}

For batch size $B$, sequence length $L$,
vocabulary size $V$, and element size $p$,
a complete logits tensor requires

\begin{equation}
M_{\mathrm{logits}}=BLVp.
\end{equation}

\begin{BVVTable}
{Naive dense logits storage for batch size one,
sequence length 4,096, and BF16 elements.}
{logits}

\begin{tabular}{@{}rr@{}}
\toprule
Vocabulary & Logits memory \\
\midrule
32,768 & 256 MiB \\
65,536 & 512 MiB \\
98,304 & 768 MiB \\
131,072 & 1 GiB \\
262,144 & 2 GiB \\
581,816 & 4.44 GiB \\
585,741 & 4.47 GiB \\
\bottomrule
\end{tabular}

\end{BVVTable}

Fused loss operations and chunked output
projections can avoid complete materialization.

These estimates characterize the naive dense
representation, not mandatory runtime memory
consumption.

\subsection{Finite-sample vocabulary utilization}

\begin{BVVTable}
{Observed vocabulary utilization on the
primary intrinsic test.}
{vocabulary-utilization}

\begin{tabular}{@{}lrrrr@{}}
\toprule
Configuration & Vocabulary & Used IDs & Unused IDs & Singletons \\
\midrule
Backbone BPE & 130,816 & 64,669 & 66,147 & 14,688 \\
Giant BPE & 581,816 & 99,806 & 482,010 & 35,699 \\
Giant Optimal & 581,816 & 106,881 & 474,935 & 37,992 \\
\bottomrule
\end{tabular}

\end{BVVTable}

Observed utilization depends on sample size,
language mixture, and domain.

An entry absent from the sample is not necessarily
absent from a sufficiently large training
distribution.

These intrinsic utilization measurements are
distinct from the positive neural training target
counts reported in
Section~\ref{sec:target-utilization}.

% ============================================================
% Appendix I
% ============================================================

\section{Source Special-Token Diagnostics}
\label{app:special-tokens}

\subsection{Distinguishing control representations}

A tokenizer may expose multiple mechanisms for
representing control information.

We distinguish:

\begin{itemize}

\item ordinary base entries;

\item entries registered through an added-token
mechanism;

\item entries designated as special by serialized
metadata;

\item identifiers referenced by model configuration;

\item identifiers referenced by generation
configuration;

\item marker-like lexical surfaces;

\item synthetic reserved-token labels.

\end{itemize}

These categories are not mutually exclusive.

A marker-like string does not necessarily
correspond to a registered control token.

Conversely, a registered multimodal token does
not establish that a checkpoint contains a
corresponding modality encoder.

\subsection{Observed inventories}

\begin{BVVTable}
{Source control-token diagnostics. Protocol
candidates follow metadata and heuristic surface
classification and are not equivalent to active
semantic control tokens.}
{source-specials}

\begin{tabular}{@{}lrrrr@{}}
\toprule
Checkpoint & Defined IDs & Runtime special &
Protocol candidates & Reserved-like \\
\midrule
Kimi K3.1 & 163,840 & 256 & 256 & 240 \\
DeepSeek V4 & 129,280 & 1,230 & 1,279 & 0 \\
LongCat 2.5 & 163,840 & 202 & 224 & 0 \\
Amazon Ergo & 262,144 & 105 & 157 & 0 \\
Mistral & 204,800 & 1,000 & 1,000 & 0 \\
MiMo & 151,675 & 20 & 35 & 0 \\
Ring 2.6 & 157,153 & 252 & 262 & 242 \\
GLM & 154,856 & 18 & 35 & 0 \\
Nemotron & 131,072 & 994 & 1,000 & 0 \\
MiniMax & 200,061 & 54 & 60 & 0 \\
Qwen3.5 & 248,070 & 14 & 33 & 0 \\
GPT-OSS & 200,019 & 21 & 21 & 11 \\
Qwen4 & 248,320 & 276 & 276 & 243 \\
Gemma & 262,144 & 24 & 6,321 & 6,227 \\
Kimi K2 & 163,840 & 256 & 256 & 239 \\
Kimi K2.6 & 163,840 & 256 & 256 & 233 \\
LongCat 2.0 & 163,840 & 202 & 224 & 0 \\
Ling 2.6 & 157,153 & 256 & 262 & 246 \\
Ring 1T & 157,159 & 262 & 268 & 256 \\
\bottomrule
\end{tabular}

\end{BVVTable}

The large Gemma marker-like inventory includes
thousands of reserved-like lexical entries.

For tiktoken-based sources, runtime-special
counts include reserved positions materialized
by the reconstructed reference-compatible mapping.

These diagnostics motivate explicit separation
of ordinary candidate vocabularies and newly
defined control protocols.

% ============================================================
% Appendix J
% ============================================================

\section{Protocol Artifact Catalog and Validation}
\label{app:protocol}

\subsection{Control-identifier layout}

\begin{BVVTable}
{BVV Protocol v1 fixed-offset identifier layout.
The intended roles do not imply learned model
capabilities.}
{protocol-layout}

\begin{tabular}{@{}rrl@{}}
\toprule
Offsets & Positions & Intended role \\
\midrule
0--15 & 16 & Sequence control \\
16--31 & 16 & Conversation and roles \\
32--47 & 16 & Reasoning and channels \\
48--79 & 32 & Tools and structured output \\
80--95 & 16 & Code and fill-in-the-middle \\
96--127 & 32 & Vision placeholders \\
128--143 & 16 & Audio placeholders \\
144--159 & 16 & Video placeholders \\
160--191 & 32 & Documents and annotations \\
192--255 & 64 & Future reserve \\
\midrule
Total & 256 & \\
\bottomrule
\end{tabular}

\end{BVVTable}

The first three offsets are BOS, EOS, and PAD.

For a tied vocabulary matrix with hidden
dimension $d$, the additional parameter cost
of the protocol block is

\begin{equation}
\Delta P=256d.
\end{equation}

The corresponding BF16 storage increase is

\begin{equation}
\Delta M=512d\text{ bytes}.
\end{equation}

The relative overhead with respect to an
ordinary vocabulary of size $V$ is

\begin{equation}
\rho(V)=100\frac{256}{V}.
\end{equation}

For a complete 8,192-position vocabulary
containing 7,936 ordinary entries, the protocol
increases ordinary embedding storage by
approximately 3.23\%.

For the 131,072-position configuration containing
130,816 ordinary entries, the corresponding
increase is approximately 0.196\%.

\begin{BVVTable}
{Additional parameter and BF16 storage cost of
256 protocol positions for one embedding matrix.}
{protocol-overhead}

\begin{tabular}{@{}rrr@{}}
\toprule
Hidden dimension & Additional parameters & BF16 storage \\
\midrule
512 & 131,072 & 0.25 MiB \\
768 & 196,608 & 0.375 MiB \\
1,024 & 262,144 & 0.50 MiB \\
2,048 & 524,288 & 1.00 MiB \\
4,096 & 1,048,576 & 2.00 MiB \\
8,192 & 2,097,152 & 4.00 MiB \\
\bottomrule
\end{tabular}

\end{BVVTable}

These estimates exclude gradients, optimizer
states, runtime buffers, and alignment padding.

Separate untied input and output matrices double
the corresponding parameter storage overhead.

\subsection{Complete protocol-enabled release inventory}

The original protocol-enabled collection contains
sixteen executable ByteLevel BPE configurations
and one materialized dictionary Oracle.

The ordinary vocabulary size excludes protocol
identifiers.

The complete capacity includes ordinary and
registered or explicitly assigned protocol
identifiers.

The reported Macro BPT measurements use
ordinary-text mode without injected protocol
markers.

\begin{BVVTable}
{Complete original protocol-enabled artifact
inventory and release-time measurements.
Names omit the common BVV-TKN prefix and
Protocol-v1 suffix. Storage describes complete
locally prepared release directories.}
{protocol-catalog}

\begin{tabular}{@{}lrrrrr@{}}
\toprule
Configuration & Ordinary & Total & TRI BPT & XL40 BPT & MiB \\
\midrule
Tri 8K & 7,936 & 8,192 & 2.403649 & 1.791546 & 0.67 \\
Tri 16K & 16,128 & 16,384 & 3.150730 & 2.173200 & 1.19 \\
Tri 32K & 32,512 & 32,768 & 3.812118 & 2.712603 & 2.33 \\
Tri 48K & 48,896 & 49,152 & 4.107650 & 3.045932 & 3.52 \\
Tri 64K & 65,280 & 65,536 & 4.283188 & 3.239493 & 4.75 \\
Tri 96K & 98,048 & 98,304 & 4.508769 & 3.515870 & 7.29 \\
Tri 128K & 130,816 & 131,072 & 4.675044 & 3.743704 & 9.96 \\
\midrule
General 128K & 130,816 & 131,072 & 4.305740 & 3.805615 & 8.68 \\
Backbone 128K & 130,816 & 131,072 & 4.677575 & 3.728028 & 9.94 \\
Alliance 128K & 130,816 & 131,072 & 4.114035 & 3.766159 & 8.98 \\
Consensus 128K & 130,816 & 131,072 & 4.092340 & 3.562233 & 8.43 \\
Core 32K & 32,512 & 32,768 & 3.030557 & 2.157875 & 1.99 \\
\midrule
Tri 96K + 256 & 98,304 & 98,560 & 4.509876 & 3.517523 & 7.31 \\
Backbone 32K + 256 & 32,768 & 33,024 & 3.878819 & 2.813565 & 2.31 \\
Backbone 64K + 256 & 65,536 & 65,792 & 4.262955 & 3.266697 & 4.74 \\
\midrule
Union BPE & 581,816 & 582,072 & 5.256903 & 5.119115 & 47.41 \\
Oracle Optimal & 585,741 & 585,997 & 5.322462 & 5.281052 & 14.67 \\
\bottomrule
\end{tabular}

\end{BVVTable}

The reported directory sizes include auxiliary
exports, documentation, protocol definitions,
provenance, and experimental metadata.

They are not measurements of runtime memory
consumption or minimum possible serialized size.

The storage measurements of BPE and Oracle
artifacts are not directly comparable as
implementation efficiency measures because
their storage formats and auxiliary file
inventories differ.

The Backbone 32K + 256 and Backbone 64K + 256
release variants retain 32,768 and 65,536
ordinary entries, respectively.

They must not be confused with the 32K and
64K neural configurations, whose corresponding
complete capacities are 32,768 and 65,536.

\subsection{Engineering qualification summary}

\begin{BVVTable}
{Engineering qualification and release-time
verification. The two stages overlap in their
evaluated artifact inventories and are not
independent experiments.}
{engineering-summary}

\begin{tabular}{@{}lr@{}}
\toprule
Property & Result \\
\midrule
Initial qualification artifacts & 25 \\
Initial qualification successes & 25 \\
Initial qualification warnings & 0 \\
Initial qualification failures & 0 \\
Initial qualification time & 114.9 s \\
\midrule
Protocol BPE artifacts & 16 \\
Protocol Oracle artifacts & 1 \\
Successfully prepared artifacts & 17 \\
Verified local release directories & 17 \\
\midrule
Language editions & 43 \\
Unique evaluation documents & 9,919 \\
Evaluation UTF-8 bytes & 49,500,676 \\
Paired BPE identifier comparisons & 158,704 \\
Observed BPE parent-ID mismatches & 0 \\
Document-policy evaluations & 188,461 \\
Preparation and evaluation time & 729.45 s \\
\bottomrule
\end{tabular}

\end{BVVTable}

\subsection{Validation categories}

\begin{BVVTable}
{Principal tokenizer engineering validation
categories. Individual checks depend on artifact
type and qualification profile.}
{verification-categories}

\begin{tabular}{@{}p{0.27\linewidth}p{0.65\linewidth}@{}}
\toprule
Category & Validation objective \\
\midrule

Artifact integrity &
Verify primary artifact checksums and serialized
configuration consistency. \\

Vocabulary integrity &
Verify identifier continuity, complete byte
coverage, and canonical byte-surface uniqueness
for synthesized ordinary entries. \\

Merge topology &
Verify parent availability, ordered rule outputs,
and byte-level concatenation. \\

Serialization &
Compare executable tokenizers with auxiliary
vocabulary and merge exports. \\

Unicode preservation &
Verify exact reconstruction of multilingual text,
combining characters, whitespace, and control
characters. \\

Determinism &
Compare repeated encoding and artifact reloading. \\

Reference replay &
Compare native BPE output with an independently
implemented ordered merge simulation. \\

Atomicity &
Examine isolated construction of ordinary
vocabulary entries under the relevant execution
semantics. \\

Protocol registration &
Verify the 256 assignments, offsets, literal
forms, and configuration metadata. \\

Boundary behavior &
Verify special-token adjacency, repetition,
and surrounding ordinary text. \\

Ordinary preservation &
Compare complete ordinary identifier sequences
against their parent tokenizer. \\

Oracle correctness &
Compare optimal and greedy segmentation with
separate reference implementations. \\

Structured messages &
Verify explicit insertion of control identifiers
while preserving ordinary content. \\

Corpus regression &
Recompute multilingual measurements on frozen
document collections. \\

\bottomrule
\end{tabular}

\end{BVVTable}

\subsection{Machine-readable metadata}

\begin{BVVTable}
{Selected metadata files associated with the
protocol-enabled artifact preparation procedure.}
{release-files}

\begin{tabular}{@{}lp{0.60\linewidth}@{}}
\toprule
File & Purpose \\
\midrule

\texttt{protocol.json} &
Control-token offsets, identifiers, literal
forms, and vocabulary capacity. \\

\texttt{protocol.csv} &
Tabular inventory of protocol positions. \\

\texttt{qualification.json} &
Validation results, software environment, and
artifact identity. \\

\texttt{evaluation.json} &
Corpus measurements and language-level
representation statistics. \\

\texttt{evaluation.csv} &
Tabular language-level experimental results. \\

\texttt{provenance.json} &
Source repositories, revisions, and construction
provenance. \\

\texttt{checksums.sha256} &
Integrity information for release files. \\

\bottomrule
\end{tabular}

\end{BVVTable}

Checksums establish consistency with a recorded
artifact identity.

They do not independently establish authorship,
source authenticity, licensing compatibility,
or scientific correctness.

% ============================================================
% Appendix K
% ============================================================

\section{Complete Intrinsic Neural-Campaign Inventory}
\label{app:intrinsic}

The neural campaign evaluates 26 distinct
tokenizer or segmentation configurations.

Twenty-three are represented by serialized
BPE artifacts.

Three additional dictionary policies reuse the
ordinary Tri 32K vocabulary and identifier mapping.

For the alternative policies, the BPE atomicity
diagnostic describes the corresponding underlying
artifact rather than an independent BPE merge
table for each dictionary algorithm.

    \begin{table}[!htbp]
        \centering
        \footnotesize
        \caption{Complete tokenizer and segmentation inventory
used in the neural campaign. Ordinary vocabulary
sizes exclude the 256 protocol positions.
Non-atomic counts refer to independently valid
UTF-8 surfaces under the corresponding serialized
BPE runtime. Alternative dictionary policies
reuse the Tri artifact.}
        \label{tab:all-intrinsic}
        \begin{adjustbox}{max width=\linewidth}
            \begin{tabular}{@{}lrrrr@{}}
\toprule
\textbf{Tokenizer} & \textbf{Ordinary} & \textbf{TRI BPT} & \textbf{XL40 BPT} & \textbf{Non-atomic} \\
\midrule
BVV Tri 32K & 32,512 & 3.81212 & 2.71260 & 0 \\
Frequency Free 32K & 32,512 & 4.79797 & 1.76948 & 0 \\
Frequency GPT2 32K & 32,512 & 4.33319 & 1.77026 & 0 \\
Frequency Hybrid 32K & 32,512 & 4.39702 & 1.76697 & 0 \\
Post-hoc GPT2 32K & 32,512 & 3.70041 & 2.57660 & 1,834 \\
BVV GPT2 rebuilt 32K & 32,512 & 3.71828 & 2.68634 & 0 \\
BVV Hybrid rebuilt 32K & 32,512 & 3.81104 & 2.71368 & 0 \\
BVV Backbone 32K & 32,512 & 3.87400 & 2.79957 & 0 \\
BVV General 32K & 32,512 & 3.28474 & 2.71974 & 0 \\
Support only 32K & 32,512 & 3.36213 & 2.45805 & 0 \\
Shuffled ranks 32K & 32,512 & 2.78477 & 2.00093 & 0 \\
Optimal DP 32K & 32,512 & 3.87550 & 2.76569 & 0 \\
Forward greedy 32K & 32,512 & 3.85340 & 2.74744 & 0 \\
Reverse greedy 32K & 32,512 & 3.84506 & 2.75561 & 0 \\
BVV Tri 16K & 16,128 & 3.15073 & 2.17320 & 0 \\
BVV Tri 48K & 48,896 & 4.10765 & 3.04593 & 0 \\
BVV Tri 64K & 65,280 & 4.28319 & 3.23949 & 0 \\
BVV Tri 96K & 98,048 & 4.50877 & 3.51587 & 0 \\
BVV Tri 128K & 130,816 & 4.67504 & 3.74370 & 0 \\
Frequency GPT2 16K & 16,128 & 3.87975 & 1.65792 & 0 \\
Frequency GPT2 64K & 65,280 & 4.75383 & 1.95033 & 0 \\
Frequency GPT2 128K & 130,816 & 5.11129 & 2.23168 & 0 \\
Frequency Free 64K & 65,280 & 5.45421 & 1.94492 & 0 \\
Frequency Hybrid 64K & 65,280 & 4.84184 & 1.94633 & 0 \\
BVV Backbone 64K & 65,280 & 4.26144 & 3.26419 & 0 \\
BVV Hybrid rebuilt 64K & 65,280 & 4.28273 & 3.23923 & 0 \\
\bottomrule
\end{tabular}

        \end{adjustbox}
    \end{table}%

The ordinary inventory of a configuration with
complete capacity $K$ is $K-256$.

Consequently, a nominally 32K neural tokenizer
contains 32,512 ordinary identifiers, while
a nominally 128K neural tokenizer contains
130,816.

The intrinsic measurements process complete
documents and should not be interpreted as
exact training-fragment token counts.

% ============================================================
% Appendix L
% ============================================================

\section{Complete Neural Results}
\label{app:neural}

The following tables report mean BPB across
three paired training seeds.

SD denotes the sample standard deviation of the
original Wikipedia test BPB across neural
training runs.

Fresh denotes the additional Wikipedia subset.

OOD denotes the Wikisource sample.

Parameter counts include the tied vocabulary
matrix and are expressed in millions.

Lower BPB is better.

Boldface identifies the lowest reported mean
within the corresponding table column and does
not independently establish statistical
significance.

\subsection{Series A: Mini, 96 MiB}

    \begin{table}[!htbp]
        \centering
        \footnotesize
        \caption{Series A: Mini Transformer, approximately
96 MiB of raw training text, fourteen tokenizer
or segmentation configurations and three seeds
per configuration.}
        \label{tab:series-a}
        \begin{adjustbox}{max width=\linewidth}
            \begin{tabular}{@{}lrrrrr@{}}
\toprule
\textbf{Tokenizer} & \textbf{M params} & \textbf{Wiki} & \textbf{SD} & \textbf{Fresh} & \textbf{OOD} \\
\midrule
BVV Tri 32K & 23.20 & 1.725823 & 0.001896 & 1.712448 & 2.173681 \\
Frequency Free 32K & 23.20 & 2.006437 & 0.008846 & 1.992461 & 2.405034 \\
Frequency GPT2 32K & 23.20 & 1.757655 & 0.003915 & 1.743916 & 2.203005 \\
Frequency Hybrid 32K & 23.20 & 1.761099 & 0.001251 & 1.746496 & 2.211727 \\
Post-hoc GPT2 32K & 23.20 & 1.716182 & 0.000790 & 1.703159 & 2.164564 \\
BVV GPT2 rebuilt 32K & 23.20 & 1.717601 & 0.001522 & 1.704100 & 2.168759 \\
BVV Hybrid rebuilt 32K & 23.20 & 1.723346 & 0.004227 & 1.710378 & 2.175344 \\
BVV Backbone 32K & 23.20 & \textbf{1.709740} & 0.001917 & \textbf{1.697236} & \textbf{2.163101} \\
BVV General 32K & 23.20 & 1.716187 & 0.001915 & 1.703511 & 2.173249 \\
Support only 32K & 23.20 & 1.716655 & 0.001861 & 1.704819 & 2.169539 \\
Shuffled ranks 32K & 23.20 & 1.748352 & 0.001136 & 1.734861 & 2.200087 \\
Optimal DP 32K & 23.20 & 1.726800 & 0.002096 & 1.713854 & 2.174803 \\
Forward greedy 32K & 23.20 & 1.720489 & 0.001148 & 1.705857 & 2.164865 \\
Reverse greedy 32K & 23.20 & 1.726177 & 0.001630 & 1.713188 & 2.175107 \\
\bottomrule
\end{tabular}

        \end{adjustbox}
    \end{table}%

Series A includes the additional post-hoc,
rank-control, General, and greedy segmentation
conditions.

These conditions are not all repeated in the
larger experimental series.

\subsection{Series B: Small, 96 MiB}

    \begin{table}[!htbp]
        \centering
        \footnotesize
        \caption{Series B: Small Transformer, approximately
96 MiB of raw training text, eight configurations
and three seeds per configuration.}
        \label{tab:series-b}
        \begin{adjustbox}{max width=\linewidth}
            \begin{tabular}{@{}lrrrrr@{}}
\toprule
\textbf{Tokenizer} & \textbf{M params} & \textbf{Wiki} & \textbf{SD} & \textbf{Fresh} & \textbf{OOD} \\
\midrule
BVV Tri 32K & 42.48 & 1.664336 & 0.001331 & 1.650583 & 2.128336 \\
Frequency Free 32K & 42.48 & 1.983079 & 0.011692 & 1.969180 & 2.386843 \\
Frequency GPT2 32K & 42.48 & 1.708311 & 0.004168 & 1.694731 & 2.155062 \\
Frequency Hybrid 32K & 42.48 & 1.715019 & 0.001718 & 1.700430 & 2.170047 \\
BVV GPT2 rebuilt 32K & 42.48 & 1.654593 & 0.004376 & 1.641215 & 2.118934 \\
BVV Hybrid rebuilt 32K & 42.48 & 1.660429 & 0.006220 & 1.647127 & 2.124968 \\
BVV Backbone 32K & 42.48 & \textbf{1.653798} & 0.008065 & \textbf{1.640643} & \textbf{2.118048} \\
Optimal DP 32K & 42.48 & 1.664724 & 0.007171 & 1.652236 & 2.127352 \\
\bottomrule
\end{tabular}

        \end{adjustbox}
    \end{table}%

\subsection{Series C: Mini, 768 MiB}

    \begin{table}[!htbp]
        \centering
        \footnotesize
        \caption{Series C: Mini Transformer, approximately
768 MiB of raw training text, eight configurations
and three seeds per configuration.}
        \label{tab:series-c}
        \begin{adjustbox}{max width=\linewidth}
            \begin{tabular}{@{}lrrrrr@{}}
\toprule
\textbf{Tokenizer} & \textbf{M params} & \textbf{Wiki} & \textbf{SD} & \textbf{Fresh} & \textbf{OOD} \\
\midrule
BVV Tri 32K & 23.20 & 1.334693 & 0.001454 & 1.312298 & 1.756658 \\
Frequency Free 32K & 23.20 & 1.352048 & 0.001586 & 1.331022 & 1.752632 \\
Frequency GPT2 32K & 23.20 & \textbf{1.309965} & 0.001812 & \textbf{1.289358} & \textbf{1.708617} \\
Frequency Hybrid 32K & 23.20 & 1.313919 & 0.000655 & 1.292668 & 1.723860 \\
BVV GPT2 rebuilt 32K & 23.20 & 1.332841 & 0.002357 & 1.310510 & 1.755449 \\
BVV Hybrid rebuilt 32K & 23.20 & 1.335106 & 0.000294 & 1.312677 & 1.759312 \\
BVV Backbone 32K & 23.20 & 1.326564 & 0.000716 & 1.304460 & 1.751017 \\
Optimal DP 32K & 23.20 & 1.335286 & 0.001651 & 1.313028 & 1.753732 \\
\bottomrule
\end{tabular}

        \end{adjustbox}
    \end{table}%

\subsection{Series D: Small, 768 MiB}

    \begin{table}[!htbp]
        \centering
        \footnotesize
        \caption{Series D: Small Transformer, approximately
768 MiB of raw training text, eight configurations
and three seeds per configuration.}
        \label{tab:series-d}
        \begin{adjustbox}{max width=\linewidth}
            \begin{tabular}{@{}lrrrrr@{}}
\toprule
\textbf{Tokenizer} & \textbf{M params} & \textbf{Wiki} & \textbf{SD} & \textbf{Fresh} & \textbf{OOD} \\
\midrule
BVV Tri 32K & 42.48 & 1.269932 & 0.001621 & 1.247459 & 1.694055 \\
Frequency Free 32K & 42.48 & 1.292046 & 0.001430 & 1.271658 & 1.691827 \\
Frequency GPT2 32K & 42.48 & \textbf{1.250799} & 0.000880 & \textbf{1.230674} & \textbf{1.646973} \\
Frequency Hybrid 32K & 42.48 & 1.254665 & 0.000943 & 1.233930 & 1.662456 \\
BVV GPT2 rebuilt 32K & 42.48 & 1.266693 & 0.001258 & 1.244143 & 1.688702 \\
BVV Hybrid rebuilt 32K & 42.48 & 1.268372 & 0.000422 & 1.246241 & 1.692845 \\
BVV Backbone 32K & 42.48 & 1.259934 & 0.001860 & 1.238365 & 1.683492 \\
Optimal DP 32K & 42.48 & 1.268706 & 0.000809 & 1.246611 & 1.690086 \\
\bottomrule
\end{tabular}

        \end{adjustbox}
    \end{table}%

Series D provides the 32K reference points for
the fixed-Small-backbone vocabulary scaling
analysis.

\subsection{Series E: Medium, 1,536 MiB}

    \begin{table}[!htbp]
        \centering
        \footnotesize
        \caption{Series E: Medium Transformer, approximately
1,536 MiB of raw training text, four configurations
and three seeds per configuration.}
        \label{tab:series-e}
        \begin{adjustbox}{max width=\linewidth}
            \begin{tabular}{@{}lrrrrr@{}}
\toprule
\textbf{Tokenizer} & \textbf{M params} & \textbf{Wiki} & \textbf{SD} & \textbf{Fresh} & \textbf{OOD} \\
\midrule
BVV Tri 32K & 110.12 & 1.138765 & 0.001309 & 1.118252 & 1.557341 \\
Frequency Free 32K & 110.12 & 1.162224 & 0.000661 & 1.144033 & 1.559794 \\
Frequency GPT2 32K & 110.12 & \textbf{1.129829} & 0.000928 & \textbf{1.111466} & \textbf{1.521874} \\
BVV Hybrid rebuilt 32K & 110.12 & 1.137202 & 0.000829 & 1.117003 & 1.556564 \\
\bottomrule
\end{tabular}

        \end{adjustbox}
    \end{table}%

Series E changes both model architecture and
training budget relative to the earlier series.

The results should not be interpreted as a
single-factor continuation of Series C or D.

\subsection{Series F: Vocabulary capacity}

    \begin{table}[!htbp]
        \centering
        \footnotesize
        \caption{Series F: fixed Small Transformer blocks,
approximately 768 MiB, twelve alternative
configuration--capacity combinations and
three seeds per condition.}
        \label{tab:series-f}
        \begin{adjustbox}{max width=\linewidth}
            \begin{tabular}{@{}lrrrrr@{}}
\toprule
\textbf{Tokenizer} & \textbf{M params} & \textbf{Wiki} & \textbf{SD} & \textbf{Fresh} & \textbf{OOD} \\
\midrule
BVV Tri 16K & 34.09 & 1.275909 & 0.001781 & 1.253326 & 1.679278 \\
BVV Tri 48K & 50.86 & 1.273478 & 0.000201 & 1.250044 & 1.716220 \\
BVV Tri 64K & 59.25 & 1.282288 & 0.000784 & 1.258940 & 1.738291 \\
BVV Tri 96K & 76.03 & 1.298564 & 0.001290 & 1.274813 & 1.770565 \\
BVV Tri 128K & 92.81 & 1.312866 & 0.001523 & 1.289099 & 1.792408 \\
Frequency GPT2 16K & 34.09 & \textbf{1.247096} & 0.001375 & \textbf{1.225572} & \textbf{1.640351} \\
Frequency GPT2 64K & 59.25 & 1.293776 & 0.000742 & 1.270304 & 1.684274 \\
Frequency GPT2 128K & 92.81 & 1.364615 & 0.001195 & 1.341298 & 1.763508 \\
Frequency Free 64K & 59.25 & 1.344231 & 0.000365 & 1.322830 & 1.744781 \\
Frequency Hybrid 64K & 59.25 & 1.299782 & 0.001017 & 1.275786 & 1.707969 \\
BVV Backbone 64K & 59.25 & 1.278591 & 0.000138 & 1.255553 & 1.734599 \\
BVV Hybrid rebuilt 64K & 59.25 & 1.280292 & 0.001376 & 1.257276 & 1.737160 \\
\bottomrule
\end{tabular}

        \end{adjustbox}
    \end{table}%

The total parameter count varies because
vocabulary capacity changes while the Transformer
blocks remain unchanged.

The 32K reference configurations belong to
Series D and are not counted again as additional
Series F training runs.

% ============================================================
% Appendix M
% ============================================================

\section{Neural Campaign Accounting and Evaluation Details}
\label{app:campaign}

\subsection{Run accounting}

The number of configuration--series cells is

\begin{equation}
14+8+8+8+4+12=54.
\end{equation}

With three neural training seeds per cell,

\begin{equation}
54\times3=162
\end{equation}

training runs are obtained.

The distribution of runs by approximate raw-text
training budget is

\begin{align}
N_{96}&=42+24=66,\\
N_{768}&=24+24+36=84,\\
N_{1536}&=12.
\end{align}

The corresponding cumulative raw-text exposure
is calculated from the actual corpus byte
counts:

\begin{align}
B_{\mathrm{campaign}}
={}&66(100671353)
\nonumber\\
&+84(805319457)
\nonumber\\
&+12(1610619540).
\end{align}

This expression counts repeated exposure across
different training runs.

\begin{BVVTable}
{Recorded neural campaign totals. Computational
work is estimated under Equation~\ref{eq:flops}.}
{campaign-totals}

\begin{tabular}{@{}lr@{}}
\toprule
Property & Recorded total \\
\midrule
Distinct tokenizer or segmentation configurations & 26 \\
Serialized BPE artifacts & 23 \\
Additional same-vocabulary policies & 3 \\
Transformer backbone architectures & 3 \\
Approximate raw-text training budgets & 3 \\
Paired training seeds & 3 \\
Configuration--series cells & 54 \\
Training runs & \TotalRuns \\
Training token targets, billions & \TotalTokensB \\
Cumulative raw-text exposure, GiB & \TotalRawGiB \\
Training-loop GPU-hours & \TotalGPUHours \\
Estimated training EFLOP & \TotalEstimatedEFLOP \\
Paired neural bootstrap comparisons & \BootstrapComparisons \\
\bottomrule
\end{tabular}

\end{BVVTable}

\subsection{Document-bootstrap estimator}

Let $a_{T,s,d}$ denote total negative
log-likelihood in natural logarithm units for
source document $d$, configuration $T$, and
training seed $s$.

The document-level value averaged across the
three trained instances is

\begin{equation}
\overline a_{T,d}=
\frac{1}{3}\sum_{s=1}^{3}a_{T,s,d}.
\end{equation}

Let $\mathcal D_\ell^{(r)}$ be the resampled
multiset of documents for language $\ell$
in bootstrap repetition $r$.

The resampled language BPB is

\begin{equation}
\BPB_{\ell}^{(r)}(T)=
\frac{
\sum_{d\in\mathcal D_\ell^{(r)}}
\overline a_{T,d}
}{
\ln 2
\sum_{d\in\mathcal D_\ell^{(r)}}B_d
}.
\end{equation}

The paired macro contrast is

\begin{equation}
\Delta^{(r)}(T,R)=
\frac{1}{3}
\sum_{\ell}
\left(
\BPB_{\ell}^{(r)}(T)
-
\BPB_{\ell}^{(r)}(R)
\right).
\end{equation}

The 2.5th and 97.5th percentiles of the
10,000 paired contrasts provide the reported
conditional interval.

Resampling is performed at the document level
rather than treating the individual fragments
of the same source document as independent
evaluation observations.

\subsection{Differences between experimental controls}

\begin{BVVTable}
{Interpretation of the principal experimental
controls. Matching one property does not imply
matching the remaining properties.}
{control-design}

\begin{tabular}{@{}p{0.25\linewidth}p{0.30\linewidth}p{0.35\linewidth}@{}}
\toprule
Comparison & Matched properties & Remaining differences \\
\midrule

Tri versus Frequency Free &
Complete capacity, backbone, raw fragments,
training seeds &
Vocabulary construction, merge content, token
counts, and computation. \\

Rebuilt BVV GPT2 versus Frequency GPT2 &
Runtime boundary policy, capacity, backbone,
raw fragments &
Vocabulary selection evidence, merge ordering,
target distribution, and computation. \\

Tri BPE versus Optimal DP &
Vocabulary surfaces, identifiers, architecture,
initial weights, raw fragments &
Segmentation policy, token sequence,
target counts, and computation. \\

A versus C or B versus D &
Backbone architecture and compared 32K
tokenizer definitions &
Raw-text budget, optimizer steps, training
duration, and data exposure. \\

D and F vocabulary scaling &
Small Transformer blocks, approximate training
budget, global batch &
Vocabulary size, total parameters, tokenization,
and microbatch between series. \\

Retrospective computation comparison &
Interpolated estimated FLOP budget within
selected configurations &
Raw-text exposure at interpolation, optimizer
schedule position, and implementation behavior. \\

\bottomrule
\end{tabular}

\end{BVVTable}

\subsection{Scope of the statistical evidence}

A narrow document-bootstrap interval can coexist
with uncertainty about training-seed variability.

Likewise, matching initial weights does not
ensure that subsequent optimization trajectories
remain close after changing the segmentation.

The paired experimental design reduces selected
sources of variation but does not eliminate
all sources of uncertainty.

The reported measurements should therefore
be interpreted together with the per-series
standard deviations, configuration definitions,
and limitations of the training regimes.

% ============================================================
% Appendix N
% ============================================================

\section{Reproducibility and Artifact Integrity}
\label{app:reproducibility}

\subsection{Reproduction levels}

The experimental program distinguishes four
levels of reproduction.

\begin{enumerate}

\item \textbf{Source reconstruction.}
Recover and verify the recorded published
tokenizer revisions and their canonical
representations.

\item \textbf{Tokenizer reconstruction.}
Rebuild candidate pools, synthesize executable
BPE artifacts, and materialize the dictionary
Oracle.

\item \textbf{Artifact verification.}
Load the existing tokenizer artifacts and verify
structural properties, execution behavior,
identifier consistency, and frozen-corpus
measurements.

\item \textbf{Neural reproduction.}
Reconstruct the frozen training and evaluation
collections, repeat the paired training runs,
and regenerate statistical summaries and figures.

\end{enumerate}

The levels have different resource requirements.

In particular, the tokenizer construction and
intrinsic evaluation do not require access to
the neural parameters of the source language
models or to the GPUs used for the neural
campaign.

\subsection{Original source cache}

Where the original source cache is available,
the recorded offline verification command is

\begin{Verbatim}
python3 tok_loader.py --all --offline
\end{Verbatim}

Offline verification assumes that the required
source artifacts have already been acquired.

Reproducing the original source collection
requires the corresponding repository revisions
rather than unversioned current repository heads.

The following source-level checkpoints are useful
for detecting configuration drift:

\begin{itemize}

\item nineteen tokenizer-bearing checkpoints;

\item thirteen distinct canonical source
vocabularies;

\item 2,424,438 total vocabulary memberships;

\item 591,902 unique union byte sequences;

\item 37,405 unanimous intersection sequences.

\end{itemize}

\subsection{Candidate inventory reconstruction}

Construct the original candidate inventories:

\begin{Verbatim}
python3 tok_analyzer.py pools \
    --voters families \
    --out analysis/pools
\end{Verbatim}

The principal recovered candidate inventory
should contain 585,741 entries.

The original construction accounts for 142
helper entries, 6,251 explicitly filtered
original surfaces, and 52 additional structurally
excluded original surfaces.

The complete pool cardinalities are reported
in Table~\ref{tab:pools}.

\subsection{Specialized Backbone construction}

The recorded principal specialized construction
command is

\begin{Verbatim}
python3 tok_analyzer.py synthesize \
    --algorithm consensus-backbone \
    --synth-pool trilingual \
    --size 131072 \
    --reserve 256 \
    --balance-profile balanced \
    --anchors \
    --anchor-votes 7 \
    --rank-mix 0.8 \
    --inherit-decay 0.90 \
    --backbone-boost 2.0 \
    --run-name tri-backbone-v2-128k
\end{Verbatim}

The expected structural signature is:

\begin{itemize}

\item 130,816 ordinary identifiers;

\item 256 initial byte identifiers;

\item 130,560 ordered binary merges;

\item 256 reserved positions before protocol
registration.

\end{itemize}

The corresponding frozen primary-test Macro BPT
is approximately 4.677575 under the recorded
ordinary-text execution settings.

\subsection{Giant BPE construction}

The recorded unrestricted-budget command is

\begin{Verbatim}
python3 tok_analyzer.py synthesize \
    --algorithm dynamic-rank \
    --synth-pool trilingual \
    --size 585741 \
    --reserve 0 \
    --run-name union-dynamic-v2-585k
\end{Verbatim}

The requested capacity is the complete
structurally admissible candidate count.

The expected realized ordinary capacity is
581,816 entries rather than 585,741.

The difference corresponds to 3,925 candidates
blocked under the recorded merge ordering.

The final expected number of ordered binary
rules is 581,560.

\subsection{Dictionary Oracle materialization}

Build and verify the original materialized
dictionary reference:

\begin{Verbatim}
python3 bvv_oracle.py build --full-verify
\end{Verbatim}

The full Oracle should contain 585,741 ordinary
entries.

The vocabulary identifier mapping is determined
by the binary record order described in
Appendix~\ref{app:oracle}.

The historical primary validation minimum token
count is 1,188,793.

The corresponding primary-test minimum is
1,183,649.

\subsection{Matched-vocabulary segmentation}

Compare segmentation policies over the
executable Giant BPE inventory:

\begin{Verbatim}
python3 tok_analyzer.py compare-segmentation \
    --run-name union-dynamic-v2-585k \
    --profile small \
    --split test \
    --seg-usage
\end{Verbatim}

Run the corresponding additional-language
evaluation:

\begin{Verbatim}
python3 tok_analyzer.py compare-segmentation \
    --run-name union-dynamic-v2-585k \
    --profile small \
    --split test \
    --seg-suite xl40
\end{Verbatim}

The selected-vocabulary optimal token counts
should be distinguished from those of the
larger full Oracle.

Expected selected-vocabulary counts are
1,184,152 for TRI and 8,136,771 for XL40.

The corresponding ordered BPE counts are
1,198,401 and 8,377,460.

\subsection{Protocol extension}

Ordinary BPE construction and protocol
registration are separate operations.

For example, the recorded command extending
the original Backbone configuration is

\begin{Verbatim}
python3 tok_analyzer.py add-protocol \
    --run-name tri-backbone-v2-128k
\end{Verbatim}

The resulting artifact should preserve the
ordinary vocabulary and ordered merge sequence.

The complete capacity becomes 131,072
identifiers.

The expected BOS, EOS, and PAD identifiers are
130,816, 130,817, and 130,818, respectively.

\subsection{Independent tokenizer verification}

Enumerate available ordinary, protocol-enabled,
and Oracle artifacts:

\begin{Verbatim}
python3 tok_test.py list \
    --scope release mosaic protocol oracle
\end{Verbatim}

Run the recorded full local qualification
profile:

\begin{Verbatim}
python3 tok_test.py run \
    --scope release protocol \
    --profile full \
    --stress \
    --performance \
    --transformers
\end{Verbatim}

The original qualification results are reported
in Table~\ref{tab:engineering-summary}.

The exact set of evaluated artifacts depends
on the contents of the local artifact directories.

A repeated qualification run should therefore
record its artifact inventory in addition to
the aggregate success count.

\subsection{Original intrinsic report}

The recorded original reporting command is

\begin{Verbatim}
python3 tok_analyzer.py report \
    --profile small
\end{Verbatim}

The report is derived from the existing
experimental records and evaluated tokenizer
artifacts.

Regeneration should be performed separately
from frozen original experiment directories.

\subsection{Frequency and boundary baseline reconstruction}

The neural extension introduces additional
construction conditions beyond the original
BVV-ASM configurations.

These are implemented through the experimental
ablation programs.

Exact reconstruction requires preservation of:

\begin{itemize}

\item the approximately 96 MiB tokenizer-training
collection and document order;

\item the UTF-8-safe 1,024-byte fragmentation
procedure;

\item the complete 256-byte initial alphabet;

\item identity normalization and prefix-space
settings;

\item frequency trainer minimum frequency two;

\item maximum configured token length of 128
serialized symbols;

\item the exact GPT2-style and Hybrid boundary
implementations;

\item the cloud or local runtime library
versions used to construct serialized artifacts;

\item the candidate category classifier and
boundary-admissibility filtering procedure;

\item the recorded fixed permutation for the
shuffled-rank construction.

\end{itemize}

The principal 32K boundary-aware reconstruction
signatures are:

\begin{itemize}

\item 492,185 admissible GPT2 candidates;

\item 584,056 admissible Hybrid candidates;

\item 1,834 observed non-atomic valid surfaces
under post-hoc GPT2 restriction;

\item zero observed non-atomic valid surfaces
in each corresponding boundary-aware rebuilt
32K BPE artifact.

\end{itemize}

Matching vocabulary size alone is insufficient
to establish artifact identity.

The serialized vocabulary, merge order,
normalization, boundary policy, and identifier
mapping must be compared.

\subsection{Neural experiment reconstruction}

The neural experiments are organized through
\texttt{bvv\_ablations.py},
\texttt{bvv\_ablations\_ext.py}, and
\texttt{bvv\_hgx.py}.

The logical reproduction sequence is:

\begin{enumerate}

\item Recover the tokenizer construction
artifacts and verify their identifier mappings.

\item Recover the ordered training and evaluation
document manifests.

\item Reconstruct the UTF-8-safe fragment
inventories without changing original source
bytes.

\item Verify source-document associations,
fragment byte counts, and language allocations.

\item Encode identical raw fragments separately
for every tokenizer or segmentation policy.

\item Insert BOS explicitly and exclude padding
from the positive prediction targets.

\item Initialize the specified Transformer
backbone and vocabulary matrix using the
recorded seed convention.

\item Execute one traversal of the corresponding
training collection under the settings in
Table~\ref{tab:optimization}.

\item Retain per-run learning curves, target
counts, training-loop durations, and computation
accounting.

\item Evaluate the original Wikipedia test,
Fresh Wikipedia, and Wikisource collections.

\item Aggregate fragment negative log-likelihoods
by original document and language.

\item Reproduce the paired seed summaries
and stratified document-bootstrap contrasts.

\end{enumerate}

The series definitions are given in
Table~\ref{tab:neural-design}.

The exact command-line invocation and configuration
serialization of the neural programs are
implementation-version dependent.

An exact rerun requires the corresponding
campaign configuration records and matching
program revisions in addition to the methodological
settings reported here.

The manuscript does not assume that executing
the orchestration program with unspecified
defaults reproduces the frozen campaign.

\subsection{Manuscript table and figure generation}

The neural summary tables, manuscript macros,
and experimental figures are generated using

\begin{Verbatim}
python3 bvv_final_figures.py
\end{Verbatim}

The manuscript expects the following generated
LaTeX inputs:

\begin{Verbatim}
generated/campaign_macros.tex
generated/neural_results.tex
generated/bootstrap_results.tex
generated/compute_results.tex
generated/intrinsic_results.tex
generated/series_A.tex
generated/series_B.tex
generated/series_C.tex
generated/series_D.tex
generated/series_E.tex
generated/series_F.tex
\end{Verbatim}

The generated result tables are included directly
in the manuscript rather than manually
re-entered.

The original tokenizer figures and subsequent
neural figures are retained as complementary
parts of the unified evaluation.

Figure regeneration requires the corresponding
experimental records and plotting implementation.

\subsection{Verification checkpoints}

\begin{BVVTable}
{Selected structural and numerical checkpoints
for detecting reconstruction differences.
Matching these values is necessary for the
corresponding reported result but does not
replace byte-level artifact fingerprints.}
{reproduction-checkpoints}

\begin{tabular}{@{}p{0.59\linewidth}r@{}}
\toprule
Checkpoint & Expected value \\
\midrule
Published tokenizer-bearing checkpoints & 19 \\
Distinct canonical source vocabularies & 13 \\
Total source memberships & 2,424,438 \\
Canonical vocabulary union & 591,902 \\
Strict intersection & 37,405 \\
Recovered union & 585,741 \\
Union helpers & 142 \\
Principal Backbone ordinary entries & 130,816 \\
Principal Backbone ordered merges & 130,560 \\
Giant BPE ordinary entries & 581,816 \\
Giant BPE ordered merges & 581,560 \\
Giant blocked candidates & 3,925 \\
Full Oracle TRI validation tokens & 1,188,793 \\
Full Oracle TRI test tokens & 1,183,649 \\
Selected Oracle TRI test tokens & 1,184,152 \\
Giant BPE TRI test tokens & 1,198,401 \\
Giant BPE XL40 test tokens & 8,377,460 \\
TRI and XL40 test documents & 9,919 \\
Protocol BPE parent comparisons & 158,704 \\
Observed parent identifier mismatches & 0 \\
Neural tokenizer and policy configurations & 26 \\
Neural configuration--series cells & 54 \\
Neural training runs & 162 \\
Neural bootstrap comparisons & 108 \\
\bottomrule
\end{tabular}

\end{BVVTable}

\subsection{Requirements for exact reproduction}

An exact artifact-level reproduction additionally
requires:

\begin{itemize}

\item matching source repository revisions;

\item original acquisition manifests and
downloaded artifact checksums;

\item fixed source representatives and
canonicalization configuration;

\item matching candidate-pool identities
and checksums;

\item matching tokenizer-construction program
revisions and deterministic tie-breaking rules;

\item matching serialized vocabulary and
merge-table fingerprints;

\item matching dataset revisions and source
document records;

\item the original validation, training, and
test assignment procedures;

\item the recorded fragment manifests and
ordered document indices;

\item matching neural model configuration
and initialization procedures;

\item the neural optimization and batching
configuration, including treatment of incomplete
batches;

\item matching software-library versions and
numerical execution settings;

\item the original statistical aggregation and
bootstrap implementation.

\end{itemize}

For deterministic tokenizer artifacts, exact
byte content and identifier mappings provide
stronger reproduction criteria than aggregate
BPT alone.

For GPU-based neural training, exact bitwise
equality is not assumed across different hardware
or numerical software environments.

Reproduction of neural results should therefore
report the individual seeds, evaluation
conditions, and observed numerical variation
rather than only rounded aggregate scores.

% ============================================================
% End of document
% ============================================================

\FloatBarrier

\end{document}